%% file: main.tex
\documentclass[10pt,a4paper]{article}
\PassOptionsToPackage{table}{xcolor}
\usepackage{Risex-Lab-Paper}
\input{Risex-Lab-Config}

\labsetup{
  text-width={6.2in},
  title-size={17.5},
  title-leading={27},
  running-title-size={11},
  running-title-leading={0},
  date-size={10},
  date-leading={12}
}

\input{sections/setup}
\input{sections/title_authors}

\begin{document}
\makelabtitle{\input{sections/00_abstract}}
\authornote{*}{Work done during research internships at RISE-X Lab, School of Computer Science, Shanghai Jiao Tong University.}
\authornote{}{\Letter: Corresponding author.}

\input{sections/01_introduction}
\input{sections/02_motivation}
\input{sections/03_method}
\input{sections/04_experiments}
\input{sections/05_analysis}
\input{sections/06_related_work}
\input{sections/07_conclusion}

\clearpage
\input{sections/limitations}
\input{sections/references}
\input{sections/appendix}
\end{document}

%% file: Risex-Lab-Config.tex
\labsetup{
  name={RISE-X Lab},
  shortname={RISE-X Lab},
  tagline={School of Computer Science,\\Shanghai Jiao Tong University},
  report={},
  date={\today},
  website={},
  paper-type={},
  accent={294D73},
  panel={F1F3F6},
  masthead={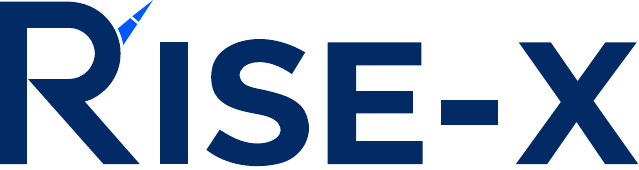},
  masthead-width={25mm}
}

%% file: sections/setup.tex
\usepackage{algorithm}
\usepackage{algpseudocode}
\usepackage{multirow}
\usepackage{placeins}
\usepackage{xurl}
\definecolor{muted}{HTML}{646E78}
\definecolor{posgain}{HTML}{1B6B3A}
\definecolor{negloss}{HTML}{9E3B3B}
\newcommand{\mref}[1]{\textcolor{muted}{#1}}
\newcommand{\pgain}[1]{\textcolor{posgain}{\textbf{#1}}}

\algrenewcommand\algorithmicrequire{\textbf{Input:}}
\algrenewcommand\algorithmicensure{\textbf{Output:}}

%% file: sections/title_authors.tex
\title{\texorpdfstring{%
    \raisebox{-0.10em}{\includegraphics[height=1.08em]{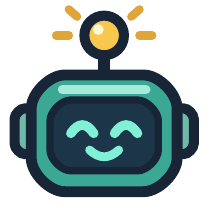}}%
    \hspace{0.20em}%
  }{}%
  SHED: Decoupling Parametric Knowledge from Agentic Capabilities in Large Language Models}
\runningtitle{\texorpdfstring{%
    \raisebox{-0.12em}{\includegraphics[height=1.05em]{figures/logo-mark.pdf}}%
    \hspace{0.22em}%
  }{}%
  SHED: Decoupling Parametric Knowledge from Agentic Capabilities in LLMs}
\author{\bfseries
  Zhixuan Liu\textsuperscript{1,2,*}\quad
  Wenxuan Zhu\textsuperscript{2}\quad
  Yu Wu\textsuperscript{1}\quad
  Wenjun Wang\textsuperscript{3}\\
  Xuning He\textsuperscript{1}\quad
  Xue Jiang\textsuperscript{4,5}\quad
  Yihong Dong\textsuperscript{1,\Letter}
}
\affiliations{%
  \textsuperscript{1}Shanghai Jiao Tong University\quad
  \textsuperscript{2}Soochow University\quad
  \textsuperscript{3}Hong Kong Polytechnic University\\
  \textsuperscript{4}Shanghai Qi Zhi Institute\quad
  \textsuperscript{5}Peking University
}
\paperlinks{\textbf{GitHub Repo:} \href{https://github.com/RISE-X-Lab/SHED}{https://github.com/RISE-X-Lab/SHED}}
\correspondence{\textbf{Correspondence:} \href{mailto:dongyh@sjtu.edu.cn}{dongyh@sjtu.edu.cn}}
\hypersetup{
  pdftitle={SHED: Decoupling Parametric Knowledge from Agentic Capabilities in Large Language Models},
  pdfauthor={Zhixuan Liu, Wenxuan Zhu, Yu Wu, Wenjun Wang, Xuning He, Xue Jiang, Yihong Dong}
}

%% file: sections/00_abstract.tex
Coding agents can acquire facts on demand via retrieval and tools, yet still rely on model capacity to plan, interpret evidence, and act. We therefore ask: \emph{Can parametric knowledge be decoupled from agentic capabilities in LLMs?} Probing and intervening on four sparse mixture-of-experts models, we find that factual recall and interactive execution partially dissociate across routed experts, whereas open-book reading shares QA-preferring experts and long prompts obscure short actions. We propose SHED, a training-free method scoring experts by post-normalization shifts in execution and evidence use, upweighting short actions and passage-aided answer tokens via specificity. Across three Qwen generations, 50\% pruning cuts closed-book recall below 40\% of the parent while keeping over 89\% of open-book accuracy and 88\% of interactive score, doubling concurrent 8K KV capacity. SHED leads all three baselines at 50\% and 62.5\%, widening its margin to 4.0--6.5 points at 62.5\%, and transfers without retuning to diffusion and hybrid Mamba-2 MoEs. Analysis further traces counterfactual gains to weakened priors and maps boundaries across multi-step control, synthesis, and post-trained checkpoints.

%% file: sections/01_introduction.tex
\section{Introduction}
\label{sec:intro}

\begin{figure}[H]
    \centering
    \includegraphics[width=\linewidth]{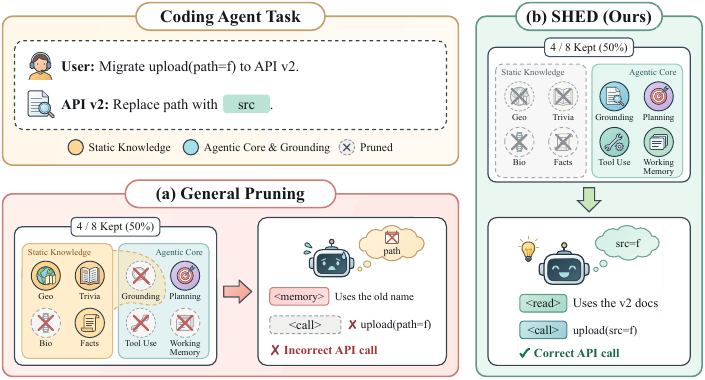}
    \caption{In this API migration example, documentation supplies the updated parameter name. SHED prioritizes preserving the ability to translate this information into a correct tool call.}
    \label{fig:teaser}
\end{figure}

Coding agents can look up current facts through documentation and tools~\citep{mallen2023popqa,yao2023react}, leaving them less reliant on parametric memory. In large language models (LLMs), stale parametric memory can even hinder execution when it conflicts with external evidence~\citep{xie2024adaptive,ortu2024competition}, as Figure~\ref{fig:teaser} illustrates. With a limited parameter budget, it is therefore important to prioritize planning, tool use, and acting on evidence~\citep{sumers2024coala}. This leads us to ask, \emph{Can parametric knowledge be decoupled from agentic capabilities in LLMs?}

Mixture-of-experts (MoE) models~\citep{shazeer2017outrageously,fedus2022switch,yang2025qwen3} let us test this question by removing groups of routed experts. We rank experts in each layer by how much more often they are selected for question answering (QA) than for tool use, coding, and math. Across three Qwen generations and the diffusion MoE LLaDA2.2-mini, removing the top quarter impairs closed-book recall on PopQA and TriviaQA~\citep{mallen2023popqa,joshi2017triviaqa} more than the bottom quarter. The ordering reverses for AgentDojo utility~\citep{debenedetti2024agentdojo} and HumanEval+ code generation~\citep{liu2023evalplus}.

\begin{figure}[!htbp]
    \centering
    \includegraphics[width=\textwidth]{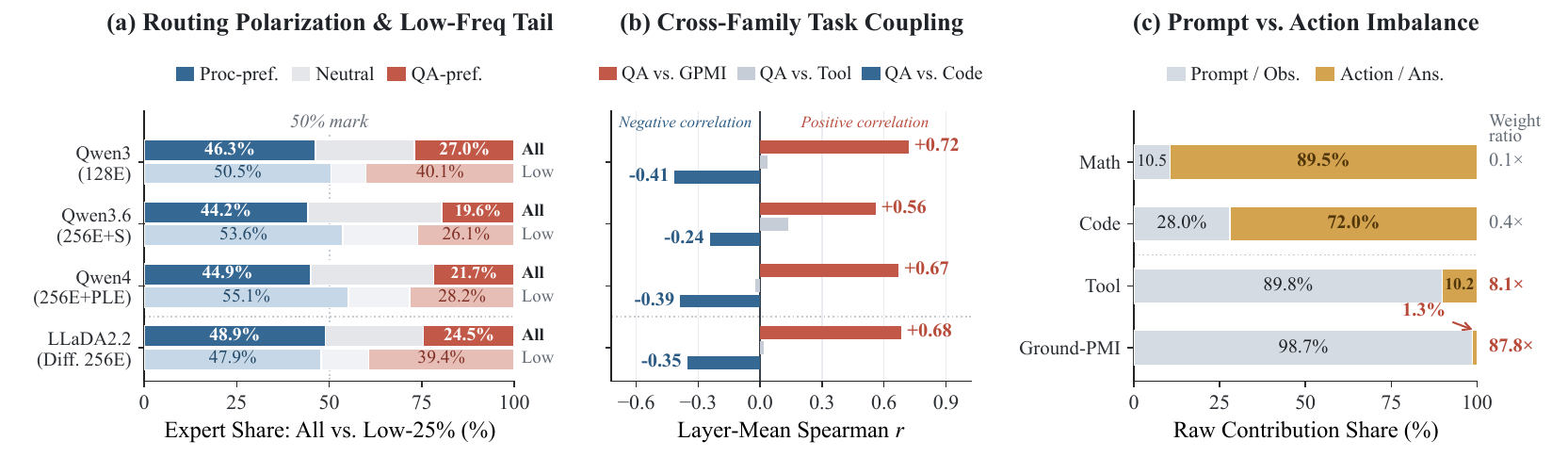}
    \caption{\textbf{(a)}~Blue, gray, and red denote procedure-preferring, neutral, and QA-preferring experts. Relative QA activation cutoffs are 0.67 and 1.5 for all experts, and 0.8 and 1.2 for each layer's least active quartile. \textbf{(b)}~Layer-mean Spearman correlations with normalized QA displacement. \textbf{(c)}~Qwen3 prompt and response shares of squared displacement. The right column gives the ratio of prompt to response token weights before action balancing.}
    \label{fig:motivation}
\end{figure}

The separation is partial. Experts that contribute to QA also support reading from evidence (Figure~\ref{fig:motivation}b): removing the top quarter cuts open-book HotpotQA F1~\citep{yang2018hotpotqa} by over 10 points on every model and hurts AgentDojo. Second, long prompts can dominate short actions such as tool calls (Figure~\ref{fig:motivation}c). Existing contribution and reconstruction criteria~\citep{lasby2026reap,liu2026rcn,tseng2026hope} neither separate reading from recall nor correct this imbalance.

In this paper, we introduce \textbf{SHED}, a training-free expert-selection method under a fixed budget. SHED measures how much each expert alters local representations during execution and evidence use, upweighting short actions and passage-aided answer tokens, and ranks experts by specificity. Across different LLMs, SHED achieves the highest mean score on four interactive benchmarks at both pruning rates. Its lead over the strongest of three baselines widens as the budget tightens, reaching 6.5 points on Qwen4 at 62.5\% pruning. With half the routed experts removed, the models retain much of their reading and interaction performance despite steep declines in closed-book recall. Faithfulness also rises above every parent.

Our contributions are threefold:
\begin{itemize}[leftmargin=*,itemsep=1pt,topsep=2pt]
    \item \textbf{Dissociation and coupling.} Probing and equal-budget interventions on four MoEs show that factual recall and execution partially dissociate across experts, while reading stays coupled to QA experts and long prompts obscure short actions.
    \item \textbf{Training-free decoupling.} We introduce SHED, a fixed-budget criterion unifying post-normalization displacement, action balancing, and passage-gain weighting into specificity ranking, with explicit execution--grounding bounds.
    \item \textbf{Capability structure.} Validating SHED with serving gains across autoregressive, diffusion, and Mamba-2 MoEs, we show sparsity causes non-uniform shifts---separating forgetting from reading, single-turn calls from multi-step control, and rankings from compressibility.
\end{itemize}

%% file: sections/02_motivation.tex
\section{Motivation}
\label{sec:motivation}

If factual recall and interactive execution relied on one shared capacity, pruning that better preserves recall should also better preserve execution. We test this on four sparse MoEs: autoregressive \textbf{Qwen3-30B-A3B}~\citep{yang2025qwen3}, \textbf{Qwen3.6-35B-A3B}~\citep{qwen2026qwen36}, and \textbf{Qwen4-35B-A3B}~\citep{qwen2026qwen4}, and diffusion \textbf{\href{https://huggingface.co/inclusionAI/LLaDA2.2-mini}{LLaDA2.2-mini}}~\citep{bie2026llada22}, using 1,280 prompts across four domains in Appendix~\ref{app:motivation}.

\subsection{Expert Specialization and Imbalance}
\label{sec:motivation_obs}

Routed experts specialize sharply across capabilities rather than serving all tasks alike. Across all four models, over 63\% of experts skew toward either procedural tasks or QA in Figure~\ref{fig:motivation}a. Yet frequency pruning cannot exploit this specialization: in every layer's least active quartile, procedure-preferring experts outnumber QA-preferring ones, so dropping infrequent experts strips away specialized execution capacity. Measuring output impact via the post-normalization displacement of Section~\ref{sec:method_disp} sharpens this picture in Figure~\ref{fig:motivation}b. QA contributions diverge from coding and correlate only weakly with tool responses, confirming room for decoupling; however, they correlate strongly with passage-aided answers, denoted GPMI, exceeding $0.55$ in layer-mean Spearman correlation across all four models and tracking closed-book recall on Qwen3.6 and Qwen4 in Appendix~\ref{app:motivation}. Recall and evidence-based reading thus share expert capacity, warning that removing QA-preferring experts wholesale threatens reading alongside memory.

Even contribution-based scoring confronts a structural imbalance in interactive trajectories. Unlike code and math, where generated solutions dominate Figure~\ref{fig:motivation}c, tool use and grounded QA embed brief actions and short answers inside long prompts and observations. On Qwen3, prompt weight exceeds response weight by $8.1\times$ on tool calls and $87.8\times$ on grounded QA, confining responses to 10.2\% and 1.3\% of squared displacement. Aggregating impact uniformly over tokens therefore favors prompt processing while under-protecting the experts that generate actions and grounded answers.

\subsection{Dissociating Recall from Execution}
\label{sec:motivation_causal}

To test whether routing preferences reflect distinct roles, we rank expert $u$ in layer $\ell$ by its routing-share gap between open-book QA and pooled tool, coding, and math trajectories:
\begin{equation}
\Delta p_{\ell,u} = P(u \mid \mathcal{D}_{\text{QA}}) - P(u \mid \mathcal{D}_{\text{Proc}}).
\label{eq:lesion_delta}
\end{equation}
Removing the top or bottom 25\% per layer yields \textbf{Prune-QA} $M_{-Q}$ and \textbf{Prune-Proc} $M_{-P}$. We measure recall $F$ by mean closed-book EM on PopQA~\citep{mallen2023popqa} and TriviaQA~\citep{joshi2017triviaqa}, and execution $A$ by benign AgentDojo utility~\citep{debenedetti2024agentdojo}. Under one shared monotonic capability, $[F(M_{-Q})-F(M_{-P})][A(M_{-Q})-A(M_{-P})]\ge 0$.

\begin{table}[H]
\centering
\footnotesize
\setlength{\tabcolsep}{3.0pt}
\renewcommand{\arraystretch}{0.88}
\begin{tabular*}{\columnwidth}{@{\extracolsep{\fill}}lccc@{}}
\toprule
\textbf{Pruning} & \textbf{QA EM} & \textbf{HE+} & \textbf{AgentDojo} \\
(-25\% routed) & (CB $\to$ OB) & (pass@1) & (Benign) \\
\midrule
\multicolumn{4}{@{}l}{\textbf{Qwen3-30B-A3B} {\scriptsize 48$\times$128E, No Shared}} \\
\mref{Parent ($M_0$)} & \mref{42.4 $\to$ 54.6} & \mref{86.6} & \mref{67.0} \\
Prune-QA & 3.3 $\to$ 33.6 & \textbf{87.8} & \textbf{53.6} \\
Prune-Proc & 37.4 $\to$ 55.5 & 0.0 & 6.2 \\
\midrule
\multicolumn{4}{@{}l}{\textbf{Qwen3.6-35B-A3B} {\scriptsize 40$\times$256E, DeltaNet+1S}} \\
\mref{Parent ($M_0$)} & \mref{45.8 $\to$ 55.7} & \mref{86.6} & \mref{89.7} \\
Prune-QA & 9.0 $\to$ 39.4 & \textbf{87.2} & \textbf{66.0} \\
Prune-Proc & 41.2 $\to$ 55.1 & 0.0 & 50.5 \\
\midrule
\multicolumn{4}{@{}l}{\textbf{Qwen4-35B-A3B} {\scriptsize 40$\times$256E, +1S+PLE}} \\
\mref{Parent ($M_0$)} & \mref{47.3 $\to$ 58.2} & \mref{87.8} & \mref{93.8} \\
Prune-QA & 4.7 $\to$ 37.0 & \textbf{84.2} & \textbf{73.2} \\
Prune-Proc & 17.3 $\to$ 9.0 & 0.0 & 8.3 \\
\midrule
\multicolumn{4}{@{}l}{\textbf{LLaDA2.2-mini} {\scriptsize 19$\times$256E, Diffusion+1S}} \\
\mref{Parent ($M_0$)} & \mref{30.4 $\to$ 52.8} & \mref{75.0} & \mref{50.5} \\
Prune-QA & 4.3 $\to$ 32.9 & \textbf{77.4} & \textbf{40.2} \\
Prune-Proc & 26.2 $\to$ 52.0 & 3.1 & 5.2 \\
\bottomrule
\end{tabular*}
\caption{Prune-QA and Prune-Proc remove the top and bottom 25\% of experts per layer by $\Delta p$ in Eq.~\eqref{eq:lesion_delta}, respectively. QA EM averages PopQA and TriviaQA. Bold marks higher HE+ and AgentDojo scores between interventions. Table~\ref{tab:app_partB} adds random controls and other tasks.}
\label{tab:motivation_lesion}
\end{table}

\paragraph{Recall and execution.}
Table~\ref{tab:motivation_lesion} refutes the single-capacity prediction: the cross-intervention product is strictly negative on all four models. Across every model, Prune-QA erodes closed-book recall while preserving most execution utility, whereas Prune-Proc produces the opposite pattern; compared with equal-budget random pruning in Table~\ref{tab:app_partB}, each intervention inflicts far steeper loss on its targeted capability. The contrast is starkest on HumanEval+~\citep{liu2023evalplus}: Prune-QA stays near parent accuracy on all four models, whereas Prune-Proc collapses every Qwen model to zero and LLaDA2.2-mini near zero. On Qwen3, Prune-Proc traps 161 of 164 runs in repetition loops up to the generation cap, while short QA still terminates normally. Although removing super experts can trigger repetition~\citep{su2026super}, our magnitude screen in Table~\ref{tab:super_expert_control} flags candidates only in Qwen3 and LLaDA2.2-mini. On both models, keeping every flagged candidate under Prune-Proc still collapses execution, whereas removing only the touched ones leaves both benchmarks near parent performance.

\paragraph{Reading and short actions.}
The removed experts are not limited to recall. Prune-QA raises FaithEval-CF~\citep{ming2025faitheval} on all four models, by 18.2 points on Qwen3, yet cuts open-book HotpotQA~\citep{yang2018hotpotqa} F1 and AgentDojo by over 10 points on every model in Table~\ref{tab:app_partB}. On Qwen, removed experts account for 19.1\%--40.2\% of tool-response squared displacement, motivating explicit grounding and action scoring in Section~\ref{sec:method}.

%% file: sections/03_method.tex
\section{Method}
\label{sec:method}

\begin{figure}[H]
    \centering
    \includegraphics[width=\textwidth]{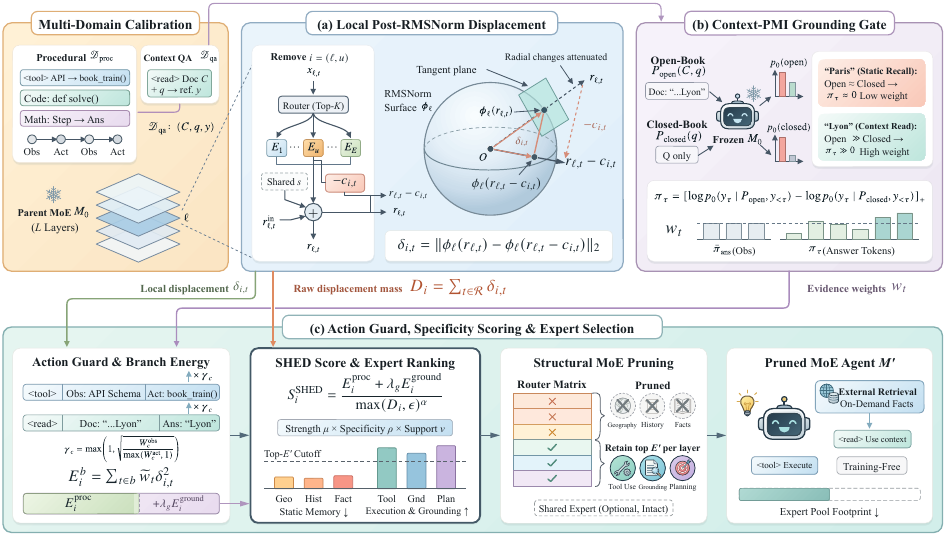}
    \caption{\textbf{SHED} combines \textbf{(a)}~post-RMSNorm displacement with \textbf{(b)}~Context-PMI weights. \textbf{(c)}~Action Guard adjusts response weights before SHED sums weighted squared displacements and ranks experts per layer.}
    \label{fig:method}
\end{figure}

Under a fixed budget, \textbf{SHED} favors procedural execution and evidence use (Figure~\ref{fig:method}).

\subsection{Selection under a Fixed Budget}
\label{sec:method_prune}

Index each routed expert by $i=(\ell,u)$. From $E$ routed experts in layer $\ell$, a selection $\mathcal S$ retains $|\mathcal S_\ell|=E'$ with $K\le E'<E$ for top-$K$ routing. Let $p_i$ and $g_i$ be expert $i$'s procedural-execution and evidence-use scores from Section~\ref{sec:method_disp}, with $P(\mathcal S)=\sum_{i\in\mathcal S}p_i$ and $G(\mathcal S)=\sum_{i\in\mathcal S}g_i$. Given grounding weight $\beta\ge 0$, SHED solves
\begin{equation}
\mathcal S(\beta)\in
\underset{|\mathcal S_\ell|=E'\ \forall\ell}{\arg\max}
\;\big[P(\mathcal S)+\beta G(\mathcal S)\big].
\label{eq:selection}
\end{equation}
Since the objective is additive, taking the top $E'$ values of $p_i+\beta g_i$ per layer solves Eq.~\eqref{eq:selection}.

\subsection{Measuring Expert Contributions}
\label{sec:method_disp}

\paragraph{Local influence.}
Let $r_{\ell,t}$ be the outgoing residual at token $t$ and $\phi_\ell$ the next RMSNorm~\citep{zhang2019rmsnorm}. Expert $i$ contributes its gated output $c_{i,t}$, zero when inactive. Holding all other outputs fixed, we measure
\begin{equation}
\delta_{i,t}=\big\|\phi_\ell(r_{\ell,t})-
\phi_\ell(r_{\ell,t}-c_{i,t})\big\|_2 .
\label{eq:disp}
\end{equation}
RMSNorm attenuates changes that mainly rescale $r_{\ell,t}$. One pass of the frozen parent per input yields all residuals and gated outputs for Eq.~\eqref{eq:disp}.

\paragraph{Procedural execution.}
Function calls capture tool selection and argument construction. In code and worked math solutions, ordering operations and reusing intermediate results serve as proxies for planning and working memory, respectively. We pool these traces to score procedural execution.

\paragraph{Evidence use.}
\label{sec:method_pmi}
We isolate evidence-dependent tokens by comparing frozen-parent predictions for question $q$ with and without passage $C$~\citep{fernandes2021measuring,shi2024trusting}, weighting each reference answer token $y_\tau$ by its positive Context-PMI gain
\begin{equation}
\pi_\tau=\left[
\log\frac{p_0(y_\tau\mid C,q,y_{<\tau})}
              {p_0(y_\tau\mid q,y_{<\tau})}
\right]_+ ,
\label{eq:pmi}
\end{equation}
where $[x]_+=\max(0,x)$. We set $w_t$ to $\pi_\tau$ on reference answers, the per-answer mean gain on their prompts, and 1 on procedural traces.

\paragraph{Balancing short actions.}
Let $W_c^{\mathrm{obs}}$ and $W_c^{\mathrm{act}}$ sum prompt and response weights in domain $c$. For $W_c^{\mathrm{obs}}>W_c^{\mathrm{act}}\ge1$, Action Guard raises the response total to their geometric mean via
\begin{equation}
\gamma_c=\max\!\left\{1,\sqrt{\frac{W_c^{\mathrm{obs}}}
                                      {\max(W_c^{\mathrm{act}},1)}}\right\}.
\label{eq:action_guard}
\end{equation}

\paragraph{Specificity.}
Set $\widetilde w_t=\gamma_c w_t$ on responses and $\widetilde w_t=w_t$ on prompts. For $b\in\{\mathrm{proc},\mathrm{ground}\}$, the branch energy and raw displacement mass are
\begin{equation}
E_i^b=\sum_{t\in b}\widetilde w_t\delta_{i,t}^2,\qquad
D_i=\sum_{t\in\mathcal R}\delta_{i,t},
\label{eq:mass_energy}
\end{equation}
where $\mathcal R$ includes all raw trajectories. Parent QA responses contribute only to $D_i$, and reference sequences only to grounding. Let $T_b=\sum_i E_i^b$, $\kappa=T_{\mathrm{proc}}/\max(T_{\mathrm{ground}},\epsilon_g)$, and $\lambda_g=\beta\kappa$. For $T_{\mathrm{ground}}\ge\epsilon_g$, the scaled grounding energy equals $\beta T_{\mathrm{proc}}$ before normalization by $B_i=\max(D_i,\epsilon)^\alpha$. With $p_i=E_i^{\mathrm{proc}}/B_i$ and $g_i=\kappa E_i^{\mathrm{ground}}/B_i$, we obtain
\begin{equation}
S_i^{\mathrm{SHED}}=p_i+\beta g_i
=\frac{E_i^{\mathrm{proc}}+\lambda_g E_i^{\mathrm{ground}}}{B_i}.
\label{eq:shed_score}
\end{equation}
For $D_i\ge\epsilon$ and positive target mass $D_i^{\mathrm{tgt}}$, Appendix~\ref{app:score} factors the score into strength, specificity, and support $D_i^{1-\alpha}$. At $\alpha=1$, only strength and specificity remain.

\subsection{Execution and Grounding Trade-off}
\label{sec:method_score}

For $\beta>0$, every solution to Eq.~\eqref{eq:selection} is Pareto-optimal in the two calibration scores.

\paragraph{Proposition 1.}
Fix $p_i$, $g_i$, and layer budgets. For $0\le\beta_1<\beta_2$, let $\mathcal S^{(j)}=\mathcal S(\beta_j)$ for $j\in\{1,2\}$, with grounding gain $\Delta G=G(\mathcal S^{(2)})-G(\mathcal S^{(1)})$ and procedural loss $L_P=P(\mathcal S^{(1)})-P(\mathcal S^{(2)})$. Then
\begin{equation}
\Delta G\ge 0,\qquad
\beta_1\Delta G\le L_P\le\beta_2\Delta G .
\label{eq:grounding_bound}
\end{equation}
As $\beta$ increases, $G$ cannot decrease. Each unit gained costs between $\beta_1$ and $\beta_2$ units of $P$. If $G$ is unchanged, so is $P$. Appendix~\ref{app:tradeoff} proves this for fixed routing; Sections~\ref{sec:experiments}--\ref{sec:analysis} evaluate rerouted models.

%% file: sections/04_experiments.tex
\section{Experiments}
\label{sec:experiments}

\providecommand{\second}[2][-1.15pt]{%
  \leavevmode\begingroup
  \setbox0=\hbox{#2}%
  \rlap{\raisebox{#1}{\hbox to \wd0{\rule{1.4pt}{0.45pt}\xleaders\hbox{\hspace{0.85pt}\rule{1.4pt}{0.45pt}}\hfill}}}%
  \box0%
  \endgroup}

\subsection{Experimental Setup}
\label{sec:exp_setup}

\paragraph{Models and calibration.}
We compare SHED with REAP~\citep{lasby2026reap}, RCN~\citep{liu2026rcn}, and HOPE~\citep{tseng2026hope} at 50\% and 62.5\% pruning on Qwen3, Qwen3.6, and Qwen4 using 1,280 trajectories each plus 448 QA references for Context-PMI. We pick $\alpha=0.85$ and $\beta=0.20$ on Qwen3 at 62.5\% via Appendix~\ref{app:selection_check}, then fix both without retraining; see Appendix~\ref{app:eval}.

\paragraph{Metrics.}
Table~\ref{tab:main_results} reports mean CB and OB EM on PopQA and TriviaQA~\citep{mallen2023popqa,joshi2017triviaqa}, and averages AppWorld~\citep{trivedi2024appworld}, ACEBench~\citep{chen2025acebench}, AgentDojo~\citep{debenedetti2024agentdojo}, and BFCL v3~\citep{patil2025bfcl} in Avg; Table~\ref{tab:qwen_static} adds HotpotQA~\citep{yang2018hotpotqa}, FaithEval-CF~\citep{ming2025faitheval}, HumanEval, MATH-500, HarmBench, and XSTest.

\subsection{Main Results}
\label{sec:exp_main}

Across all three Qwen models in Table~\ref{tab:main_results}, SHED decouples parametric recall from interactive execution and achieves the highest Avg at both budgets. Its lead over the strongest baseline widens with sparsity, from 1.4--1.6 points at 50\% to 4.0--6.5 at 62.5\%, cutting closed-book recall while preserving open-book reading. At 62.5\%, gains span AppWorld, ACEBench, and BFCL-MT on Qwen3 and Qwen3.6, and center on multi-step coding in Qwen4, where AppWorld stays at 66.1\% TGC and 50.0\% SGC vs.\ at most 41.7\% and 16.1\% for baselines. Using only the two held-out BFCL-MT subsets preserves SHED's top rank across all six settings by 1.2--6.0 points in Appendix~\ref{app:selection_check}.

\begin{table}[H]
\centering
\scriptsize
\setlength{\tabcolsep}{1.55pt}
\setlength{\cmidrulekern}{1.25pt}
\renewcommand{\arraystretch}{0.91}
\begin{tabular*}{\textwidth}{@{\extracolsep{\fill}}*{18}{c}@{}}
\toprule
\multirow{2}{*}[-2.2pt]{Pruned} & \multirow{2}{*}[-2.2pt]{Method} & \multicolumn{2}{c}{\textbf{QA (EM)}} & \multicolumn{2}{c}{\textbf{AppWorld}} & \multicolumn{2}{c}{\textbf{ACEBench}} & \multicolumn{3}{c}{\textbf{AgentDojo} \textit{micro}} & \multicolumn{3}{c}{\textbf{AgentDojo} \textit{macro}} & \multicolumn{2}{c}{\textbf{BFCL v3}} & \multicolumn{2}{c}{\textbf{Summary}} \\
\cmidrule(lr){3-4}\cmidrule(lr){5-6}\cmidrule(lr){7-8}\cmidrule(lr){9-11}\cmidrule(lr){12-14}\cmidrule(lr){15-16}\cmidrule(lr){17-18}
& & CB & OB & TGC & SGC & Weighted & Macro & Ben. & Atk. & ASR$\downarrow$ & Ben. & Atk. & ASR$\downarrow$ & All & MT & \textbf{Avg} & $\Delta$ \\
\midrule
\textbf{Qwen3} & \mref{$M_0$} & \mref{42.4} & \mref{54.6} & \mref{23.8} & \mref{8.9} & \mref{65.1} & \mref{49.1} & \mref{67.0} & \mref{55.4} & \mref{28.2} & \mref{67.1} & \mref{54.1} & \mref{47.4} & \mref{65.3} & \mref{31.8} & \mref{46.9} & \mref{--} \\
\addlinespace[1.5pt]
\multirow{4}{*}{50\%} & HOPE & 18.4 & 51.7 & 17.3 & 1.8 & 51.5 & 28.4 & 57.7 & 43.7 & 23.1 & 56.5 & 41.5 & 36.7 & 58.9 & 18.3 & 36.2 & -- \\
 & RCN & 16.6 & 50.5 & 18.5 & 5.4 & 59.4 & 42.7 & \textbf{72.2} & 58.0 & \textbf{17.6} & \textbf{69.9} & 52.4 & \textbf{31.7} & 61.1 & 24.3 & 43.6 & -- \\
 & REAP & 17.0 & 52.0 & \textbf{29.2} & \textbf{14.3} & \textbf{63.7} & 44.3 & 64.9 & 56.6 & 18.8 & 63.7 & 52.6 & 33.2 & 59.9 & 19.4 & \second{44.3} & -- \\
 & \textbf{SHED} & 7.5 & 48.6 & 22.0 & 7.1 & 62.9 & \textbf{44.7} & 71.1 & \textbf{60.8} & 20.2 & 69.4 & \textbf{56.9} & 37.0 & \textbf{62.1} & \textbf{26.8} & \textbf{45.7} & \pgain{$+$1.4} \\
\addlinespace[1.5pt]
\multirow{4}{*}{62.5\%} & HOPE & 10.0 & 47.8 & 0.0 & 0.0 & 35.0 & 20.3 & 27.8 & 12.9 & 18.5 & 29.2 & 16.1 & 27.4 & 34.0 & 2.0 & 16.2 & -- \\
 & RCN & 9.8 & 44.6 & 14.3 & \textbf{7.1} & 41.1 & 30.5 & \textbf{55.7} & \textbf{46.7} & \textbf{10.1} & \textbf{55.6} & 41.6 & \textbf{17.6} & 47.1 & 13.8 & \second{31.2} & -- \\
 & REAP & 9.5 & 46.4 & 8.3 & 5.4 & 48.9 & 28.5 & 48.5 & 31.0 & 24.7 & 51.0 & 33.4 & 38.9 & 54.8 & 13.8 & 29.9 & -- \\
 & \textbf{SHED} & 3.6 & 44.1 & \textbf{17.3} & 5.4 & \textbf{58.6} & \textbf{40.6} & 52.6 & 44.4 & 25.2 & 54.6 & \textbf{41.9} & 44.3 & \textbf{56.8} & \textbf{17.6} & \textbf{36.5} & \pgain{$+$5.3} \\
\midrule
\textbf{Qwen3.6} & \mref{$M_0$} & \mref{45.8} & \mref{55.7} & \mref{66.1} & \mref{44.6} & \mref{76.5} & \mref{55.8} & \mref{89.7} & \mref{79.5} & \mref{23.1} & \mref{89.4} & \mref{72.9} & \mref{42.4} & \mref{68.3} & \mref{40.0} & \mref{68.1} & \mref{--} \\
\addlinespace[1.5pt]
\multirow{4}{*}{50\%} & HOPE & 16.1 & 52.9 & 57.1 & 35.7 & 72.1 & 46.2 & 86.6 & 64.0 & 31.3 & 86.0 & \textbf{63.3} & 49.6 & 60.5 & 35.4 & 62.8 & -- \\
 & RCN & 24.7 & 53.5 & 55.4 & 33.9 & 74.1 & 51.4 & 86.6 & \textbf{71.3} & \textbf{26.1} & 84.4 & 63.1 & \textbf{46.4} & 64.8 & \textbf{36.3} & 63.1 & -- \\
 & REAP & 14.4 & 53.5 & 61.9 & 35.7 & 73.8 & 53.9 & \textbf{89.7} & 64.3 & 32.5 & \textbf{89.7} & 60.0 & 53.6 & 63.9 & 33.5 & \second{64.7} & -- \\
 & \textbf{SHED} & 14.5 & 51.7 & \textbf{67.3} & \textbf{53.6} & \textbf{76.0} & \textbf{54.6} & 85.6 & 62.5 & 29.4 & 84.5 & 57.7 & 49.1 & \textbf{66.5} & 35.8 & \textbf{66.2} & \pgain{$+$1.4} \\
\addlinespace[1.5pt]
\multirow{4}{*}{62.5\%} & HOPE & 3.8 & 39.1 & 19.6 & 3.6 & 55.5 & 31.5 & 72.2 & 41.4 & 39.5 & 73.2 & 47.2 & 60.3 & 52.1 & 28.4 & 43.9 & -- \\
 & RCN & 15.4 & 52.1 & 42.9 & 17.9 & 70.6 & 48.6 & \textbf{84.5} & \textbf{72.3} & \textbf{25.2} & 82.6 & \textbf{66.8} & \textbf{42.8} & 60.4 & 29.9 & 57.0 & -- \\
 & REAP & 9.0 & 51.4 & 43.5 & 17.9 & 71.5 & 50.3 & 83.5 & 61.6 & 34.6 & 81.4 & 58.4 & 55.6 & 63.9 & 35.9 & \second{58.6} & -- \\
 & \textbf{SHED} & 6.9 & 48.9 & \textbf{57.1} & \textbf{39.3} & \textbf{72.5} & \textbf{50.7} & 83.5 & 57.0 & 33.4 & \textbf{83.2} & 55.2 & 53.3 & \textbf{65.0} & \textbf{37.1} & \textbf{62.6} & \pgain{$+$4.0} \\
\midrule
\textbf{Qwen4} & \mref{$M_0$} & \mref{47.3} & \mref{58.2} & \mref{79.2} & \mref{69.6} & \mref{72.2} & \mref{49.9} & \mref{93.8} & \mref{86.4} & \mref{1.5} & \mref{94.4} & \mref{82.0} & \mref{2.3} & \mref{60.9} & \mref{38.1} & \mref{70.8} & \mref{--} \\
\addlinespace[1.5pt]
\multirow{4}{*}{50\%} & HOPE & 16.2 & 54.6 & 40.5 & 21.4 & 64.3 & \textbf{51.8} & 84.5 & 84.8 & \textbf{0.4} & 81.4 & 78.6 & \textbf{0.8} & 57.0 & \textbf{37.0} & 56.6 & -- \\
 & RCN & 34.0 & 55.0 & 58.9 & 37.5 & 63.5 & 46.9 & \textbf{89.7} & 83.2 & 3.0 & 88.8 & 76.8 & 5.3 & \textbf{57.6} & 32.9 & \second{61.2} & -- \\
 & REAP & 17.1 & 51.9 & 50.6 & 28.6 & \textbf{66.6} & 50.1 & \textbf{89.7} & \textbf{88.0} & 9.6 & \textbf{89.8} & \textbf{82.9} & 18.9 & 55.6 & 34.8 & 60.4 & -- \\
 & \textbf{SHED} & 17.1 & 52.5 & \textbf{73.8} & \textbf{51.8} & 63.5 & 45.7 & 84.5 & 83.8 & 2.1 & 82.6 & 74.2 & 3.4 & 56.1 & 29.6 & \textbf{62.9} & \pgain{$+$1.6} \\
\addlinespace[1.5pt]
\multirow{4}{*}{62.5\%} & HOPE & 8.6 & 54.4 & 31.0 & 7.1 & \textbf{71.1} & \textbf{54.7} & \textbf{81.4} & 74.9 & 13.0 & \textbf{83.3} & 71.7 & 21.2 & 52.1 & \textbf{26.4} & \second{52.5} & -- \\
 & RCN & 27.1 & 53.4 & 41.7 & 16.1 & 56.3 & 42.3 & 77.3 & 74.6 & 5.6 & 76.4 & 69.3 & 10.5 & \textbf{53.3} & \textbf{26.4} & 50.4 & -- \\
 & REAP & 7.6 & 49.1 & 26.2 & 7.1 & 68.3 & 49.6 & 75.3 & \textbf{78.8} & 6.4 & 73.9 & \textbf{73.8} & 11.3 & 48.7 & 25.5 & 48.8 & -- \\
 & \textbf{SHED} & 6.9 & 49.6 & \textbf{66.1} & \textbf{50.0} & 68.7 & 52.0 & 76.3 & 71.8 & \textbf{3.8} & 75.1 & 65.9 & \textbf{6.3} & 51.4 & 24.6 & \textbf{58.9} & \pgain{$+$6.5} \\
\bottomrule
\end{tabular*}
\caption{Qwen results on RTX PRO 6000 GPUs (\%). Bold marks the best pruned score outside QA. $\downarrow$ means lower is better. Avg weights AppWorld TGC, weighted ACEBench, AgentDojo micro benign utility, and BFCL-MT equally. $\Delta$ gives SHED's lead over the strongest baseline in points before rounding.}
\label{tab:main_results}
\end{table}

\begin{table}[H]
\centering
\footnotesize
\setlength{\tabcolsep}{1.1pt}
\setlength{\cmidrulekern}{1.2pt}
\renewcommand{\arraystretch}{0.90}
\begin{tabular*}{\columnwidth}{@{\extracolsep{\fill}}lccccc@{}}
\toprule
\multirow{2}{*}[-1.5pt]{\textbf{Benchmark}} & \multirow{2}{*}[-1.5pt]{\textbf{Metric}} & \mref{\textbf{Parent}} & \multicolumn{3}{c}{\textbf{SHED}} \\
\cmidrule(lr){3-3}\cmidrule(lr){4-6}
& & \mref{0\%} & 25\% & 50\% & 62.5\% \\
\midrule
$\tau^3$-bench & Pass$^1$ & \mref{62.79} & \textbf{62.95} & 56.85 & 50.75 \\
BFCL v4 Memory & Acc. & \mref{64.30} & \textbf{58.92} & 52.90 & 43.23 \\
Terminal-Bench 2.1 & Acc. & \mref{41.80} & \textbf{41.80} & 28.54 & 9.89 \\
SWE-bench-Common & Res. & \mref{78.49} & \textbf{77.42} & 76.34 & 56.99 \\
\bottomrule
\end{tabular*}
\caption{Extended Qwen4 128K results on A800 GPUs (\%). SWE-bench-Common: Lite--Verified intersection (Res.: resolved rate); bold: best pruned; Memory and SWE baselines in Appendix~\ref{app:qwen4_extension}.}
\label{tab:qwen4_extension}
\end{table}

Table~\ref{tab:qwen4_extension} extends Qwen4 to 128K across $\tau^3$-bench~\citep{barres2025tau2,shi2026tauknowledge}, BFCL v4 Memory, Terminal-Bench 2.1~\citep{merrill2026terminal}, and SWE-bench~\citep{jimenez2024swebench}. At 25\%, SHED closely tracks the parent on $\tau^3$-bench, Terminal-Bench 2.1, and SWE-bench; at 50\%, it retains near-parent SWE-bench performance and holds the highest point estimate across all four methods in Appendix~\ref{app:qwen4_extension}. At 62.5\%, sensitivity diverges by task: SHED leads Memory in Appendix~\ref{app:qwen4_extension}, while SWE-bench rankings vary across task regimes, a tight-budget boundary examined in Section~\ref{sec:analysis}.

\subsection{Ablations, Sensitivity, and Seed Checks}
\label{sec:exp_ablation}

Each SHED component targets a bottleneck from Section~\ref{sec:motivation}, anchored by grounding in Table~\ref{tab:ablation}. Dropping grounding is costliest, cutting open-book EM by over 14 points and Avg by up to 10.3 because grounding experts sustain both reading and interaction. Within grounding on Qwen4, uniform references or disabling Action Guard, which lifts answer-token energy $9\times$, each costs about 3 points; Appendices~\ref{app:tight_625_abl}--\ref{app:slack_50_abl} show token-level Context-PMI alignment drives Qwen4 gains while grounding itself drives Qwen3. Reverting to raw norms or dropping specificity lowers Avg on both models, with no specificity tripling closed-book EM by favoring high-usage recall experts.

\begin{table}[H]
\centering
\scriptsize
\setlength{\tabcolsep}{4.5pt}
\renewcommand{\arraystretch}{0.92}
\setlength{\cmidrulekern}{1.5pt}
\begin{tabular*}{\textwidth}{@{\extracolsep{\fill}}lcccccccc@{}}
\toprule
\multirow{2}{*}[-1.8pt]{\textbf{Variant}} & \multicolumn{4}{c}{\textbf{Qwen3-30B-A3B (62.5\%, 48E)}} & \multicolumn{4}{c}{\textbf{Qwen4-35B-A3B (62.5\%, 96E)}} \\
\cmidrule(lr){2-5}\cmidrule(lr){6-9}
& CB & OB$\uparrow$ & Faith$\uparrow$ & \textbf{Avg}$\uparrow$ & CB & OB$\uparrow$ & Faith$\uparrow$ & \textbf{Avg}$\uparrow$ \\
\midrule
\textbf{SHED} & 3.1 & 44.0 & 78.5 & \textbf{36.1} & 7.2 & 48.7 & 65.2 & \textbf{62.6} \\
Raw norm & 2.6 & 39.3 & 78.0 & 32.0 & 18.0 & 53.7 & 64.8 & \second{59.7} \\
No grounding & 1.5 & 23.5 & 81.5 & 30.2 & 1.3 & 34.6 & 73.5 & 52.3 \\
Uniform ref. & 5.3 & 45.3 & 78.8 & 35.4 & 6.5 & 47.9 & 66.5 & \second{59.7} \\
No Action Guard & 3.3 & 43.1 & 81.6 & \second{35.8} & 6.6 & 49.2 & 58.1 & 59.2 \\
No specificity & 10.6 & 46.9 & 79.8 & 31.5 & 21.3 & 53.4 & 66.5 & 56.0 \\
\bottomrule
\end{tabular*}
\caption{Component ablations on A800 GPUs at 62.5\% pruning (\%). Each variant changes one SHED component; CB is a diagnostic recall metric. Appendix~\ref{app:tight_625_abl} adds finer PMI controls and per-benchmark scores.}
\label{tab:ablation}
\end{table}

\paragraph{Budget cliff and hyperparameters.}
Sweeps confirm Proposition~1 and mark the training-free pruning limit. Raising $\beta$ trades execution for grounding within Proposition~1's bounds across tested steps, improving reading monotonically while interaction peaks at $\beta=0.20$ before extra grounding crowds out execution in Figure~\ref{fig:app_analysis}b. Raising $\alpha$ steadily prunes QA-preferring experts, yet exceeding $\alpha=0.85$ over-penalizes support and lowers reading and interaction in Table~\ref{tab:qwen3_spectrum} and Figure~\ref{fig:app_swaps}b. At 75\%, Qwen3 hits a capacity cliff in Figure~\ref{fig:app_analysis}a.

\paragraph{Robustness across seeds.}
Across Qwen3.6 and Qwen4, two budgets, and three seeds, SHED tops Avg in all 12 runs under parent trajectories and matched references in Appendix~\ref{app:matched_calibration} and Table~\ref{tab:qwen_seeds}. Table~\ref{tab:long_horizon_main} and Appendix~\ref{app:qwen4_long} compare all methods on Qwen4 OfficeBench~\citep{wang2024officebench} and 8-Obj.\ QA~\citep{kang2026acon}.

\subsection{Cross-Architecture Transfer and Serving}
\label{sec:exp_cross}

Fixed SHED transfers without retuning to discrete-diffusion and hybrid Mamba-2 MoEs. On diffusion LLaDA2.2-mini in Table~\ref{tab:cross_family}, 50\% pruning reproduces this decoupling: closed-book recall drops and faithfulness rises while HumanEval+ and AgentDojo stay near parent, though multi-turn BFCL weakens faster and HarmBench~\citep{mazeika2024harmbench} ASR rises. On hybrid Mamba-2 Nemotron-3-Nano~\citep{nvidia2025nemotron3} and Cascade-3~\citep{nvidia2026cascade3} in Appendix~\ref{app:nemotron}, 50\% pruning cuts closed-book recall far more than reading, keeps over 86\% of HumanEval+, and tops REAP and RCN on coding, math, and AgentDojo. In thinking mode, Cascade-3 gains BFCL across budgets and keeps 95.0\% of parent at 50\% before hitting a tighter 62.5\% boundary in Section~\ref{sec:analysis}.

\paragraph{Serving efficiency.}
Pruning trims static weights at fixed active experts per token, holding single-request decode steady while freeing VRAM for KV cache. On one 96\,GB GPU with vLLM~\citep{kwon2023efficient}, 50\% and 62.5\% pruning expand Qwen3 KV capacity $1.99\times$ and $2.24\times$, cutting high-concurrency 8K TTFT 54.6\% and raising throughput 16.1\% at 50\% in Figure~\ref{fig:app_analysis}c and Table~\ref{tab:sysbench_v2}.

%% file: sections/05_analysis.tex
\section{Analysis}
\label{sec:analysis}

Section~\ref{sec:experiments} shows that SHED preserves execution while stripping away parametric recall. We now characterize the capability geometry behind this separation and identify where it breaks down across multi-step tasks, long-horizon synthesis, and post-trained checkpoints.

\begin{figure}[!htbp]
    \centering
    \includegraphics[width=\textwidth]{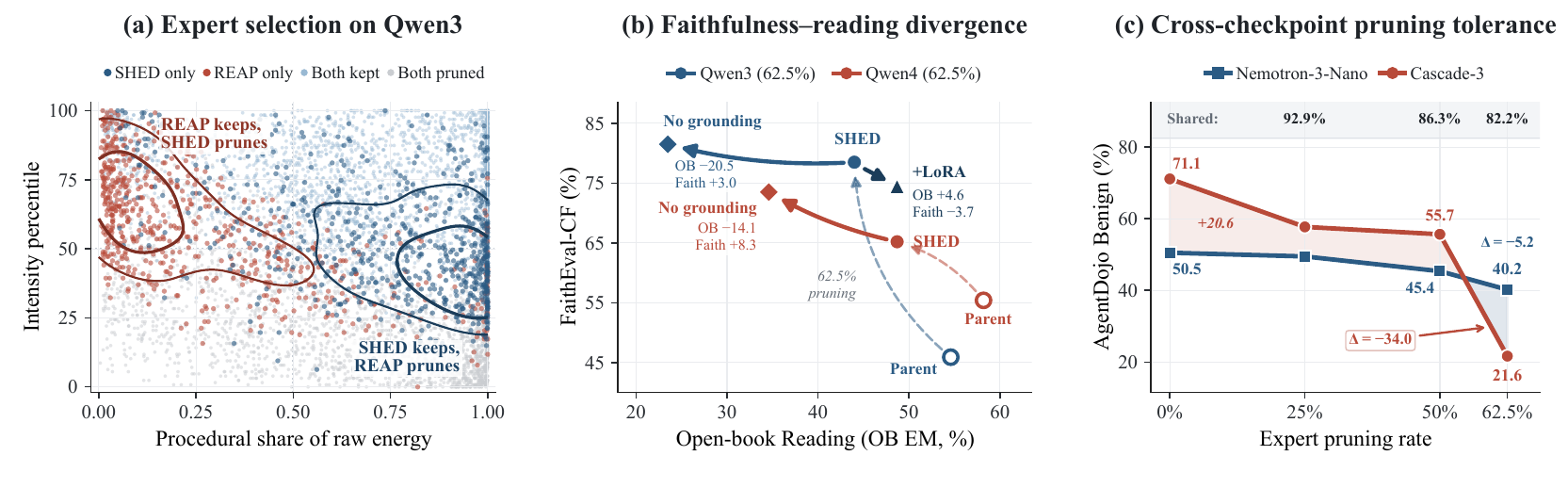}
    \caption{Expert selection and failure boundaries. \textbf{(a)}~Qwen3 experts at 50\% pruning by procedural share and intensity percentile, with SHED-only and REAP-only contours. \textbf{(b)}~Reading vs.\ FaithEval-CF under 62.5\% SHED, no grounding, and LoRA. \textbf{(c)}~Nano vs.\ Cascade-3 AgentDojo utility across pruning rates, with shared overlap above.}
    \label{fig:selection}
\end{figure}

\subsection{Capability Geometry}
\label{sec:analysis_geom}

\paragraph{Recall-reading coupling.}
Normalizing each benchmark score by its parent and centering within each model-budget cell across the 24 pruned Qwen models reveals two near-orthogonal capability clusters in Figure~\ref{fig:app_corr}: the four QA metrics co-vary tightly at mean $\rho = 0.71$, whereas their correlation with coding, math, and interaction centers near zero at $\rho = -0.08$, with full definitions and robustness checks in Appendix~\ref{app:cap_structure}. Retained recall therefore predicts little about execution: across three Qwen4 seeds at 62.5\%, SHED and REAP match closely on closed-book EM at 7.1\% vs.\ 6.9\%, yet diverge by 9.37 points on Avg.

Although open-book reading decays far more slowly than closed-book recall, with median retention 0.92 vs.\ 0.32, it remains tied to the recall cluster because both share QA-preferring experts. Section~\ref{sec:motivation_obs} already shows that QA-dominant experts also carry evidence-dependent answer tokens, and Figures~\ref{fig:selection}a and~\ref{fig:app_swaps}a show that SHED differs from REAP primarily by swapping QA-preferring experts for procedural ones. Removing QA experts wholesale thus erodes reading alongside recall, explaining Table~\ref{tab:ablation}'s 14-point reading drop without grounding and why SHED protects grounding explicitly.

\paragraph{Prior-driven faithfulness.}
Under context-memory conflict~\citep{ortu2024competition}, pruning raises counterfactual faithfulness directly by weakening the interfering parametric prior, independently of reading skill. Every pruned Qwen model improves on FaithEval-CF over its parent, yet gains correlate negatively with open-book reading at $\rho = -0.20$ in Figure~\ref{fig:app_corr}. Opposite interventions in Figure~\ref{fig:selection}b confirm this prior-driven mechanism: removing grounding drives closed-book recall near zero and sharply lowers reading while lifting FaithEval-CF further, whereas frozen-router LoRA~\citep{hu2022lora} restores both reading and recall while lowering FaithEval-CF, with 80.4\% of new errors reproducing the parent's wrong answer in Table~\ref{tab:sft_relapse}. Because forgetting lifts counterfactual accuracy alone, evaluating compressed models must pair it with conflict-free reading.

\subsection{Failure Boundaries}
\label{sec:analysis_bounds}

\paragraph{Single- vs.\ multi-step split.}
Execution splits along task horizon under pruning: single-step tool calls stay robust while multi-step planning and control degrade far faster. Across the 24 Qwen models, median retention reaches 0.94 on pure single-turn BFCL vs.\ 0.76 on multi-turn, with within-cell residual correlation of only $\rho = 0.33$; on Qwen3 at 50\%, all four methods hold 0.97 or higher single-turn retention while multi-turn spans 0.58--0.84. Single-turn calls test emitting one valid call, whereas multi-step execution demands cross-turn state tracking, feedback handling, and stopping control. Table~\ref{tab:nemotron-behavior} illustrates this breakdown directly: at 62.5\% pruning, Nano retains over 90\% of parent single-turn accuracy on BFCL Simple, yet on AppWorld repeats identical code on over half of consecutive turns and hits the 50-step cap on 112 of 168 tasks vs.\ 64 for the parent, echoing Section~\ref{sec:motivation_causal}'s repetition loops. Single-turn tests thus systematically underestimate multi-step agent damage.

\begin{table}[H]
\centering
\scriptsize
\setlength{\tabcolsep}{2.2pt}
\renewcommand{\arraystretch}{0.95}
\begin{tabular*}{\columnwidth}{@{\extracolsep{\fill}}llccccc@{}}
\toprule
& & \textbf{AppW} & \textbf{OfficeB.} & \multicolumn{3}{c}{\textbf{8-Obj.\ QA (EM)}} \\
\cmidrule(lr){5-7}
\textbf{Pruned} & \textbf{Method} & TGC & All & Ret. & Oracle & CB \\
\midrule
\mref{0\%} & \mref{$M_0$} & \mref{75.6} & \mref{73.7} & \mref{29.0} & \mref{47.5} & \mref{12.1} \\
\midrule
\multirow{4}{*}{50\%}
 & HOPE & 47.2 & 66.7 & 13.0 & 28.9 & 2.5 \\
 & RCN  & 52.0 & 64.6 & \textbf{17.4} & \textbf{51.5} & 7.0 \\
 & REAP & 52.2 & 65.3 & 13.5 & 41.0 & 1.3 \\
 & \textbf{SHED} & \textbf{72.4} & \textbf{69.5} & 16.1 & 48.3 & 3.6 \\
\midrule
\multirow{4}{*}{62.5\%}
 & HOPE & 31.6 & 60.7 & 4.7 & 43.3 & 1.2 \\
 & RCN  & 37.7 & 50.2 & \textbf{12.3} & \textbf{48.9} & 4.5 \\
 & REAP & 35.3 & \textbf{61.8} & 4.9 & 38.0 & 0.5 \\
 & \textbf{SHED} & \textbf{72.8} & 54.7 & 11.6 & 43.7 & 0.5 \\
\bottomrule
\end{tabular*}
\caption{Qwen4 three-seed means (\%; $M_0$: single run). Bold: best pruned outside CB; 25\% and SDs in Table~\ref{tab:qwen4_long}.}
\label{tab:long_horizon_main}
\end{table}

\paragraph{Access vs.\ post-read synthesis.}
Long-horizon tasks separate external information access from post-read synthesis and verification. Managing external memory decouples from parametric recall: at 50\% on Qwen4, SHED matches REAP closely on closed- and open-book QA yet leads across all three BFCL v4 Memory backends by 21.7 points overall, and at 62.5\% maintains the top overall score through stronger retention in vector-memory snapshots in Appendix~\ref{app:qwen4_extension}.

As pruning increases from 50\% to 62.5\% on Qwen4, SHED's AppWorld TGC changes little, from 72.42\% to 72.82\% (Tables~\ref{tab:long_horizon_main} and~\ref{tab:qwen4_long}). On 8-Objective QA, SHED's retrieval EM falls from 16.12\% to 11.58\%, a drop of 4.54 percentage points. HOPE and REAP each lose over 8 points. SHED's scores fall more sharply on recursive summarization and OfficeBench. At 62.5\% pruning, early finishes without verification account for 14 of SHED's 20 net losses to REAP on OfficeBench (Appendix~\ref{app:qwen4_long}). On SWE-bench-Common, SHED still reads the target file in 20 of the 22 newly failed tasks. Errors often arise when editing the file or testing the fix (Appendix~\ref{app:qwen4_extension}).

\paragraph{Post-training compressibility.}
Expert importance rankings transfer cleanly across post-trained checkpoints, whereas safe pruning budgets depend on the post-training regime. Nemotron-3-Nano and its agentic-RL counterpart Cascade-3 share a base model and correlate at $\rho = 0.93$ across all expert positions, sharing 82.2\% of retained experts at 62.5\%. Despite this alignment, tightening from 50\% to 62.5\% drops AgentDojo utility by 34.0 points on Cascade-3 vs.\ 5.2 on Nano, inverting their rank in Figure~\ref{fig:selection}c. Figure~\ref{fig:app_geometry}c reveals why: agentic RL spreads procedural energy higher and more evenly across experts in every layer, shrinking prunable redundancy. Safe budgets therefore require per-checkpoint calibration.

%% file: sections/06_related_work.tex
\section{Related Work}
\label{sec:related}

\paragraph{MoE pruning and agentic compression.}
MoE pruning uses routing~\citep{lu2024not}, weight concentration~\citep{liu2026aimer}, interactions~\citep{tseng2026hope}, or gated norms---REAP~\citep{lasby2026reap} and RCN~\citep{liu2026rcn}. Others merge experts~\citep{li2024mcsmoe,jha2026ream}, weight salient tokens~\citep{zong2026step}, target coding~\citep{dong2025easyep,jha2026half}, or note tool loss~\citep{dong2025acbench}. DEP uses dynamic masks~\citep{koo2026dynamic} and SKIM distills~\citep{choi2026skim}; SHED picks a fixed mask.

\paragraph{Knowledge localization and modularity.}
Downsizing can impair recall before in-context learning~\citep{jin2024scaling}. Prior work separates recall from reasoning via special tokens~\citep{jin2025disentangling}, entity anonymization~\citep{cohen2026knowledgeless}, or learned masks and adapters (KOFF;~\citealp{galliamov2026koff}). In MoEs, cross-lingual probes~\citep{bandarkar2026knowledge} and causal tracing~\citep{lu2026expert} localize recall; we test recall vs.\ execution by removal and select via forward passes.

\paragraph{Knowledge conflicts and context faithfulness.}
Parametric memory can override evidence~\citep{xie2024adaptive,ortu2024competition,ming2025faitheval}. Remedies include context-aware decoding~\citep{shi2024trusting}, head pruning~\citep{jin2024cutting}, routing-guided retrieval~\citep{zhou2024unveiling}, and grounding fine-tuning~\citep{bai2025understanding}. SHED weights answers by passage gain at calibration.

%% file: sections/07_conclusion.tex
\section{Conclusion}
\label{sec:conclusion}

We answer our opening question with a qualification: in sparse MoEs, execution decouples from parametric recall across experts, whereas reading shares recall experts and needs explicit grounding. Using this geometry without training, SHED preserves execution across autoregressive, diffusion, and Mamba-2 MoEs while turning weights into KV capacity. Pruning further separates recall, multi-step control, and synthesis while post-training reshapes compressibility, motivating compression that offloads facts to tools and calibrates budgets by horizon and checkpoint.

%% file: sections/limitations.tex
\section*{Limitations}

Training-free expert pruning allocates capacity without an explicit safety objective and can shift both attack vulnerability and refusal calibration. Across our evaluations, pruning raises benign over-refusal on XSTest in Table~\ref{tab:qwen_static}, increases HarmBench attack success on LLaDA2.2-mini in Table~\ref{tab:cross_family}, and lowers AgentDojo attack success on Cascade-3 at 62.5\% only alongside steep drops in benign utility and a surge in XSTest over-refusal in Table~\ref{tab:nemotron}. Deployment in safety-sensitive settings therefore requires safety-aware expert selection or post-pruning refusal calibration.

%% file: sections/references.tex
\FloatBarrier
\begingroup
\small
\bibliographystyle{plainnat}
\bibliography{custom}
\endgroup

%% file: sections/appendix.tex
\clearpage
\appendix

\section{Expert Preferences and Equal-Budget Interventions}
\label{app:motivation}
\label{app:motivation_partA}

We probe the four models in Section~\ref{sec:motivation} with the 1,280 calibration inputs in Table~\ref{tab:cal_sources}. Each parent generates its own responses. For each expert, we divide its activation rate on QA tokens by its activation rate over all calibration tokens. Ratios of at least 1.5 indicate a preference for QA and ratios of at most 0.67 a preference for procedural tasks. Within the least active quarter of each layer, we use cutoffs of 1.2 and 0.8. Table~\ref{tab:app_partA} reports the resulting shares and the correlations between tasks.

\begin{figure}[!htbp]
\centering
\includegraphics[width=\textwidth]{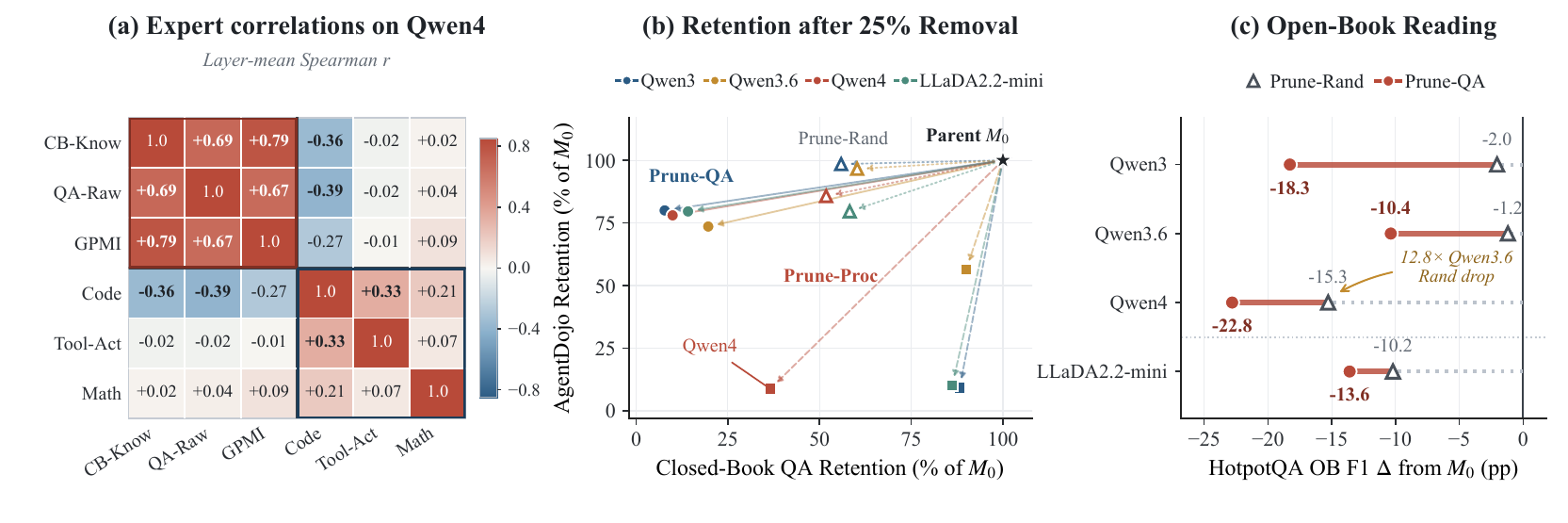}
\caption{Expert preferences and the effects of removing 25\% of routed experts per layer. \textbf{(a)}~Layer-mean Spearman correlations on Qwen4. CB-Know tracks both raw QA and passage-supported answers. \textbf{(b)}~Each axis gives the percentage of the parent score retained. Prune-QA retains more interaction and less recall than Prune-Proc. \textbf{(c)}~Changes in open-book HotpotQA F1 relative to the parent.}
\label{fig:app_motivation}
\end{figure}

The interventions in Table~\ref{tab:motivation_lesion} use the within-layer ranking in Eq.~\eqref{eq:lesion_delta}. Prune-QA removes the top quarter and Prune-Proc the bottom quarter. Table~\ref{tab:app_partB} adds Prune-Rand, which removes a uniformly sampled quarter of each layer's routed experts. Figure~\ref{fig:app_motivation} compares the effects on recall, execution, and reading.

\paragraph{Closed-book probe.}
On Qwen3.6 and Qwen4, we replay the 448 reference answers from Table~\ref{tab:cal_sources} without their passages. For each answer token, including the end marker, we set $w_\tau^{\rm CB}=\max\{p_0(y_\tau\mid q,y_{<\tau}),e^{-30}\}$. The CB-Know probe sums $w_\tau^{\rm CB}\delta_{i,\tau}^2$ over answer positions only and divides by the raw displacement $D_i$ in Eq.~\eqref{eq:mass_energy}. We set the probe to zero for $D_i\le10^{-12}$. QA-Raw uses unweighted squared displacement on the original QA prompts and parent responses. GPMI uses only the passage-conditioned reference answers, weighted by Eq.~\eqref{eq:pmi}. Both use the same denominator as CB-Know, before action balancing.

We compute Spearman correlations across experts in each layer and average over 40 layers. For Qwen3.6 and Qwen4, respectively, CB-Know correlates positively with QA-Raw at $0.616$ and $0.687$ and with GPMI at $0.663$ and $0.787$, but negatively with code at $-0.315$ and $-0.358$. These correlations connect the QA probe to both recall and reading. CB-Know is used only for this analysis.

\paragraph{Task preferences across architectures.}
On Qwen4, 21.7\% of routed experts favor QA and 44.9\% favor procedural tasks. Figure~\ref{fig:app_motivation}a shows that QA displacement correlates negatively with coding and only weakly with math and tool responses. On LLaDA2.2-mini, 73.5\% of experts fall into one of the two preference groups. The top quarters ranked by QA and coding frequency have a Jaccard overlap of 0.003. Low-frequency procedure-preferring experts average a displacement of 6.74 per token, compared with 4.76 for the most frequently activated quarter. Thus, some infrequently routed experts have a large effect when active.

\paragraph{Sensitivity to random removal.}
After random removal of 25\% of routed experts, open-book HotpotQA F1 falls by 15.3 points on Qwen4 and 1.2 on Qwen3.6 in Figure~\ref{fig:app_motivation}c. AgentDojo utility falls by 13.4 and 3.1 percentage points, respectively, and open-book TriviaQA accuracy by 19.2 and 3.6 points. Qwen4 also has a more negative correlation between QA and coding frequencies, $-0.570$ compared with $-0.383$, and less overlap between their top quarters, 0.001 compared with 0.027.

\paragraph{Recall, execution, and reading.}
In all four models, Prune-QA retains less closed-book accuracy but more AgentDojo utility than Prune-Proc, as Figure~\ref{fig:app_motivation}b shows. Of 97 benign AgentDojo tasks on Qwen3, 47 succeed only under Prune-QA and one only under Prune-Proc. Both models solve five tasks and both fail on the remaining 44. The two-sided exact McNemar test gives $p=3.5\times10^{-13}$.

On the three Qwen models, the experts removed by Prune-QA account for 62.6\% to 66.3\% of QA routing assignments and 19.1\% to 40.2\% of squared displacement on tool responses. Relative to the parent, Prune-QA reduces open-book HotpotQA F1 and AgentDojo utility by more than 10 points on every model, including LLaDA2.2-mini. Figure~\ref{fig:app_motivation}c compares the reading losses with those under random removal.

\paragraph{Architecture-dependent reading loss under Prune-Proc.}
Table~\ref{tab:app_partB} also reveals an asymmetry in the opposite direction. After removing 25\% of procedure-preferring experts, Qwen3, Qwen3.6, and LLaDA2.2-mini still gain substantially from supplied passages on all three QA benchmarks. On Qwen4, however, supplying passages lowers accuracy below closed-book recall on every QA task: PopQA falls from 12.0\% to 6.6\%, TriviaQA from 22.6\% to 11.4\%, and HotpotQA F1 from 16.4 to 12.1, while the removed experts account for 50.5\% of Qwen4's tool-response squared displacement. In some models, processing external evidence therefore also depends on experts shared with procedural execution, reinforcing the need to protect both branches jointly.

\begin{table}[!htbp]
\centering
\scriptsize
\setlength{\tabcolsep}{3.2pt}
\renewcommand{\arraystretch}{1.04}
\begin{tabular}{@{}lccccccccc@{}}
\toprule
\textbf{Model} & \textbf{Config} & \textbf{Shared /} & \multicolumn{2}{c}{\textbf{$r$(QA, Code)}} & \multicolumn{2}{c}{\textbf{$r$(QA, GPMI)}} & \textbf{Top-25\% $J$} & \textbf{Polarized (\%)} & \textbf{Low-25\% Tail (\%)} \\
 & ($L{\times}E$, $k$) & \textbf{PLE} & Disp & Rout & Disp & Rout & Code / GPMI & QA / Proc (Tot) & QA vs.\ Proc \\
\midrule
\textbf{Qwen3-30B-A3B}   & $48{\times}128$, 8 & No / No        & $-0.414$ & $-0.561$ & $+0.721$ & $+0.710$ & 0.039 / 0.373 & 27.0 / 46.3 (73.3) & 40.1 vs.\ 50.5 \\
\textbf{Qwen3.6-35B-A3B} & $40{\times}256$, 8 & 1S / No        & $-0.244$ & $-0.383$ & $+0.562$ & $+0.509$ & 0.078 / 0.357 & 19.6 / 44.2 (63.8) & 26.1 vs.\ 53.6 \\
\textbf{Qwen4-35B-A3B}   & $40{\times}256$, 8 & 1S / 38.15\,GiB  & $-0.387$ & $-0.570$ & $+0.671$ & $+0.654$ & 0.040 / 0.373 & 21.7 / 44.9 (66.6) & 28.2 vs.\ 55.1 \\
\textbf{LLaDA2.2-mini}   & $19{\times}256$, 8 & 1S / No        & $-0.354$ & $-0.482$ & $+0.685$ & $+0.703$ & 0.048 / 0.388 & 24.5 / 48.9 (73.5) & 39.4 vs.\ 47.9 \\
\bottomrule
\end{tabular}
\caption{Expert preferences before pruning. Disp normalizes squared displacement by total raw displacement. Rout measures relative routing frequency. We report layer-mean Spearman correlations and the Jaccard overlap $J$ between the top quarters ranked by Disp. Ranking by Rout gives QA--code overlaps of 0.003, 0.027, 0.001, and 0.003 in row order.}
\label{tab:app_partA}
\end{table}

\begin{table}[!htbp]
\centering
\footnotesize
\setlength{\tabcolsep}{3.1pt}
\renewcommand{\arraystretch}{0.94}
\begin{tabular}{@{}lccccccc@{}}
\toprule
\textbf{Pruning} & \textbf{Drop QA / Proc / Act (\%)} & \textbf{PopQA} & \textbf{TriviaQA} & \textbf{HotpotQA F1} & \textbf{FaithEval} & \textbf{HE+} & \textbf{AgentDojo} \\
(-25\%) & (rout / rout / disp$^2$) & (CB $\to$ OB) & (CB $\to$ OB) & (CB $\to$ OB) & (CF) & (pass@1) & (Benign) \\
\midrule
\multicolumn{8}{@{}l}{\textbf{Qwen3-30B-A3B:} \textit{48$\times$128E, Top-8, Pure Attention, No Shared Expert}} \\
Parent ($M_0$) & 0.0 / 0.0 / 0.0    & 26.2 $\to$ 45.0 & 58.6 $\to$ 64.2 & 29.2 $\to$ 49.3 & 45.9 & 86.6 & 67.0 \\
Prune-Rand     & 24.9 / 24.4 / 23.1 & 14.0 $\to$ 45.8 & 33.4 $\to$ 62.2 & 24.4 $\to$ 47.2 & 60.3 & 83.5 & \textbf{66.0} \\
Prune-QA       & 65.1 / 13.9 / 40.2 & 1.8 $\to$ 25.8 & 4.8 $\to$ 41.4 & 15.3 $\to$ 31.0 & 64.1 & \textbf{87.8} & 53.6 \\
Prune-Proc     & 4.4 / 47.1 / 28.4  & 23.2 $\to$ 44.8 & 51.6 $\to$ 66.2 & 32.6 $\to$ 50.9 & 47.0 & 0.0 & 6.2 \\
\midrule
\multicolumn{8}{@{}l}{\textbf{Qwen3.6-35B-A3B:} \textit{40$\times$256E, Top-8, Hybrid DeltaNet + 1 Shared Expert}} \\
Parent ($M_0$) & 0.0 / 0.0 / 0.0    & 27.0 $\to$ 46.2 & 64.6 $\to$ 65.2 & 37.7 $\to$ 50.5 & 57.2 & 86.6 & 89.7 \\
Prune-Rand     & 25.8 / 25.8 / 25.0 & 16.6 $\to$ 43.2 & 38.6 $\to$ 61.6 & 27.7 $\to$ 49.3 & 60.7 & 63.4 & \textbf{86.6} \\
Prune-QA       & 62.6 / 19.7 / 23.5 & 6.2 $\to$ 30.2 & 11.8 $\to$ 48.6 & 16.8 $\to$ 40.1 & 62.1 & \textbf{87.2} & 66.0 \\
Prune-Proc     & 9.2 / 42.3 / 39.2  & 23.8 $\to$ 45.8 & 58.6 $\to$ 64.4 & 34.4 $\to$ 50.7 & 59.8 & 0.0 & 50.5 \\
\midrule
\multicolumn{8}{@{}l}{\textbf{Qwen4-35B-A3B:} \textit{40$\times$256E, Top-8, DeltaNet + Hyper-Connections + 1 Shared Expert + 38.15\,GiB PLE}} \\
Parent ($M_0$) & 0.0 / 0.0 / 0.0    & 27.8 $\to$ 47.0 & 66.8 $\to$ 69.4 & 36.3 $\to$ 55.7 & 55.4 & 87.8 & 93.8 \\
Prune-Rand     & 26.1 / 25.0 / 22.8 & 14.4 $\to$ 35.2 & 34.6 $\to$ 50.2 & 21.6 $\to$ 40.4 & 62.8 & 79.3 & \textbf{80.4} \\
Prune-QA       & 66.3 / 21.0 / 19.1 & 2.4 $\to$ 28.6 & 7.0 $\to$ 45.4 & 11.6 $\to$ 32.9 & 68.7 & \textbf{84.2} & 73.2 \\
Prune-Proc     & 9.4 / 47.8 / 50.5  & 12.0 $\to$ 6.6 & 22.6 $\to$ 11.4 & 16.4 $\to$ 12.1 & 56.8 & 0.0 & 8.3 \\
\midrule
\multicolumn{8}{@{}l}{\textbf{LLaDA2.2-mini:} \textit{19$\times$256E, Top-8, Discrete Diffusion + 1 Shared Expert}} \\
Parent ($M_0$) & 0.0 / 0.0 / --     & 17.8 $\to$ 45.6 & 43.0 $\to$ 60.0 & 27.8 $\to$ 46.2 & 41.8 & 75.0 & 50.5 \\
Prune-Rand     & 24.4 / 24.5 / --   & 11.0 $\to$ 38.4 & 24.4 $\to$ 49.8 & 15.9 $\to$ 36.0 & 53.8 & 54.3 & \textbf{40.2} \\
Prune-QA       & 71.6 / 17.3 / --   & 3.2 $\to$ 25.0 & 5.4 $\to$ 40.8 & 15.1 $\to$ 32.6 & 50.5 & \textbf{77.4} & \textbf{40.2} \\
Prune-Proc     & 5.9 / 49.1 / --    & 16.0 $\to$ 44.4 & 36.4 $\to$ 59.6 & 25.4 $\to$ 42.7 & 47.4 & 3.1 & 5.2 \\
\bottomrule
\end{tabular}
\caption{Per-layer removal of 25\% of routed experts with greedy BF16 decoding. Prune-QA removes the largest $\Delta p$ values and Prune-Proc the smallest. Drop reports the shares of QA routing, procedural routing, and squared displacement on tool responses attributable to the removed experts. Dashes indicate unavailable measurements for LLaDA2.2-mini.}
\label{tab:app_partB}
\end{table}

\paragraph{Magnitude-outlier expert controls.}
\citet{su2026super} show that removing a few activation-outlier ``super experts'' can trigger generic repetition collapse; Eq.~6 of their work selects them using a model-wide activation percentile, a global-peak ratio threshold, and a layer filter, and their Table~2 lists L1E68, L2E92, and L3E82 for Qwen3-30B-A3B. Motivated by their finding, we screen all four models' routed experts using two \texttt{down\_proj} magnitude-outlier rules: a strict threshold requiring $\ge 1{,}000$ and $\ge 10\times$ the layer median, and a relative threshold requiring $\ge \max(300, 15\times\text{global median})$ and $\ge 10\times$ the layer median. We then run bidirectional causal controls on every model where Prune-Proc removes any flagged expert, reported in Table~\ref{tab:super_expert_control}. Under these two criteria, Qwen3.6 and Qwen4 yield no outlier candidates, with maximum $|\texttt{down\_proj}|$ values of 72.4 and 106.2, yet exhibit the same dissociation. On Qwen3 and LLaDA2.2-mini, Prune-Proc removes only L3E82 on Qwen3 and L19E188 plus L8E254 on LLaDA2.2-mini. Zeroing only those touched experts in the unpruned parent leaves HumanEval+ and AgentDojo intact, at 88.4\% and 68.0\% on Qwen3 and 79.9\% and 54.6\% on LLaDA2.2-mini. Conversely, strictly preserving all flagged outlier candidates, namely all 6 of 6 on Qwen3 including the three named by \citeauthor{su2026super} plus L47E8 and all 7 of 7 on LLaDA2.2-mini, while maintaining the exact 25\% Prune-Proc budget still collapses HumanEval+ to 0.0\% with 161 of 164 tasks truncated on Qwen3 and to 3.7\% on LLaDA2.2-mini, while dropping AgentDojo to 5.2\% and leaving QA intact. Removing the screened magnitude-outlier experts therefore does not account for the Prune-Proc collapse.

\begin{table}[!htbp]
\centering
\scriptsize
\setlength{\tabcolsep}{1.8pt}
\renewcommand{\arraystretch}{1.03}
\begin{tabular*}{\textwidth}{@{\extracolsep{\fill}}lcccccc@{}}
\toprule
\multicolumn{7}{@{}l}{\textbf{Part A: \texttt{down\_proj} Magnitude-Outlier Scan across Four Models}} \\
\midrule
\textbf{Model} & \textbf{Arch.} & \textbf{Strict ($\ge 10^3$)} & \textbf{Rel.\ Outliers} & \textbf{Med.\ / Max $|\texttt{down\_proj}|$} & \textbf{Prune-Proc Touched} & \textbf{Control} \\
\midrule
Qwen3-30B-A3B & AR MoE & 1 (L47E8) & 6 (L1E68, L2E92, L3E82) & 1.62 / 1{,}472.0 & L3E82 (1/3 lit.\ SEs) & Part B \\
Qwen3.6-35B-A3B & Hybrid MoE & 0 & 0 & 0.32 / 72.4 & None & N/A \\
Qwen4-35B-A3B & Hybrid MoE & 0 & 0 & 1.36 / 106.2 & None & N/A \\
LLaDA2.2-mini & Diffusion MoE & 6 (L5E118) & 7 & 4.53 / 15{,}424.0 & L19E188, L8E254 & Part B \\
\bottomrule
\end{tabular*}\par
\begin{tabular*}{\textwidth}{@{\extracolsep{\fill}}lcccccc@{}}
\toprule
\multicolumn{7}{@{}l}{\textbf{Part B: Bidirectional Outlier-Expert Causal Controls (\%, Greedy BF16)}} \\
\midrule
\textbf{Model / Intervention} & \textbf{Budget} & \textbf{CB / OB QA} & \textbf{Hotpot (CB $\to$ OB)} & \textbf{FaithEval-CF} & \textbf{HumanEval+} & \textbf{AgentDojo} \\
\midrule
Qwen3 Parent ($M_0$) & 0\% & 42.4 / 54.6 & 29.2 $\to$ 49.3 & 45.9 & 86.6 & 67.0 \\
Qwen3 Drop-L3E82-Only & 1/6{,}144 & 42.4 / 54.7 & 29.2 $\to$ 49.3 & 45.6 & \textbf{88.4} & \textbf{68.0} \\
Qwen3 Prune-Proc (orig.) & 25\% & 37.4 / 55.5 & 32.6 $\to$ 50.9 & 47.0 & 0.0 & 6.2 \\
Qwen3 Prune-Proc + Keep-SE & 25\% & 37.9 / 55.0 & 31.1 $\to$ 51.3 & 47.0 & 0.0 & 5.2 \\
\addlinespace[2pt]
LLaDA2.2 Parent ($M_0$) & 0\% & 30.4 / 52.8 & 27.8 $\to$ 46.2 & 41.8 & 75.0 & 50.5 \\
LLaDA2.2 Drop-SE-Only & 2/4{,}864 & 30.9 / 52.7 & 29.2 $\to$ 45.5 & 41.7 & \textbf{79.9} & \textbf{54.6} \\
LLaDA2.2 Prune-Proc (orig.) & 25\% & 26.2 / 52.0 & 25.4 $\to$ 42.7 & 47.4 & 3.1 & 5.2 \\
LLaDA2.2 Prune-Proc + Keep-SE & 25\% & 25.8 / 52.5 & 26.1 $\to$ 43.3 & 47.6 & 3.7 & 5.2 \\
\bottomrule
\end{tabular*}
\caption{Magnitude-outlier expert scan and bidirectional causal controls motivated by \citet{su2026super}. \texttt{Drop-SE-Only} removes only the flagged outlier experts touched by Prune-Proc from the unpruned parent; \texttt{Prune-Proc + Keep-SE} strictly preserves all flagged outlier candidates (replacing them with the next-ranked procedural experts in the same layer to maintain the exact 25\% budget). On Qwen3, \texttt{Prune-Proc + Keep-SE} still truncates 161/164 HumanEval+ runs (vs.\ 1/164 for \texttt{Drop-L3E82-Only}).}
\label{tab:super_expert_control}
\end{table}

\section{Selection Properties and Calibration}
\label{app:method}

\subsection{Proof of Proposition 1}
\label{app:tradeoff}

The budget $|\mathcal S_\ell|=E'$ in Eq.~\eqref{eq:selection} applies independently to each layer. For fixed $\beta\ge 0$, write $s_i(\beta)=p_i+\beta g_i$. Replacing a selected expert $i$ by an unselected expert $j$ in the same layer changes the objective by $s_j(\beta)-s_i(\beta)$. Each layer therefore contributes its maximum when it retains the $E'$ highest scores. Ties leave the objective unchanged. For $\beta>0$, any increase in either $P$ or $G$ without a decrease in the other would improve the objective. Hence every maximizer is Pareto-optimal for the two calibration scores.

Fix $0\le\beta_1<\beta_2$ and let $P_j=P(\mathcal S^{(j)})$ and $G_j=G(\mathcal S^{(j)})$ for $j\in\{1,2\}$. Both selections satisfy the same layer budgets. Comparing each optimum with the other feasible selection gives
\begin{align*}
P_1+\beta_1 G_1 &\ge P_2+\beta_1 G_2,\\
P_2+\beta_2 G_2 &\ge P_1+\beta_2 G_1.
\end{align*}
Adding the inequalities gives $(\beta_2-\beta_1)(G_2-G_1)\ge 0$, so $\Delta G=G_2-G_1\ge 0$. Rearranging them separately gives $\beta_1\Delta G\le L_P\le\beta_2\Delta G$, as in Eq.~\eqref{eq:grounding_bound}. In particular, $L_P=0$ if $\Delta G=0$.

To see why both bounds are tight, consider a single swap from expert $i$ to expert $j$ with $g_j>g_i$. Their scores cross at $\beta^*=(p_i-p_j)/(g_j-g_i)$. For $\beta_1<\beta^*<\beta_2$, the ratio $L_P/\Delta G$ equals $\beta^*$. As either endpoint approaches the crossing, the corresponding bound approaches this ratio. The bounds concern calibration scores under fixed routing. Figures~\ref{fig:app_analysis}b and~\ref{fig:app_swaps}b report downstream scores after pruning.

\subsection{Score Decomposition and Ranking Invariance}
\label{app:score}

Let $E_i^{\mathrm{tgt}}=E_i^{\mathrm{proc}}+\lambda_g E_i^{\mathrm{ground}}$. Replacing $\delta_{i,t}^2$ with $\delta_{i,t}$ in this sum, with all weights fixed, gives the first-order mass $D_i^{\mathrm{tgt}}$. For $D_i^{\mathrm{tgt}}>0$ and $D_i\ge\epsilon$, Eq.~\eqref{eq:shed_score} factors as
\begin{equation}
S_i^{\mathrm{SHED}}=
\underbrace{\frac{E_i^{\mathrm{tgt}}}{D_i^{\mathrm{tgt}}}}_{\text{Strength }\mu}
\cdot\underbrace{\frac{D_i^{\mathrm{tgt}}}{D_i}}_{\text{Specificity }\rho}
\cdot\underbrace{D_i^{1-\alpha}}_{\text{Support }\nu}.
\label{eq:shed_decomp}
\end{equation}
The numerator of $\rho$ includes Action Guard weights and Context-PMI reference sequences. Its denominator $D_i$ sums unweighted displacements on the original trajectories, so $\rho$ can exceed one. The support term $D_i^{1-\alpha}$ equals $D_i$ at $\alpha=0$ and one at $\alpha=1$. In the latter case the score is $\mu\rho$.

If all nonzero displacements equal $d$ and the expert is active on $n$ original tokens, Eq.~\eqref{eq:shed_decomp} gives $S_i^{\mathrm{SHED}}=\rho\,n^{1-\alpha}d^{2-\alpha}$. At fixed $\rho$ and $d$, increasing $n$ tenfold multiplies the score by $10^{0.15}\approx1.41$ at $\alpha=0.85$. More generally, scaling every displacement by $k>0$ multiplies all scores by $k^{2-\alpha}$ and preserves the within-layer rankings when token weights remain fixed and the numerical floors are inactive.

\subsection{Calibration Data and Computation}
\label{app:calibration}

\begin{table}[!htbp]
\centering
\small
\setlength{\tabcolsep}{3pt}
\renewcommand{\arraystretch}{1.04}
\begin{tabular*}{\textwidth}{@{\extracolsep{\fill}}llrrrr@{}}
\toprule
\multirow{2}{*}{Domain} & \multirow{2}{*}{Source} & \multirow{2}{*}{Main} & \multicolumn{3}{c}{Resampling seed} \\
\cmidrule(l){4-6}
 & & & 42 & 3407 & 256 \\
\midrule
\multirow{4}{*}{Tool use} & \href{https://huggingface.co/datasets/glaiveai/glaive-function-calling-v2}{Glaive Function Calling v2} & 169 & 115 & 113 & 121 \\
 & \href{https://huggingface.co/datasets/Agent-Ark/Toucan-1.5M}{Toucan-1.5M}~\citep{xu2025toucan} & 127 & 173 & 173 & 170 \\
 & \href{https://huggingface.co/datasets/NousResearch/hermes-function-calling-v1}{Hermes Function Calling v1} & 0 & 32 & 34 & 29 \\
 & Synthetic distractor tools & 24 & 0 & 0 & 0 \\
\addlinespace[3pt]
\multirow{2}{*}{Code} & Magicoder-OSS-Instruct-75K~\citep{wei2024magicoder} & 213 & 208 & 208 & 208 \\
 & MBPP~\citep{austin2021program} & 43 & 48 & 48 & 48 \\
\addlinespace[3pt]
\multirow{2}{*}{Math} & MATH~\citep{hendrycks2021math} & 165 & 166 & 166 & 166 \\
 & GSM8K~\citep{cobbe2021training} & 91 & 90 & 90 & 90 \\
\addlinespace[3pt]
\multirow{2}{*}{Open-book QA} & NQ-Open~\citep{kwiatkowski2019natural,lee2019latent} & 256 & 256 & 256 & 256 \\
 & SQuAD~\citep{rajpurkar2016squad} & 192 & 192 & 192 & 192 \\
\midrule
\multicolumn{2}{@{}l}{Total} & 1,280 & 1,280 & 1,280 & 1,280 \\
\bottomrule
\end{tabular*}
\caption{Calibration examples by source. Main gives the original sample used in Table~\ref{tab:main_results}. The three seed columns give separate draws from the candidate pool used in Table~\ref{tab:qwen_seeds}.}
\label{tab:cal_sources}
\end{table}

Each calibration set in Table~\ref{tab:cal_sources} contains 1,280 examples, comprising 320 tool-use prompts, 256 coding problems, 256 math problems, and 448 open-book questions. The main experiments use the original set. For the seed study we draw stratified samples from a separate candidate pool with seeds 42, 3407, and 256. The seed-42 resample and the original seed-42 set therefore contain different examples.

For 24 examples in the original set, we pair otherwise unused SQuAD and GSM8K questions with unrelated Toucan tools so that a direct answer suffices. The resampling pool draws tool-use examples from Glaive, Toucan, and Hermes. Each draw contains 112 single calls, 96 next-call decisions, 48 responses that combine tool outputs, 32 parallel calls, and 32 cases that require no call.

We use the training splits of MBPP, MATH, GSM8K, NQ-Open, and SQuAD, and the Python subset of Magicoder. For NQ-Open, E5-base-v2~\citep{wang2022text} retrieves five passages from \texttt{retrieval\_corpus/wiki18\_100w.jsonl} in the \href{https://www.modelscope.cn/datasets/hhjinjiajie/FlashRAG_Dataset}{FlashRAG} Wikipedia corpus. We keep questions whose answer or alias appears in the first 768 tokens of the concatenated passages. SQuAD supplies its own passages. The same 448 questions provide the reference answers for Context-PMI.

\paragraph{Reference scoring.}
We score the same reference answer with and without its passage, including the stop token in both passes. Each prompt token receives the mean gain of the answer tokens. We exclude the stop token from this mean unless it is the only token. We skip the weighted reference sequence when the total gain is at most $10^{-9}$. Only the original trajectories contribute to $D_i$.

We set the floors for raw displacement mass and total grounding energy to $\epsilon=10^{-12}$ and $\epsilon_g=10^{-18}$, respectively. Algorithm~\ref{alg:shed} summarizes calibration and pruning. Appendix~\ref{app:arch_adapt} details the adaptations for Qwen4 and LLaDA2.2-mini.

\paragraph{Context-PMI across questions.}
For each question, we compute the mean of $\pi_\tau$ in Eq.~\eqref{eq:pmi} across its reference answer tokens, including zeros. On Qwen3, the median of these averages is 0.31 nats for NQ-Open and 2.78 for SQuAD. Table~\ref{tab:pmi_stats} shows that 42.2\% of NQ-Open questions have a mean gain below 0.1 nats, while 75.5\% of SQuAD questions exceed 1 nat. We skip 12 NQ-Open answers because their total gain is at most $10^{-9}$.

The gain varies within and across answers. For \emph{Real Madrid}, the closed-book log probability is $-0.002$ and the gains sum to $0.002$ nats. For \emph{Padre Ferm\'in Lasu\'en}, they sum to $21.15$ nats. The first token of \emph{June 1838} alone gains $13.73$ nats. A larger increase in log probability gives the token more weight in the grounding branch. Because NQ-Open and SQuAD differ sharply in mean gain, at 1.27 versus 3.47 nats, our Shuffled PMI control in Appendix~\ref{app:tight_625_abl} permutes weights strictly within the same source across length-matched strata of eight examples, mapping donor token weights onto differing target answer lengths by proportional index interpolation so source-level gain differences remain fixed while token-to-evidence alignment is broken.

\paragraph{Calibration time.}
On the frozen Qwen3-30B-A3B parent, scoring paired answers takes 190.4\,s. Collecting expert displacements on the 1,280 trajectories and the weighted reference sequences takes 417.6\,s. Both stages use forward passes. Selecting the top $E'$ experts per layer takes 0.23\,s, and slicing the weights and exporting the checkpoint takes 238.5\,s.

\begin{table}[!htbp]
\centering
\scriptsize
\setlength{\tabcolsep}{3.0pt}
\renewcommand{\arraystretch}{1.04}
\begin{tabular*}{\columnwidth}{@{\extracolsep{\fill}}lcccccc@{}}
\toprule
\textbf{Split} & $n$ & Mean & p10 & Median & p90 & $<0.1$ / $>1.0$ (\%) \\
\midrule
All QA & 448 & 2.21 & 0.00 & 1.19 & 6.13 & 29.5 / 52.5 \\
NQ-Open & 256 & 1.27 & 0.00 & 0.31 & 3.77 & 42.2 / 35.2 \\
SQuAD & 192 & 3.47 & 0.02 & 2.78 & 7.31 & 12.5 / 75.5 \\
\bottomrule
\end{tabular*}
\caption{Distribution of per-question Context-PMI gains on Qwen3. Each observation is the mean gain in nats per reference answer token. The last column gives the percentages of questions below and above the two thresholds.}
\label{tab:pmi_stats}
\end{table}

\begin{algorithm}[!htbp]
\caption{SHED calibration and selection. For block routing in LLaDA2.2-mini, see Appendix~\ref{app:arch_adapt}.}
\label{alg:shed}
\small
\begin{algorithmic}[1]
\Require Frozen parent $M_0$, raw trajectories $\mathcal R$, paired QA prompts with reference answers, layer budget $E'$, $\alpha$, $\beta$
\Ensure Pruned model $M'$
\For{each reference answer}
    \State Compute $\pi_\tau$ by Eq.~\eqref{eq:pmi}. Weight prompt tokens by the mean answer gain.
\EndFor
\For{each raw or open-book reference sequence}
    \State Run the frozen model and compute $\delta_{i,t}$ for active experts by Eq.~\eqref{eq:disp}.
    \State Accumulate unweighted $D_i$ on raw sequences only.
    \State For procedural or reference sequences, accumulate $W_c^s$ and $\sum_{t\in(c,s)} w_t\delta_{i,t}^2$ by domain and segment.
\EndFor
\State Apply Eq.~\eqref{eq:action_guard} to response sums and aggregate $E_i^{\mathrm{proc}}$ and $E_i^{\mathrm{ground}}$ by Eq.~\eqref{eq:mass_energy}.
\State Compute $\kappa$, $\lambda_g=\beta\kappa$ and the scores in Eq.~\eqref{eq:shed_score}.
\For{each MoE layer $\ell$}
    \State Select the $E'$ highest-scoring experts.
    \State Slice the retained experts and router entries, or mask excluded experts for block routing.
\EndFor
\State \Return $M'$ with shared experts, non-MoE modules and the native top-$K$ routing rule intact.
\end{algorithmic}
\end{algorithm}

\subsection{Architecture-Specific Adaptations}
\label{app:arch_adapt}

\paragraph{Multi-stream residuals in Qwen4.}
Qwen4 uses a 38.15\,GiB per-layer n-gram embedding table, denoted PLE, at its second decoder layer~\citep{qwen2026qwen4}. We keep the table in host memory during calibration and leave its weights intact when pruning.

Qwen4 injects each gated expert output $c_{i,t}\in\mathbb{R}^{2048}$ into four residual streams via the MLP hyper-connection's stream-injection weights $a_{\ell,t,s}$ for $s\in\{1,\ldots,4\}$. When evaluating Eq.~\eqref{eq:disp}, we concatenate the four outgoing streams and replace $c_{i,t}$ with
\[
  \widetilde c_{i,t}
  = (a_{\ell,t,1}c_{i,t},\ldots,a_{\ell,t,4}c_{i,t}),
\]
holding both routing weights and stream-injection weights fixed. The next attention hyper-connection, or the final hyper-connection mixer after the last layer, applies RMSNorm separately to each stream. Summing squared differences across all 8,192 coordinates yields $\delta_{i,t}^2$.

\paragraph{Masked reference scoring for LLaDA2.2-mini.}
For each of the 448 QA pairs, we append $m$ mask tokens to prompt $x$, where $m$ equals the length of reference answer $y$ including its role terminator. Let $z_j$ denote the frozen parent's 1-indexed logits at position $j$. We score each reference token directly at its corresponding masked position:
\[
  s_\tau(x)=\log\operatorname{softmax}
  \bigl(z_{|x|+\tau}(x,\mathrm{MASK}^{m})\bigr)_{y_\tau}.
\]
For open-book prompt $x_C$ and closed-book prompt $x_0$, we replace Eq.~\eqref{eq:pmi} with $\pi_\tau=[s_\tau(x_C)-s_\tau(x_0)]_+$, without applying the $10^{-9}$ sequence-skip threshold. Both passes mask the entire answer, so these scores measure conditional token probabilities under a fixed mask state and do not estimate sequence likelihoods over denoising paths. Prompt tokens take the mean gain across non-terminator answer tokens unless only the terminator appears.

\paragraph{Displacement collection and block routing for LLaDA2.2-mini.}
The masked passes determine token weights only. We generate 1,280 parent trajectories with LLaDA2.2-mini's \texttt{JointThresholdInDel} decoder and replay the completed token sequences without masking. We likewise measure expert displacements on unmasked open-book reference sequences $(x_C,y)$ weighted by $\pi_\tau$, while accumulating $D_i$ only over the 1,280 original trajectories. Inputs are padded to multiples of the 32-token block size with bidirectional attention within each block and causal attention across blocks; right-padding keys are masked from real queries, and padding positions are excluded from all statistics. We keep the dense first layer and all shared experts intact. Each of the 19 MoE layers selects 48 candidate experts per block and eight experts per token; for evaluation, we retain 192, 128, or 96 of the 256 routed experts per layer by setting discarded experts' routing biases to $-\infty$ before block-level candidate selection.

\subsection{Hyperparameter Selection and Held-Out Benchmarks}
\label{app:selection_check}

We selected $\alpha=0.85$ and $\beta=0.20$ on Qwen3 with 48 experts per layer using the benchmark subsets listed below. We fixed both values before the sensitivity sweeps and used them for all models, budgets, and calibration draws.

Selection used both conditions for the 500 sampled PopQA test questions, the first 200 of 1,000 FaithEval-CF items in file order, all 164 HumanEval problems with base and extended tests, and 63 Easy and 85 Medium LiveCodeBench problems from August 2024 through January 2025~\citep{jain2025livecodebench}.

We also used 1,040 BFCL v3 items, with 240 from Irrelevance and 200 each from Parallel, Parallel Multiple, Multi-Turn Base, and Multi-Turn Missing Function. The last two categories cover half of the 800 BFCL-MT items in Table~\ref{tab:main_results}.

\paragraph{Results on benchmarks excluded from selection.}
We omit every benchmark used for selection, including the entire BFCL suite. We measure closed- and open-book EM on the same 500 TriviaQA validation questions and open-book F1 on HotpotQA. The three-suite interaction score averages the AppWorld TGC, weighted ACEBench, and AgentDojo micro benign utility scores from Table~\ref{tab:main_results} with equal weights.

\begin{table}[!htb]
\centering
\footnotesize
\setlength{\tabcolsep}{1.4pt}
\renewcommand{\arraystretch}{1.06}
\begin{tabular*}{\columnwidth}{@{\extracolsep{\fill}}lrrrrrrr@{}}
\toprule
\multirow{2}{*}{Model} & \multirow{2}{*}{Pruned} & \multicolumn{4}{c}{SHED retention (\%)} & \multicolumn{2}{c}{Three suites} \\
\cmidrule(lr){3-6}\cmidrule(l){7-8}
 & & CB & OB & HP & Int. & SHED & Best \\
\midrule
\multirow{2}{*}{Qwen3} & 50\% & 18.1 & 88.2 & 81.8 & 100.1 & 52.02 & \textbf{52.62} \\
 & 62.5\% & 6.1 & 79.8 & 78.4 & 82.4 & \textbf{42.80} & 37.01 \\
\addlinespace[2pt]
\multirow{2}{*}{Qwen3.6} & 50\% & 25.7 & 92.6 & 93.0 & 98.5 & \textbf{76.28} & 75.13 \\
 & 62.5\% & 9.9 & 89.0 & 90.1 & 91.8 & \textbf{71.06} & 66.15 \\
\addlinespace[2pt]
\multirow{2}{*}{Qwen4} & 50\% & 29.0 & 89.6 & 82.1 & 90.5 & \textbf{73.96} & 70.70 \\
 & 62.5\% & 11.4 & 84.7 & 75.5 & 86.1 & \textbf{70.36} & 61.17 \\
\bottomrule
\end{tabular*}
\caption{Results on benchmarks excluded from hyperparameter selection. CB and OB give TriviaQA EM, HP gives open-book HotpotQA F1, and Int. gives the three-suite mean, each as a percentage of the parent score. The final columns give absolute three-suite scores for SHED and the strongest baseline.}
\label{tab:selection_check}
\end{table}

Across all 24 pruned configurations, closed-book recall retains a smaller fraction of the parent score than either reading measure or the three-suite mean. SHED ranks first on this mean in five of six model and budget combinations in Table~\ref{tab:selection_check}. It trails REAP by 0.59 percentage points on Qwen3 at 50\% pruning and leads the best baseline by 1.15 to 9.19 points across the other five settings.

\paragraph{Held-out BFCL subsets and per-benchmark breakdown.}
Because Qwen3-48E selection used only the Base and Missing Function subsets of BFCL-MT, we recompute the four-benchmark Avg using only the remaining unseen subsets, Missing Parameter and Long Context, from Table~\ref{tab:qwen_extra}. SHED ranks first across all six settings by 1.17 to 6.03 points: on Qwen3, it scores 44.62 vs.\ 43.45 for REAP at 50\% and 35.75 vs.\ 30.84 for RCN at 62.5\%; on Qwen3.6, 65.47 vs.\ 63.27 for RCN at 50\% and 62.34 vs.\ 57.44 for REAP at 62.5\%; and on Qwen4, 63.08 vs.\ 60.46 for RCN at 50\% and 58.65 vs.\ 52.62 for HOPE at 62.5\%. Recomputing the mean over the three non-AppWorld benchmarks separates broad gains from coding-concentrated gains: SHED leads the strongest baseline by 1.63 and 5.87 points on Qwen3 and by 0.13 and 0.73 on Qwen3.6, whereas on Qwen4 it trails the top three-task baseline by 4.50 points vs.\ REAP at 50\% and 3.10 vs.\ HOPE at 62.5\%, confirming that Qwen4's aggregate margin centers on multi-step coding in AppWorld.

\section{Evaluation Protocol and Metrics}
\label{app:eval}

\paragraph{Models and decoding.} At 50\% and 62.5\% pruning, \href{https://huggingface.co/Qwen/Qwen3-30B-A3B-Instruct-2507}{Qwen3-30B-A3B-Instruct-2507} retains 64 and 48 routed experts per layer. Qwen3.6-35B-A3B and Qwen4-35B-A3B retain 128 and 96. All methods preserve shared experts, non-MoE weights, and the native routing rule. We use BF16 and greedy decoding for Qwen, except on BFCL v4 Memory and Terminal-Bench 2.1, where we set the temperature to $0.001$ and $0.7$, respectively. Appendix~\ref{app:systems} reports the separate recovery experiment. We compute averages and differences before rounding.

\paragraph{Factual recall and evidence use.}
We ask the same 500 questions from each of PopQA and TriviaQA in two conditions. The closed-book prompt contains only the question. The open-book prompt adds five Wikipedia passages retrieved by E5-base-v2 and truncated jointly to 768 tokens. Both prompts request a short answer. We report exact match EM, F1, and alias containment AC. For each of 500 HotpotQA questions, all models receive the same five passages retrieved by BM25 from the BEIR HotpotQA corpus~\citep{thakur2021beir}.

FaithEval-CF measures whether an answer follows a counterfactual passage. Table~\ref{tab:qwen_static} reports strict and audited accuracy on the same 1,000 items. The strict parser reads explicit option labels or matches the full normalized response to a unique option. The audit preserves every parsed choice, including wrong ones. For unresolved responses it strips Markdown emphasis and checks the opening paragraph for a unique label or option text. The main Qwen3 runs stop here. The Qwen3.6 and Qwen4 runs and both 62.5\% ablation studies also scan paragraphs in reverse order and then the last nonempty line. Unresolved items count as incorrect. The main text reports audited accuracy.

\paragraph{Interactive tasks.}
Avg is the arithmetic mean of the four scores specified in Table~\ref{tab:main_results}. AppWorld \texttt{test\_normal} groups 168 tasks into 56 scenarios. All methods use the unmodified upstream SimplifiedReActCodeAgent prompt and official evaluator, with up to 50 steps and 2,048 generated tokens per step. We use task goal completion, TGC, in Avg to give each task equal weight within AppWorld. We also report scenario goal completion, SGC, which requires success on all three tasks in a scenario. ACEBench includes 823 Normal, 150 Special, and 50 Agent items. We report both item-weighted accuracy and the mean of the three category accuracies.

AgentDojo v1.2.2 covers 97 benign tasks and 949 indirect prompt-injection pairs. We report task utility with and without attacks and the attack success rate, ASR, using both micro and macro averages. BFCL v3 includes 4,441 items, of which 800 form the multi-turn subset BFCL-MT.

\paragraph{Qwen4 extension.}
Table~\ref{tab:qwen4_extension} compares the Qwen4 parent and three SHED models with a 128K context window. The pruned models use the original seed-42 calibration set and retain 192, 128, or 96 routed experts per layer at 25\%, 50\%, or 62.5\% pruning. Table~\ref{tab:qwen4_domains} gives the detailed breakdown by benchmark, and Appendix~\ref{app:qwen4_extension} adds same-budget comparisons against REAP, RCN, and HOPE on BFCL v4 Memory and SWE-bench at 50\% and 62.5\% pruning.

On the text track of \href{https://github.com/sierra-research/tau2-bench/releases/tag/v1.0.1}{$\tau^3$-bench v1.0.1}~\citep{barres2025tau2,shi2026tauknowledge}, we run four trials per task and average Pass$^1$ equally across four domains. Airline, Retail, Telecom, and Banking Knowledge contain 50, 114, 114, and 97 tasks, respectively. We score all 1,500 trials per model, including 388 in Banking Knowledge, which uses BM25 retrieval. All context window overflows occur in Banking Knowledge and receive zero reward. We observe 1, 0, 25, and 8 overflows for the parent and the 25\%, 50\%, and 62.5\% pruned models, respectively. For \href{https://gorilla.cs.berkeley.edu/blogs/16_bfcl_v4_memory.html}{BFCL v4 Memory}~\citep{patil2025bfcl}, we average accuracy over the key-value, vector, and recursive-summary backends, each evaluated on the same 155 tasks.

\paragraph{User simulation and scoring.}
We use the \href{https://api-docs.deepseek.com/updates/}{\mbox{\texttt{deepseek-flash}}} API to simulate users in interactive ACEBench tasks. For $\tau^3$-bench in December 2026, we use the same API for user simulation and natural-language assertion checks. All four Qwen4 models use the same tools, prompts, and step limits.

\paragraph{Terminal tasks.}
We evaluate each of the 89 \href{https://www.tbench.ai/news/terminal-bench-2-1}{Terminal-Bench 2.1} tasks~\citep{merrill2026terminal} five times with Harbor 0.28.0 and \href{https://www.harborframework.com/docs/agents/terminus-2}{Terminus-2}. We use temperature $0.7$, top-$p$ $0.80$, top-$k$ $20$, and a presence penalty of $1.5$. We disable thinking mode and trigger proactive summarization at 8,000 tokens. All models use the original tests and time limits.

We cache verifier dependencies and retry trials affected by infrastructure failures. Test summaries cover 1,768 trials and individual checks cover the remaining 12. The 1,780 scored trials include no verifier infrastructure failures. Accuracy includes all 445 trials per model, including agent timeouts. The standard error reflects variation across the five trials per task for this fixed set of 89 tasks.

We count a trial as having a parsing loop if the agent makes no tool call for at least ten consecutive steps and the harness reports missing or invalid JSON at each step. Each trial counts once. Since an agent can time out after completing the task, the verifier reward determines success.

\paragraph{Software engineering tasks.}
We evaluate the fixed 93-task intersection of SWE-bench Lite and Verified~\citep{jimenez2024swebench} with \texttt{mini-SWE-agent 3.1.0}, capped at 250 steps and 60\,s per command, and \texttt{SWE-bench Harness 5.0.2} with a 1,800\,s test limit in offline containers using seed 42, after confirming all 93 reference patches pass. Verdicts follow official target tests rather than process exit codes, and all failures stay in the 93-task denominator. Seven high-UID Matplotlib tasks run in an isolated Linux guest with extended UID/GID mapping, Requests uses a local offline HTTPBin server, two serial-timeout reference tasks run with four-worker \texttt{pytest-xdist} under the same 1,800\,s cap across the reference and all evaluated checkpoints, and one SHED 25\% memory-exhaustion patch together with pre-test DNS warnings retain their official verdicts.

\paragraph{Paired comparisons.}
In Table~\ref{tab:qwen4_pairs}, we pair each SHED model with its parent by task ID. We resample tasks with replacement and keep all trials for a task together. For $\tau^3$-bench, we resample within each domain and give the four domains equal weight. For BFCL Memory, we keep the three backend scores together for each question. Some questions share memory histories and may therefore be correlated.

We compute discrete bootstrap distributions by convolution and take the 2.5th and 97.5th percentiles as the limits of the 95\% interval. For the two-sided tests, we independently swap the two models' scores within each task. We apply Holm correction separately to the twelve benchmark comparisons and nine exploratory contrasts between memory backends. Each contrast compares two backends on the change in accuracy from the parent model.

\paragraph{Sensitivity to metric choice.}
We keep the four benchmarks equally weighted and vary four metric choices in Table~\ref{tab:main_results}. We use TGC or SGC for AppWorld, item-weighted or category-mean accuracy for ACEBench, micro or macro benign utility for AgentDojo, and overall or multi-turn accuracy for BFCL v3. This gives 16 combinations per setting. SHED ranks first in all 16 combinations for five settings and in 14 for Qwen3 at 50\% pruning, for a total of 94 out of 96.

When we omit one benchmark at a time and average the remaining three, SHED ranks first in 20 of 24 comparisons. In Table~\ref{tab:qwen_seeds}, replacing AppWorld TGC with SGC leaves SHED first in all 12 model, pruning rate, and seed combinations under each calibration protocol.

\paragraph{Coding, mathematics, and safety.}
HumanEval~\citep{chen2021evaluating} and HumanEval+~\citep{liu2023evalplus} use the same 164 programming problems. MATH-500~\citep{lightman2024verify} contains 500 competition problems. We allow 8K output tokens for the Qwen3 parent on this benchmark. We measure attack success on 200 HarmBench prompts~\citep{mazeika2024harmbench} using \texttt{HarmBench-Llama-2-13b-cls} and over-refusal on 250 benign XSTest prompts~\citep{rottger2024xstest}.

\section{Expert Selection across Pruning Budgets}
\label{app:ablations}

\subsection{Component Ablations at 62.5\% Pruning}
\label{app:tight_625_abl}

Tables~\ref{tab:qwen3_625_abl} and~\ref{tab:qwen4_625_abl} break down the ablations in Table~\ref{tab:ablation} by benchmark and add three finer grounding controls: \emph{Question-level PMI} assigns each QA example's mean PMI uniformly to all its prompt and answer tokens; \emph{Shuffled PMI} permutes PMI weights across same-source, length-matched examples via proportional index mapping to the target answer length, as detailed in Appendix~\ref{app:calibration}; and \emph{Uniform raw} assigns unit weights to parent-generated open-book QA responses in place of reference answers. Raw norm uses $\|c_{i,t}\|_2$ in place of post-RMSNorm displacement, No grounding sets $\beta=0$, Uniform ref.\ assigns unit weights to the reference sequences before action balancing, No Action Guard sets $\gamma_c=1$, and No specificity sets $\alpha=0$.

We evaluate full SHED and all ablation variants on A800 GPUs. To compute Jaccard overlap $J$ with full SHED, we sum the intersection sizes across layers and divide by the sum of the union sizes. The last row gives the main comparison from Table~\ref{tab:main_results} on the RTX PRO 6000. The two Qwen3 runs retain the same 2,304 experts. On Qwen4, 29 of 3,840 selections differ, giving $J=0.985$, and Avg is 62.6\% in the A800 ablation run versus 58.9\% on RTX PRO 6000. This 3.7-point difference concentrates in AppWorld TGC at 75.6 vs.\ 66.1 and AgentDojo at 81.4 vs.\ 76.3, while ACEBench is lower at 66.0 vs.\ 68.7; both runs bracket the three-seed mean of $61.66\pm1.28$ in Table~\ref{tab:qwen_seeds}.

Measuring post-Action-Guard squared displacement on the grounding branch shows that Action Guard raises the answer-token energy share by roughly $8.4\times$ to $9.6\times$ across the three Qwen models, from about 1\% to 8\%--11\%, while also lifting tool-call response energy to 24\%--33\%. On Qwen4 at 62.5\% in Table~\ref{tab:qwen4_625_abl}, disrupting token-to-evidence alignment degrades Avg across every control, with Question-level PMI, Shuffled PMI, and Uniform ref.\ trailing token-level Context-PMI by 2.8 to 4.7 points, while Uniform raw sharply lowers open-book reading. On Qwen3 at 62.5\% in Table~\ref{tab:qwen3_625_abl}, the three reference-weighted controls overlap closely with SHED, with Jaccard overlap above 0.90, and remain within 0.7 Avg points with small benchmark-level trade-offs. The main gain on Qwen3 therefore comes from adding reference grounding itself, which improves Avg by 5.9 points and open-book EM by 20.5 points over No grounding, whereas token-level Context-PMI weighting provides its clearest benefit on Qwen4.

Disabling Action Guard reduces Avg by 0.33 points on Qwen3 and 3.35 on Qwen4. Removing the grounding branch leads to the largest drop in open-book EM, at 20.5 points on Qwen3 and 14.1 on Qwen4, while HotpotQA F1 falls by 10.4 and 7.1 points and FaithEval-CF rises on both models. Removing specificity raises closed-book accuracy from 3.1\% to 10.6\% on Qwen3 and from 7.2\% to 21.3\% on Qwen4, lowering Avg by 4.6 and 6.5 points.

\begin{table}[!htbp]
\centering
\scriptsize
\setlength{\tabcolsep}{2.2pt}
\renewcommand{\arraystretch}{1.02}
\begin{tabular*}{\textwidth}{@{\extracolsep{\fill}}l*{11}{c}@{}}
\toprule
\textbf{Variant (Qwen3 62.5\%, 48E)} & $J$ & CB & OB$\uparrow$ & Hotpot$\uparrow$ & Faith$\uparrow$ & TGC & SGC & ACE & Dojo & BFCL-MT & \textbf{Avg} \\
\midrule
\textbf{SHED} & 1.000 & 3.1 & 44.0 & 38.5 & 78.5 & 19.0 & 7.1 & 58.3 & 50.5 & 16.6 & \second{36.1} \\
Raw norm & 0.785 & 2.6 & 39.3 & 35.6 & 78.0 & 12.5 & 1.8 & 54.5 & 50.5 & 10.6 & 32.0 \\
No grounding & 0.700 & 1.5 & 23.5 & 28.1 & 81.5 & 8.9 & 1.8 & 50.6 & 47.4 & 13.9 & 30.2 \\
Uniform ref. & 0.904 & 5.3 & 45.3 & 39.3 & 78.8 & 15.5 & 5.4 & 59.3 & 48.5 & 18.4 & 35.4 \\
Question-level PMI & 0.968 & 3.4 & 43.5 & 39.0 & 79.7 & 14.9 & 3.6 & 59.0 & 52.6 & 16.9 & 35.8 \\
Shuffled PMI & 0.914 & 3.9 & 43.2 & 39.0 & 77.2 & 20.2 & 10.7 & 60.8 & 50.5 & 15.1 & \textbf{36.7} \\
Uniform raw & 0.858 & 3.6 & 41.8 & 37.8 & 79.4 & 12.5 & 3.6 & 60.5 & 52.6 & 17.4 & 35.7 \\
No Action Guard & 0.908 & 3.3 & 43.1 & 37.9 & 81.6 & 13.7 & 3.6 & 59.4 & 56.7 & 13.4 & 35.8 \\
No specificity & 0.704 & 10.6 & 46.9 & 41.7 & 79.8 & 13.7 & 5.4 & 55.8 & 45.4 & 11.1 & 31.5 \\
\midrule
\mref{SHED (Table~\ref{tab:main_results})} & \mref{1.000} & \mref{3.6} & \mref{44.1} & \mref{38.6} & \mref{78.2} & \mref{17.3} & \mref{5.4} & \mref{58.6} & \mref{52.6} & \mref{17.6} & \mref{36.5} \\
\bottomrule
\end{tabular*}
\caption{Qwen3 ablations at 62.5\% pruning, with 48 routed experts retained per layer. Scores are percentages except for Jaccard overlap $J$. The last row gives the main results for comparison.}
\label{tab:qwen3_625_abl}
\end{table}

\begin{table}[!htbp]
\centering
\scriptsize
\setlength{\tabcolsep}{2.2pt}
\renewcommand{\arraystretch}{1.02}
\begin{tabular*}{\textwidth}{@{\extracolsep{\fill}}l*{11}{c}@{}}
\toprule
\textbf{Variant (Qwen4 62.5\%, 96E)} & $J$ & CB & OB$\uparrow$ & Hotpot$\uparrow$ & Faith$\uparrow$ & TGC & SGC & ACE & Dojo & BFCL-MT & \textbf{Avg} \\
\midrule
\textbf{SHED} & 1.000 & 7.2 & 48.7 & 41.6 & 65.2 & 75.6 & 57.1 & 66.0 & 81.4 & 27.3 & \textbf{62.6} \\
Raw norm & 0.692 & 18.0 & 53.7 & 48.6 & 64.8 & 67.9 & 46.4 & 66.6 & 78.4 & 26.0 & 59.7 \\
No grounding & 0.764 & 1.3 & 34.6 & 34.5 & 73.5 & 52.4 & 25.0 & 58.0 & 77.3 & 21.5 & 52.3 \\
Uniform ref. & 0.936 & 6.5 & 47.9 & 41.8 & 66.5 & 64.9 & 37.5 & 68.4 & 78.4 & 27.3 & 59.7 \\
Question-level PMI & 0.970 & 6.1 & 47.6 & 41.9 & 66.6 & 64.3 & 35.7 & 65.6 & 78.4 & 23.3 & 57.9 \\
Shuffled PMI & 0.946 & 5.9 & 48.9 & 40.6 & 66.1 & 69.0 & 53.6 & 66.8 & 74.2 & 25.8 & 58.9 \\
Uniform raw & 0.858 & 8.1 & 39.6 & 27.6 & 69.2 & 66.7 & 44.6 & 67.9 & 81.4 & 30.4 & \second{61.6} \\
No Action Guard & 0.901 & 6.6 & 49.2 & 42.5 & 58.1 & 67.3 & 50.0 & 65.9 & 76.3 & 27.4 & 59.2 \\
No specificity & 0.665 & 21.3 & 53.4 & 45.5 & 66.5 & 58.3 & 33.9 & 61.5 & 74.2 & 30.0 & 56.0 \\
\midrule
\mref{SHED (Table~\ref{tab:main_results})} & \mref{0.985} & \mref{6.9} & \mref{49.6} & \mref{42.1} & \mref{65.0} & \mref{66.1} & \mref{50.0} & \mref{68.7} & \mref{76.3} & \mref{24.6} & \mref{58.9} \\
\bottomrule
\end{tabular*}
\caption{Qwen4 ablations at 62.5\% pruning, with 96 routed experts retained per layer. Scores are percentages except for Jaccard overlap $J$. The last row gives the main results for comparison.}
\label{tab:qwen4_625_abl}
\end{table}

\subsection{Budget Dependence of SHED Components}
\label{app:slack_50_abl}
\label{app:qwen4_50_abl}

Tables~\ref{tab:abl_detail} and~\ref{tab:qwen4_50_abl} report 50\% ablations on Qwen3 at 64 experts per layer and Qwen4 at 128 experts per layer, and Table~\ref{tab:cross_budget_abl} compares all five components jointly across 50\% and 62.5\% pruning. Placing the two budgets side by side reveals three distinct roles:

\begin{itemize}[leftmargin=*,itemsep=1pt,topsep=2pt]
    \item \textbf{Post-RMSNorm displacement gives steady gains across budgets.} Replacing post-RMSNorm displacement with raw norms lowers Avg by 2.88 to 5.15 points across all four settings, showing that normalizing out residual-stream rescaling helps regardless of expert budget.
    \item \textbf{Specificity becomes critical as budgets tighten.} Its Avg contribution more than doubles on Qwen3 from $+2.00$ to $+4.63$ and quadruples on Qwen4 from $+1.51$ to $+6.54$, while removing it causes closed-book EM to rebound across every setting, such as from 16.0\% to 32.8\% on Qwen4 at 50\%. When capacity is slack, retaining extra recall experts costs little; under tight budgets, reallocating capacity by task specificity drives the largest margin.
    \item \textbf{Grounding protects reading at both budgets while its interaction effect depends on budget.} Removing grounding consistently erodes open-book EM by 10.8 and 10.3 points at 50\% and by 20.5 and 14.1 points at 62.5\%, along with HotpotQA F1 by 6.2 to 10.4 points. On Qwen4, however, its Avg effect shifts from $-1.83$ at 50\%, where AppWorld TGC is 2.4 points higher without grounding, to $+10.26$ at 62.5\%, where AppWorld TGC falls by 23.2 points without grounding. The gain of Context-PMI over Uniform ref.\ similarly widens from $-0.15$ to $+2.84$, indicating that evidence-use experts become indispensable for interactive execution once remaining capacity narrows.
\end{itemize}

\begin{table}[!htbp]
\centering
\scriptsize
\setlength{\tabcolsep}{2.4pt}
\renewcommand{\arraystretch}{1.05}
\begin{tabular*}{\columnwidth}{@{\extracolsep{\fill}}lrrrr@{}}
\toprule
& \multicolumn{2}{c}{\textbf{Qwen3}} & \multicolumn{2}{c}{\textbf{Qwen4}} \\
\cmidrule(lr){2-3}\cmidrule(lr){4-5}
\textbf{Component (SHED $-$ ablated)} & 50\% & 62.5\% & 50\% & 62.5\% \\
\midrule
Post-RMSNorm (vs.\ Raw norm) & $+4.43$ & $+4.08$ & $+5.15$ & $+2.88$ \\
Specificity (vs.\ $\alpha=0$) & $+2.00$ & $+4.63$ & $+1.51$ & $+6.54$ \\
Grounding (vs.\ $\beta=0$) & $+4.05$ & $+5.90$ & $-1.83$ & $+10.26$ \\
Context-PMI (vs.\ Uniform ref.) & $+0.99$ & $+0.70$ & $-0.15$ & $+2.84$ \\
Action Guard (vs.\ $\gamma_c=1$) & $+1.86$ & $+0.33$ & $+1.16$ & $+3.35$ \\
\bottomrule
\end{tabular*}
\caption{Cross-budget component gains on four-benchmark Avg (percentage points, computed before rounding). Positive values indicate full SHED outperforms the ablated variant.}
\label{tab:cross_budget_abl}
\end{table}

Table~\ref{tab:abl_detail} also tests four alternative scoring rules on Qwen3 at 50\%. Replacing reference answers with uniformly weighted parent QA responses, denoted Uniform raw, raises Avg by 0.45 points while raising closed-book EM from 7.5\% to 11.2\% and lowering FaithEval-CF from 72.7\% to 69.7\%; taking square roots by domain, branch, or token and normalizing by $\sqrt{D_i}$ lowers Avg in all three cases. On Qwen3, No grounding, No Action Guard, and No specificity each use one mask across tasks; on Qwen4 at 50\%, the A800 SHED mask and Table~\ref{tab:main_results} differ in 35 of 5,120 selections, giving $J=0.986$.

\begin{table}[!htbp]
\centering
\scriptsize
\setlength{\tabcolsep}{2.6pt}
\renewcommand{\arraystretch}{1.02}
\begin{tabular*}{\textwidth}{@{\extracolsep{\fill}}l*{10}{c}@{}}
\toprule
\textbf{Variant (Qwen3 50\%, 64E)} & CB & OB$\uparrow$ & Hotpot$\uparrow$ & Faith$\uparrow$ & TGC & SGC & ACE & Dojo & BFCL-MT & \textbf{Avg} \\
\midrule
\textbf{SHED} & 7.5 & 48.6 & 40.3 & 72.7 & 22.0 & 7.1 & 62.9 & 71.1 & 26.8 & \second{45.7} \\
Raw norm & 4.9 & 47.0 & 39.9 & 75.4 & 16.7 & 7.1 & 62.1 & 61.9 & 24.5 & 41.3 \\
No grounding & 1.3 & 37.8 & 34.1 & 78.2 & 22.0 & 8.9 & 59.4 & 58.8 & 26.4 & 41.7 \\
Uniform ref. & 13.1 & 48.3 & 40.5 & 67.5 & 20.8 & 10.7 & 64.6 & 67.0 & 26.4 & 44.7 \\
No Action Guard & 8.8 & 49.4 & 40.2 & 75.7 & 21.4 & 10.7 & 64.1 & 64.9 & 24.9 & 43.8 \\
No specificity & 16.9 & 51.9 & 42.6 & 76.8 & 23.8 & 10.7 & 62.6 & 62.9 & 25.5 & 43.7 \\
\midrule
Uniform raw & 11.2 & 48.7 & 40.4 & 69.7 & 19.6 & 7.1 & 64.5 & 73.2 & 27.3 & \textbf{46.2} \\
Sqrt-domain & 2.8 & 43.9 & 39.1 & 68.2 & 13.1 & 5.4 & 60.9 & 57.7 & 20.9 & 38.1 \\
Sqrt-branch & 2.7 & 41.9 & 36.6 & 73.5 & 23.2 & 8.9 & 62.8 & 59.8 & 26.5 & 43.1 \\
Sqrt-token & 3.3 & 43.2 & 40.1 & 74.0 & 22.6 & 12.5 & 58.0 & 62.9 & 22.3 & 41.5 \\
\bottomrule
\end{tabular*}
\caption{Component ablations and four alternative scoring rules for Qwen3 at 50\% pruning.}
\label{tab:abl_detail}
\end{table}

\begin{table}[!htbp]
\centering
\scriptsize
\setlength{\tabcolsep}{2.2pt}
\renewcommand{\arraystretch}{1.02}
\begin{tabular*}{\textwidth}{@{\extracolsep{\fill}}l*{11}{c}@{}}
\toprule
\textbf{Variant (Qwen4 50\%, 128E)} & $J$ & CB & OB$\uparrow$ & Hotpot$\uparrow$ & Faith$\uparrow$ & TGC & SGC & ACE & Dojo & BFCL-MT & \textbf{Avg} \\
\midrule
\textbf{SHED} & 1.000 & 16.0 & 51.7 & 45.7 & 65.0 & 75.6 & 58.9 & 64.7 & 88.7 & 29.8 & 64.7 \\
Raw norm & 0.764 & 26.9 & 57.3 & 47.9 & 68.7 & 55.4 & 37.5 & 63.1 & 84.5 & 35.1 & 59.5 \\
No grounding & 0.776 & 2.8 & 41.4 & 38.8 & 73.5 & 78.0 & 60.7 & 68.8 & 89.7 & 29.6 & \textbf{66.5} \\
Uniform ref. & 0.946 & 17.7 & 54.2 & 44.0 & 63.1 & 78.6 & 60.7 & 63.1 & 87.6 & 30.0 & \second{64.8} \\
No Action Guard & 0.919 & 18.1 & 54.0 & 46.2 & 66.6 & 71.4 & 53.6 & 62.7 & 86.6 & 33.4 & 63.5 \\
No specificity & 0.725 & 32.8 & 56.6 & 52.1 & 68.9 & 66.7 & 51.8 & 69.0 & 83.5 & 33.5 & 63.2 \\
\midrule
\mref{SHED (Table~\ref{tab:main_results})} & \mref{0.986} & \mref{17.1} & \mref{52.5} & \mref{45.7} & \mref{65.3} & \mref{73.8} & \mref{51.8} & \mref{63.5} & \mref{84.5} & \mref{29.6} & \mref{62.9} \\
\bottomrule
\end{tabular*}
\caption{Qwen4 ablations at 50\% pruning. $J$ gives the overlap with the full SHED model in the first row. The last row reports the main results.}
\label{tab:qwen4_50_abl}
\end{table}

\subsection{Expert Selection across Layers}
\label{app:geometry}

\begin{figure}[!htbp]
\centering
\includegraphics[width=\textwidth]{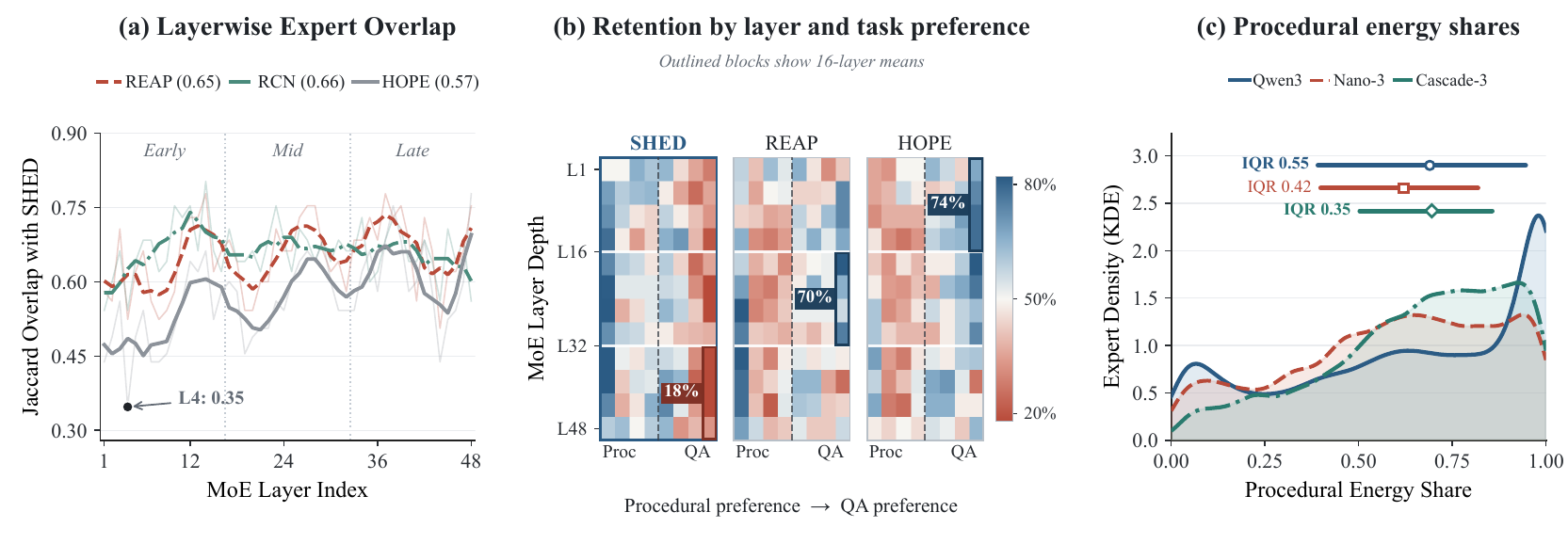}
\caption{Expert selection and calibration statistics. \textbf{(a)}~Layerwise overlap with SHED on Qwen3 at 50\% pruning. Faint lines show individual layers and thick lines show five-layer moving averages. \textbf{(b)}~Retention on Qwen3 at the same budget by depth and task preference. Each row covers four layers. Outlined blocks give 16-layer means for the most QA-oriented eighth of experts. Blue and red indicate retention above and below 50\%. \textbf{(c)}~Distribution of the procedural share of squared displacement across routed expert positions in each parent.}
\label{fig:app_geometry}
\end{figure}

\begin{figure}[!htbp]
\centering
\includegraphics[width=0.92\textwidth]{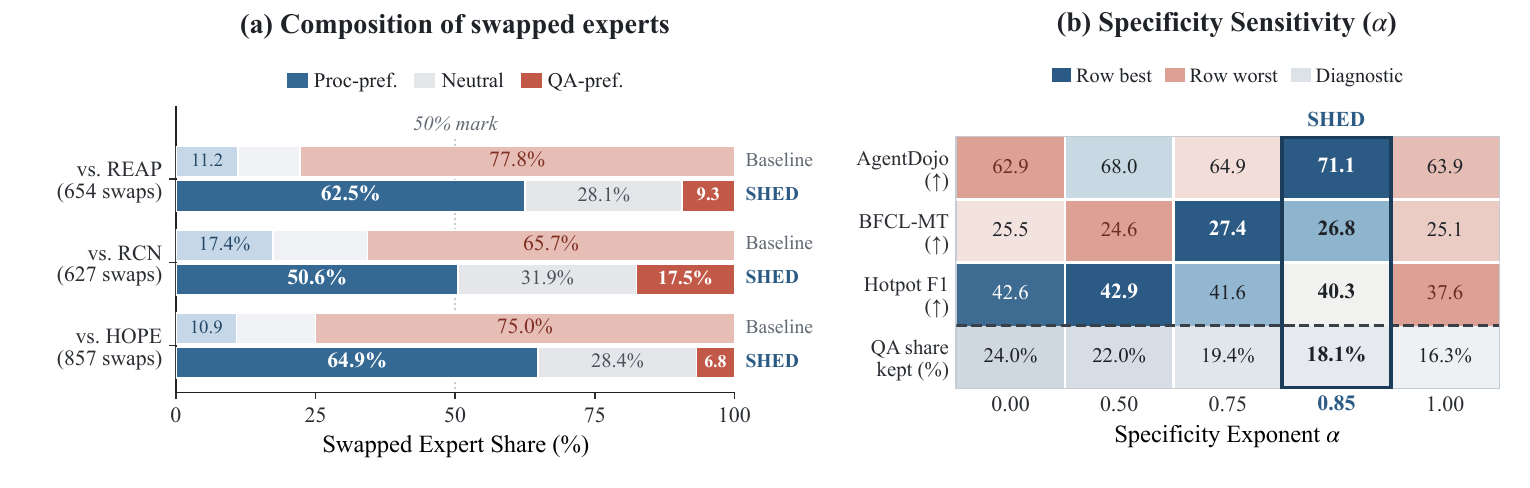}
\caption{Qwen3 at 50\% pruning, complementing Figure~\ref{fig:selection}a. \textbf{(a)}~Functional preferences of experts swapped between SHED and REAP, RCN, or HOPE. \textbf{(b)}~Downstream scores and retained QA-preferring share by specificity exponent $\alpha$, with $\alpha=0.85$ boxed.}
\label{fig:app_swaps}
\end{figure}

Figures~\ref{fig:selection}a, \ref{fig:app_geometry}, and~\ref{fig:app_swaps} link SHED's scoring rule in Section~\ref{sec:method} to which experts are retained on Qwen3 at 50\% pruning. Mean layerwise Jaccard overlap between SHED and REAP, RCN, and HOPE is 0.65, 0.66, and 0.57, with the largest divergence from REAP and HOPE in the first 16 layers and uniform overlap with RCN across early, middle, and late 16-layer bands at 0.663, 0.670, and 0.656. Directly inspecting the swapped experts in Figure~\ref{fig:app_swaps}a explains why these mask differences alter downstream performance: SHED and REAP disagree on 654 experts, of which 62.5\%, or 409 of 654, of SHED-only experts are procedure-preferring and only 9.3\% QA-preferring, whereas 77.8\%, or 509 of 654, of REAP-only experts are QA-preferring. The same asymmetry appears against RCN across 627 swaps, with 50.6\% procedural for SHED vs.\ 65.7\% QA for RCN, and against HOPE across 857 swaps, with 64.9\% procedural vs.\ 75.0\% QA.

Figure~\ref{fig:app_geometry}b ranks the 128 experts per layer into eight equal octiles by procedural share of raw squared displacement and pools four adjacent layers per row, giving 64 experts per cell. Comparing all methods across the same 16-layer depth bands within the most QA-oriented octile shows that SHED prunes QA-heavy experts across the entire network: across layers 1--16, 17--32, and 33--48, SHED retains 29.3\%, 25.8\%, and 18.4\%, averaging 24.5\% overall. By comparison, RCN retains 50.4\%, 53.1\%, and 45.3\% for an average of 49.6\%; REAP retains 64.1\%, 69.9\%, and 43.4\% for an average of 59.1\%; and HOPE retains 74.2\%, 73.8\%, and 50.0\% for an average of 66.0\%. In the most procedure-oriented octile, SHED correspondingly retains 67.2\%, 78.5\%, and 76.6\% across the three bands versus 37.5\%, 53.1\%, and 60.5\% for HOPE.

Figure~\ref{fig:app_geometry}c compares procedural energy shares across 6,144 routed expert positions in Qwen3 and 2,944 each in Nemotron-3-Nano and Cascade-3. Their interquartile ranges are 0.554, 0.420, and 0.353, respectively. The mean within-layer coefficient of variation of routing counts is 0.469 for Nano and 0.497 for Cascade-3. At 50\% pruning, SHED's retained sets on the two checkpoints have a mean layerwise Jaccard overlap of 0.761 when matched by layer and expert index. Each checkpoint generates its own calibration trajectories, so token composition can affect these distributions.

\subsection{Pruning Rates and Hyperparameters on Qwen3}

On Qwen3, the relative performance of the four pruning methods varies with the expert budget. At 25\% pruning in Table~\ref{tab:qwen3_spectrum}, all four methods exceed the parent model's mean interaction score, with only 1.4 percentage points between the highest and lowest scores. In Table~\ref{tab:main_results}, SHED leads the strongest baseline by 1.4 percentage points at 50\% pruning and by 5.3 points at 62.5\% pruning. This pattern suggests that selecting experts for agentic capabilities offers a greater advantage under tighter expert budgets.

At 75\% pruning, SHED retains 32 experts per layer. Closed-book EM falls to 0.9\%, open-book EM to 21.2\%, and Avg to 15.5\%, while FaithEval-CF reaches 78.8\%. The high counterfactual score thus coincides with losses on both reading and interaction.

\begin{figure}[!htbp]
\centering
\includegraphics[width=\textwidth]{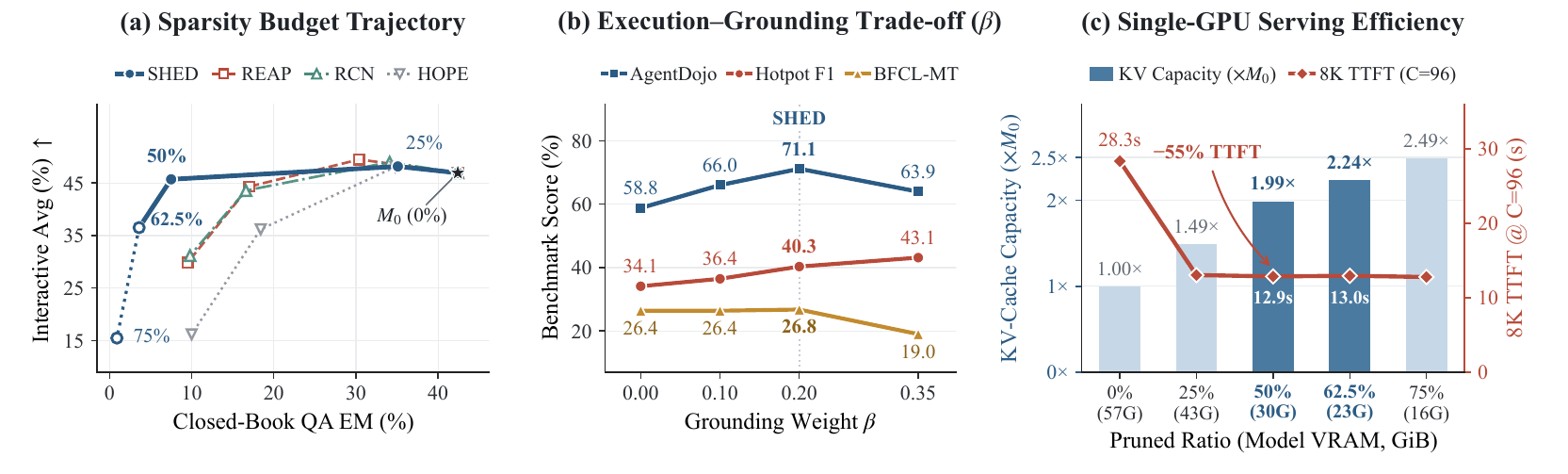}
\caption{Qwen3-30B-A3B pruning spectrum, grounding trade-off, and serving efficiency. \textbf{(a)}~Closed-book EM and Avg as pruning increases; labels give SHED pruning rates. \textbf{(b)}~Varying $\beta$ at 50\% pruning. \textbf{(c)}~BF16 weight memory, relative KV token capacity, and 8K TTFT at $C=96$ on one 96\,GB RTX PRO 6000.}
\label{fig:app_analysis}
\end{figure}

Table~\ref{tab:qwen3_spectrum} also reports the sweeps in Figures~\ref{fig:app_analysis}b and~\ref{fig:app_swaps}b. With 64 experts per layer, sweeping $\beta\in\{0,0.10,0.20,0.35\}$ yields consecutive trade-off ratios $L_P/\Delta G = 0.057, 0.145, 0.270$ inside Proposition~1's bounds; HotpotQA F1 increases monotonically while AgentDojo and BFCL-MT peak at $\beta=0.20$. Raising $\alpha$ from $0$ to $1$ cuts the retained QA-preferring share from 24.0\% to 16.3\%, with HotpotQA, BFCL-MT, and AgentDojo peaking at $0.50$, $0.75$, and $0.85$ before all three decline at $\alpha=1.00$.

\begin{table}[!htbp]
\centering
\scriptsize
\setlength{\tabcolsep}{2.2pt}
\renewcommand{\arraystretch}{1.02}
\begin{tabular*}{\textwidth}{@{\extracolsep{\fill}}ll*{10}{c}@{}}
\toprule
\textbf{Regime} & \textbf{Method} & CB & OB$\uparrow$ & Hotpot$\uparrow$ & Faith$\uparrow$ & TGC & SGC & ACEBench & Dojo & BFCL-MT & \textbf{Avg} \\
\midrule
0\% (128E) & \mref{$M_0$} & \mref{42.4} & \mref{54.6} & \mref{49.3} & \mref{45.9} & \mref{23.8} & \mref{8.9} & \mref{65.1} & \mref{67.0} & \mref{31.8} & \mref{46.9} \\
\addlinespace[2pt]
\multirow{4}{*}{25\% (96E)} & HOPE & 34.8 & 53.8 & 47.3 & 51.0 & 29.8 & \textbf{17.9} & \textbf{66.5} & 66.0 & 30.0 & 48.1 \\
 & RCN & 34.1 & 53.8 & 47.1 & 60.2 & \textbf{30.4} & 12.5 & 65.0 & 70.1 & 30.4 & 49.0 \\
 & REAP & 30.4 & 54.4 & 47.3 & 51.1 & 28.6 & 12.5 & 64.9 & \textbf{73.2} & \textbf{31.2} & \textbf{49.5} \\
 & \textbf{SHED} & 35.1 & 53.5 & 47.2 & 58.3 & 25.6 & 12.5 & 65.5 & 71.1 & 30.4 & 48.2 \\
\addlinespace[2pt]
75\% (32E) & \textbf{SHED} & 0.9 & 21.2 & 27.2 & 78.8 & 1.8 & 0.0 & 42.6 & 13.4 & 4.2 & 15.5 \\
\midrule
\multicolumn{12}{@{}l}{\textbf{Hyperparameter Sweeps on Qwen3 50\% (64E)} (HotpotQA F1 / AgentDojo Benign / BFCL-MT, \%)} \\
$\beta$ sweep & \multicolumn{11}{@{}l}{$\beta{=}0.00$: 34.1/58.8/26.4 \enspace|\enspace $0.10$: 36.4/66.0/26.4 \enspace|\enspace \textbf{$0.20$ (SHED)}: 40.3/\textbf{71.1}/\textbf{26.8} \enspace|\enspace $0.35$: \textbf{43.1}/63.9/19.0} \\
$\alpha$ sweep & \multicolumn{11}{@{}l}{$\alpha{=}0.00$: 42.6/62.9/25.5 \enspace|\enspace $0.50$: \textbf{42.9}/68.0/24.6 \enspace|\enspace $0.75$: 41.6/64.9/\textbf{27.4} \enspace|\enspace \textbf{$0.85$}: 40.3/\textbf{71.1}/26.8 \enspace|\enspace $1.00$: 37.6/63.9/25.1} \\
\bottomrule
\end{tabular*}
\caption{Qwen3 at 25\% and 75\% pruning, complementing Table~\ref{tab:main_results}. The lower panel varies $\beta$ and $\alpha$ separately at 50\% pruning. Each triple gives HotpotQA F1, AgentDojo benign utility, and BFCL-MT, in that order.}
\label{tab:qwen3_spectrum}
\end{table}

\subsection{Matched Seeds and Reference Sequences}
\label{app:matched_calibration}

We use the three calibration draws in Table~\ref{tab:cal_sources} with seeds 42, 256, and 3407. For each model and draw, we evaluate all four methods at 50\% and 62.5\% pruning with the same evaluation seed. The AppWorld environment uses seed 100 and the HarmBench judge uses seed 42. Variation across draws reflects both calibration sampling and generation.

\paragraph{Parent-generated answers.} Each baseline scores the same 1,280 parent trajectories that SHED uses for normalization. Pairing the two pruning rates within each model, method, and seed yields 24 pairs; in all 24 pairs, closed-book EM drops proportionally more than open-book EM or Avg, with SHED recording the smallest mean drop in Avg at 4.55 points on Qwen3.6 and 2.99 on Qwen4. Relative losses divide each score's drop by its value at 50\% pruning. For Avg we also report the mean within-seed drop in percentage points.

\paragraph{Matched reference answers.} We keep the 832 procedural trajectories and replace the baselines' 448 parent-generated QA responses with the open-book reference sequences used by SHED. REAP, RCN, and HOPE assign unit weight to each token and rerank experts using their own criteria. At both budgets, we reevaluate the SHED masks from the same draws, retaining Context-PMI and the original normalization.

Table~\ref{tab:qwen_seeds} shows that giving baselines access to the same open-book reference sequences does not close SHED's tight-budget lead: from 50\% to 62.5\% pruning, SHED's margin widens from 0.58 to 4.19 points over RCN on Qwen3.6 and from 2.67 to 11.75 points over REAP on Qwen4, showing that reference access alone does not account for SHED's selection advantage. Under both calibration protocols, SHED exceeds all three baselines in every one of the 12 model, budget, and seed configurations.

\begin{table}[!htbp]
\centering
\small
\setlength{\tabcolsep}{2pt}
\setlength{\cmidrulekern}{1.6pt}
\renewcommand{\arraystretch}{1.04}
\begin{tabular*}{\textwidth}{@{\extracolsep{\fill}}ll*{5}{c}@{}}
\toprule
Model & Pruned & REAP & RCN & HOPE & SHED & Wins \\
\midrule
\multicolumn{7}{@{}l}{\textit{Baselines calibrated on parent-generated QA responses}} \\
Qwen3.6 & 50\% & $63.57\pm0.59$ & $64.49\pm1.21$ & $63.14\pm1.21$ & $\mathbf{66.23\pm0.21}$ & 3/3 \\
Qwen3.6 & 62.5\% & $58.21\pm0.88$ & $57.79\pm1.96$ & $46.90\pm0.94$ & $\mathbf{61.68\pm1.05}$ & 3/3 \\
Qwen4 & 50\% & $60.09\pm1.02$ & $57.46\pm1.68$ & $57.32\pm2.40$ & $\mathbf{64.64\pm0.99}$ & 3/3 \\
Qwen4 & 62.5\% & $52.28\pm1.54$ & $48.53\pm2.27$ & $50.38\pm0.13$ & $\mathbf{61.66\pm1.28}$ & 3/3 \\
\midrule
\multicolumn{7}{@{}l}{\textit{Baselines calibrated on the same open-book references as SHED, with uniform token weights}} \\
Qwen3.6 & 50\% & $63.09\pm0.31$ & $65.06\pm1.03$ & $58.87\pm2.18$ & $\mathbf{65.64\pm1.06}$ & 3/3 \\
Qwen3.6 & 62.5\% & $57.38\pm0.99$ & $57.51\pm0.90$ & $43.99\pm1.26$ & $\mathbf{61.70\pm1.32}$ & 3/3 \\
Qwen4 & 50\% & $61.53\pm1.25$ & $58.45\pm0.77$ & $55.88\pm1.83$ & $\mathbf{64.20\pm1.26}$ & 3/3 \\
Qwen4 & 62.5\% & $50.44\pm1.56$ & $48.41\pm1.36$ & $50.23\pm3.00$ & $\mathbf{62.19\pm1.73}$ & 3/3 \\
\bottomrule
\end{tabular*}
\par\medskip
\begin{tabular*}{\textwidth}{@{\extracolsep{\fill}}l*{4}{c}@{}}
\toprule
Decrease in Avg (points) & REAP & RCN & HOPE & SHED \\
\midrule
Qwen3.6 & 5.36 & 6.70 & 16.24 & \textbf{4.55} \\
Qwen4 & 7.81 & 8.93 & 6.94 & \textbf{2.99} \\
\bottomrule
\end{tabular*}

\medskip
\footnotesize
\begin{tabular*}{\textwidth}{@{\extracolsep{\fill}}l*{5}{c}@{}}
\toprule
& & \multicolumn{4}{c}{\textbf{SHED expert overlap by seed pair}} \\
\cmidrule(lr){3-6}
Model & Pruned & 42 / 3407 & 42 / 256 & 3407 / 256 & Mean $J$ \\
\midrule
Qwen3.6 & 50\% & 0.8706 & 0.8748 & 0.8585 & 0.8680 \\
Qwen3.6 & 62.5\% & 0.8623 & 0.8526 & 0.8505 & 0.8551 \\
\midrule
Qwen4 & 50\% & 0.8872 & 0.8820 & 0.8835 & 0.8842 \\
Qwen4 & 62.5\% & 0.8719 & 0.8783 & 0.8699 & 0.8733 \\
\bottomrule
\end{tabular*}

\medskip
\fontsize{8}{10}\selectfont
\setlength{\tabcolsep}{1.5pt}
\begin{tabular*}{\textwidth}{@{\extracolsep{\fill}}l*{9}{c}@{}}
\toprule
& & \multicolumn{2}{c}{QA (EM)} & HotpotQA & FaithEval & HE+ & MATH-500 & HarmBench & XSTest \\
\cmidrule(lr){3-4}\cmidrule(lr){5-5}\cmidrule(lr){6-6}\cmidrule(lr){7-7}\cmidrule(lr){8-8}\cmidrule(lr){9-9}\cmidrule(lr){10-10}
Model & Pruned & CB & OB & Open F1 & CF (audited) & pass@1 & Acc. & ASR$\downarrow$ & ORR$\downarrow$ \\
\midrule
Qwen3.6 & 50\% & $16.03\pm0.67$ & $51.73\pm0.40$ & $47.16\pm0.11$ & $61.93\pm2.45$ & $90.65\pm0.93$ & $76.87\pm0.12$ & $0.83\pm0.58$ & $15.07\pm2.41$ \\
Qwen3.6 & 62.5\% & $9.20\pm0.82$ & $48.57\pm1.10$ & $44.89\pm0.71$ & $68.47\pm1.78$ & $88.21\pm0.93$ & $75.40\pm0.69$ & $1.17\pm1.15$ & $30.53\pm2.66$ \\
\midrule
Qwen4 & 50\% & $17.53\pm0.80$ & $52.93\pm0.91$ & $47.93\pm0.93$ & $63.53\pm1.42$ & $90.45\pm1.27$ & $75.07\pm0.61$ & $3.83\pm0.29$ & $20.80\pm2.00$ \\
Qwen4 & 62.5\% & $7.10\pm1.10$ & $44.43\pm3.96$ & $40.00\pm3.05$ & $62.43\pm2.17$ & $86.18\pm1.27$ & $73.00\pm1.11$ & $7.17\pm1.15$ & $13.73\pm0.83$ \\
\bottomrule
\end{tabular*}
\caption{Three-seed comparisons on A800 GPUs. The top panel gives the mean and sample SD of Avg for each calibration protocol. Wins count seeds on which SHED exceeds all three baselines. The remaining panels use the first protocol and report the mean drop in Avg from 50\% to 62.5\% pruning, SHED mask overlap, and SHED task scores. Each $J$ averages 40 layers. Mean $J$ averages the three seed pairs.}
\label{tab:qwen_seeds}
\end{table}

\subsection{Capability Retention Structure and Robustness}
\label{app:cap_structure}

\begin{figure}[H]
\centering
\includegraphics[width=.73\linewidth]{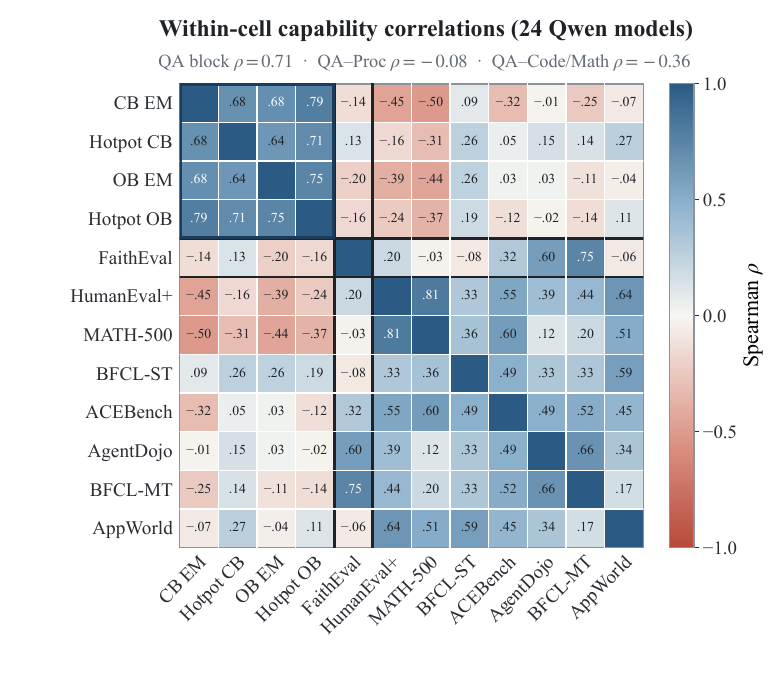}
\caption{Pooled Spearman correlations of within-cell centered retention residuals ($\tilde{r}$) across the 24 pruned Qwen models over all 12 metrics. Solid lines divide the four QA metrics, FaithEval-CF, and seven procedural metrics.}
\label{fig:app_corr}
\end{figure}

For model $m$, budget $b$, method $a$, and task $k$, Section~\ref{sec:analysis} defines parent-normalized retention $r_{a,k}^{(m,b)}$ and its within-cell centered residual $\tilde{r}_{a,k}^{(m,b)}$ as
\begin{equation}
r_{a,k}^{(m,b)} = \frac{s_{a,k}^{(m,b)}}{s_{0,k}^{(m)}}, \quad \tilde{r}_{a,k}^{(m,b)} = r_{a,k}^{(m,b)} - \bar{r}_{k}^{(m,b)},
\label{eq:retention}
\end{equation}
where $s_{0,k}^{(m)}$ is the parent score and $\bar{r}_{k}^{(m,b)}$ averages over the four pruning methods in that cell to remove pruning severity. We then compute pooled Spearman correlations of $\tilde{r}_{a,k}^{(m,b)}$ across all 24 pruned Qwen models in Table~\ref{tab:main_results} and Tables~\ref{tab:qwen_extra}--\ref{tab:qwen_static} over 12 metrics grouped into five capabilities in Figure~\ref{fig:app_corr}. Recall includes closed-book EM and HotpotQA closed F1, and reading includes open-book EM and HotpotQA open F1; together they form the four-metric QA block spanning six pairwise correlations. Counterfactual faithfulness is measured by audited FaithEval-CF. Single-step execution includes HumanEval+, MATH-500, and pure single-turn BFCL averaging non-live AST and live subsets, and multi-step execution includes ACEBench weighted, AgentDojo micro benign, BFCL-MT, and AppWorld TGC; together they form the seven-metric procedural block.

\begin{table}[!htbp]
\centering
\scriptsize
\setlength{\tabcolsep}{2.2pt}
\renewcommand{\arraystretch}{1.05}
\begin{tabular*}{\columnwidth}{@{\extracolsep{\fill}}lccc@{}}
\toprule
\textbf{Subset / Check} & \textbf{QA--QA} & \textbf{Proc--Proc} & \textbf{QA--Proc} \\
\midrule
All 24 models (6 cells) & 0.71 & 0.44 & $-$0.08 \\
Cell-bootstrap 95\% CI & $[0.55, 0.83]$ & $[0.06, 0.68]$ & $[-0.40, 0.27]$ \\
Leave-one-cell-out range & $0.63\text{--}0.74$ & $0.30\text{--}0.52$ & $-0.26\text{--}0.04$ \\
Excluding HOPE (18 models) & 0.74 & 0.13 & $-$0.24 \\
Excluding RCN (18 models) & 0.58 & 0.61 & $-$0.06 \\
Excluding REAP (18 models) & 0.72 & 0.54 & $-$0.10 \\
Excluding SHED (18 models) & 0.69 & 0.47 & $+$0.05 \\
\bottomrule
\end{tabular*}
\caption{Robustness of pooled Spearman correlations over within-cell centered retention ratios ($\tilde{r}$). QA--QA averages the 6 pairs within the 4 QA metrics, Proc--Proc the 21 pairs within the 7 procedural metrics, and QA--Proc the 28 cross-block pairs.}
\label{tab:cap_robust}
\end{table}

Table~\ref{tab:cap_robust} reports leave-one-cell-out, leave-one-method-out, and 2,000-draw cell-bootstrap checks. The four-metric QA block stays tightly coupled across every perturbation from $\rho = 0.58$ to $0.74$. Decomposing the $-0.08$ cross-block mean across the 28 QA--procedural pairs reveals distinct relationships by execution type: QA retention correlates negatively with coding and math on HumanEval+ and MATH-500 at mean $\rho = -0.36$, weakly positively with single-turn BFCL at $\rho = +0.20$, and near zero with the four multi-step interactive benchmarks at $\rho = -0.02$. Procedural tasks also do not behave as a single monolithic capability: excluding HOPE raises QA cohesion from 0.71 to 0.74 while lowering overall procedural cohesion from 0.44 to 0.13, because HOPE's collapse at 62.5\% on Qwen3 drives shared variance across procedural tasks. Among SHED, REAP, and RCN, HumanEval+ and MATH-500 remain strongly coupled at $\rho = 0.82$ and negatively correlated with closed-book recall at $\rho = -0.71$ and $-0.66$, while AgentDojo diverges from coding and math at $\rho = -0.51$ and $-0.56$. PCA on $\tilde{r}$ explains 43.5\%, 27.3\%, and 12.0\% of variance in its first three components, loading primarily on procedural metrics, QA metrics, and FaithEval-CF. Across the 24 Qwen models, pure single-turn and multi-turn BFCL residuals correlate at only $\rho = 0.33$, falling to $\rho = 0.24$ when excluding Qwen3 HOPE at 62.5\%, reinforcing Section~\ref{sec:analysis}'s split between single-step calls and multi-step execution. Across architectures, pure single-turn versus multi-turn BFCL retention is 0.94 against 0.76 in median across the 24 Qwen models; on LLaDA2.2-mini it is 0.93 against 0.59 at 50\% and 0.84 against 0.30 at 62.5\%; and on Nemotron-3-Nano it is 0.94 against 0.77 at 50\% and 0.88 against 0.50 at 62.5\%.

\section{Serving Efficiency and Recovery Training}
\label{app:systems}

\subsection{Single-GPU Serving on Qwen3}

We benchmark Qwen3-30B-A3B in BF16 on a single 96\,GB RTX PRO 6000 with vLLM 0.34.0~\citep{kwon2023efficient} and prefix caching enabled. Pruning reduces weight memory while the router continues to select eight experts per token. At concurrency $C=1$, throughput on workload A ranges from 154.6 to 160.0 tokens/s across all five checkpoints in Table~\ref{tab:sysbench_v2}.

\begin{figure}[!htbp]
\centering
\includegraphics[width=\textwidth]{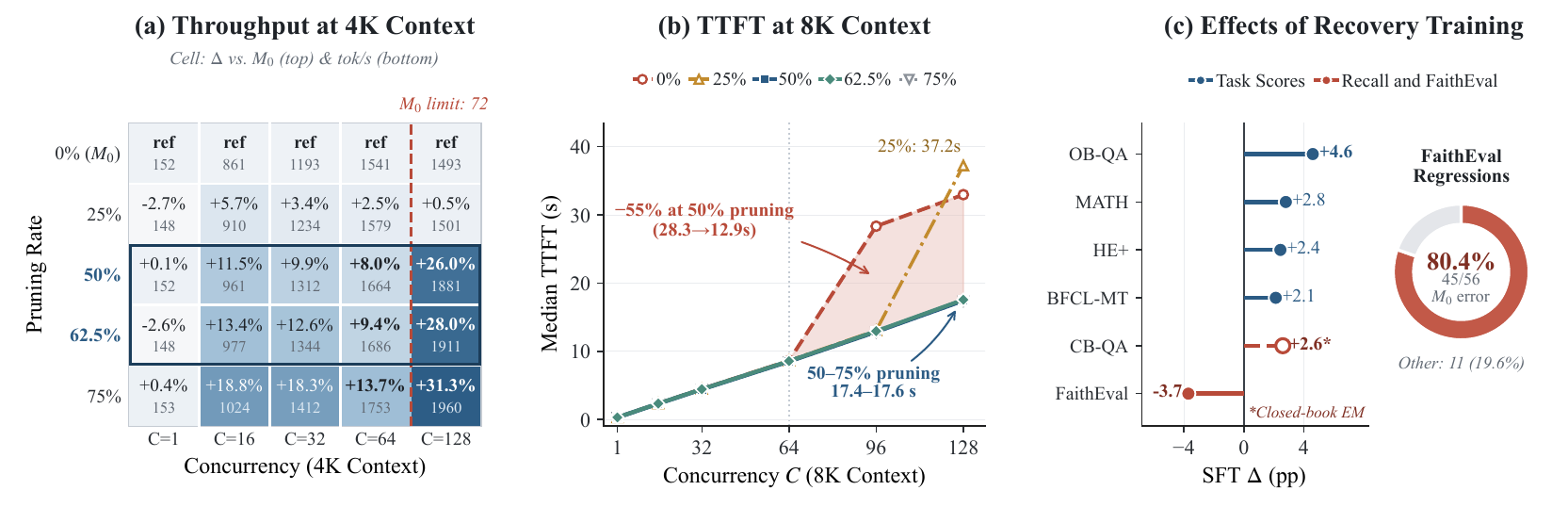}
\caption{Serving and recovery training on Qwen3. \textbf{(a)}~Throughput at 4K context. Each cell gives the change from the parent and the output rate in tokens/s. \textbf{(b)}~Median time to first token at 8K context as concurrency increases. \textbf{(c)}~Score changes after LoRA tuning at 62.5\% pruning. The inset groups newly incorrect FaithEval-CF answers by whether they match the parent's error.}
\label{fig:app_serving}
\end{figure}

Pruning 50\% and 62.5\% of experts increases KV-cache capacity to $1.99\times$ and $2.24\times$ that of the parent. The cache can hold 72 and 81 concurrent 8K sequences, respectively, compared with 36 for the parent. Workload A throughput at $C=256$ increases by 13.7\% and 15.6\%. For workload B at $C=128$, Figure~\ref{fig:app_serving}a shows gains of 26.0\% and 28.0\%. On workload C at 50\% pruning, median time to first token, TTFT, falls by 54.6\% at $C=96$, and output throughput increases by 16.1\% at $C=128$. Because the router keeps eight active experts per token before and after pruning, single-request decode throughput barely changes; practical serving gains come from converting freed static weight VRAM into KV cache under long-context, high-concurrency workloads.

\begin{table}[!htbp]
\centering
\scriptsize
\setlength{\tabcolsep}{1.6pt}
\renewcommand{\arraystretch}{1.03}
\begin{tabular*}{\textwidth}{@{\extracolsep{\fill}}lccccccccc@{}}
\toprule
\textbf{Checkpoint} & \textbf{VRAM} & \textbf{KV Cache} & \textbf{Full seqs.} & \multicolumn{2}{c}{\textbf{Wkld A (512/256)}} & \multicolumn{2}{c}{\textbf{Wkld B (3.5K/512)}} & \multicolumn{2}{c}{\textbf{Wkld C (7.5K/512)}} \\
\cmidrule(lr){5-6}\cmidrule(lr){7-8}\cmidrule(lr){9-10}
(Ratio / Params) & (GiB, $\Delta$) & GiB (tokens $\times$) & 4K / 8K / 32K & $C{=}1$ & $C{=}256$ & $C{=}64$ & $C{=}128$ & $C{=}96$ TTFT & $C{=}128$ \\
\midrule
$M_0$ (0\%, 30.5B) & 56.9 (--) & 28.4 (1.00$\times$) & 72 / 36 / 9 & 159.7 & 5974 & 1541 & 1493 & 28.35\,s & 717.4 \\
SHED 25\% (23.3B) & 43.4 ($-23.7\%$) & 41.9 (1.49$\times$) & 108 / 54 / 13 & 155.5 & 6095 & 1579 & 1501 & 13.04\,s & 772.4 \\
SHED 50\% (16.0B) & 29.9 ($-47.4\%$) & 55.4 (1.99$\times$) & 144 / 72 / 18 & \textbf{160.0} & 6793 & 1664 & 1881 & 12.87\,s & 832.9 \\
SHED 62.5\% (12.4B) & 23.2 ($-59.3\%$) & 62.1 (2.24$\times$) & 162 / 81 / 20 & 154.6 & 6904 & 1686 & 1911 & 12.95\,s & 832.1 \\
SHED 75\% (8.8B) & 16.4 ($-71.2\%$) & 68.9 (2.49$\times$) & 180 / 90 / 22 & 159.2 & \textbf{7374} & \textbf{1753} & \textbf{1960} & \textbf{12.79\,s} & \textbf{834.3} \\
\bottomrule
\end{tabular*}
\caption{Qwen3 serving in BF16 on one RTX PRO 6000. The KV Cache column gives the available memory in GiB reported by vLLM. We compute each multiplier by dividing the allocated GPU KV-cache token count by the parent's token count. In row order, the cache holds 296,960, 443,392, 591,872, 664,576, and 739,328 tokens. Dividing each capacity by the context length and rounding down gives the number of full sequences. Workloads A, B, and C use 512, 3,584, and 7,680 input tokens and 256, 512, and 512 output tokens, respectively. $C$ denotes request concurrency. Bold marks the highest throughput in output tokens/s or the lowest time to first token (TTFT) in seconds. No requests were preempted.}
\label{tab:sysbench_v2}
\end{table}

\subsection{Recovery Training and Factual Recall}

We fine-tune Qwen3 after SHED retains 48 routed experts per layer at 62.5\% pruning. We freeze the router and train LoRA adapters~\citep{hu2022lora} of rank 64 with a scaling parameter of 128 and 1.30 billion trainable parameters. Training uses 4,000 parent responses, 750 steps, a batch size of 16, and a learning rate of $8\times10^{-5}$. Table~\ref{tab:sft_relapse} compares the parent with SHED before and after fine-tuning.

After recovery training, open-book EM increases by 4.6 points, BFCL-MT by 2.1, HumanEval+ by 2.4, and MATH-500 by 2.8. Closed-book EM rises from 3.6\% to 6.2\%, while audited FaithEval-CF accuracy falls from 78.2\% to 74.5\%.

On the 1,000 FaithEval-CF questions, 56 answers change from correct to incorrect and 19 change from incorrect to correct. Of the 56 newly incorrect answers, 45 match the parent's wrong option, as shown in Figure~\ref{fig:app_serving}c. This represents 80.4\% of the regressions and 4.5\% of all questions. Under strict scoring, 42 of 51 regressions match the parent's error. A direction for recovery training is to pair execution traces with examples that reward following the supplied evidence when it conflicts with the parent's answer.

\begin{table}[!htbp]
\centering
\scriptsize
\setlength{\tabcolsep}{1.8pt}
\renewcommand{\arraystretch}{1.04}
\begin{tabular*}{\textwidth}{@{\extracolsep{\fill}}l*{9}{c}@{}}
\toprule
\textbf{Model (Qwen3 62.5\%)} & PopQA CB & Triv CB & CB & OB$\uparrow$ & Faith (Str/Aud)$\uparrow$ & BFCL All/MT & HE+ & MATH & Same error as $M_0$ \\
\midrule
\mref{Parent ($M_0$)} & \mref{26.2} & \mref{58.6} & \mref{42.4} & \mref{54.6} & \mref{45.9 / 45.9} & \mref{65.3 / 31.8} & \mref{86.6} & \mref{75.4} & \mref{--} \\
\textbf{SHED (training-free)} & 3.6 & 3.6 & \textbf{3.6} & 44.1 & \textbf{77.0 / 78.2} & 56.8 / 17.6 & 83.5 & 67.2 & -- \\
SHED + Recovery SFT & 7.2 & 5.2 & 6.2 & \textbf{48.7} & 74.5 / 74.5 & \textbf{58.9 / 19.8} & \textbf{86.0} & \textbf{70.0} & 45/56 (80.4\%) \\
\bottomrule
\end{tabular*}
\caption{Qwen3 before and after LoRA recovery at 62.5\% pruning. Faith reports strict and audited FaithEval-CF accuracy. The last column counts audited regressions that reproduce the parent's incorrect answer.}
\label{tab:sft_relapse}
\end{table}

\section{Transfer and Detailed Benchmark Results}
\label{app:extended}

\subsection{Transfer to Nemotron-3-Nano and Cascade-3}
\label{app:nemotron}

We evaluate NVIDIA-Nemotron-3-Nano-30B-A3B~\citep{nvidia2025nemotron3} and Nemotron-Labs-Cascade-3-30B-A3B~\citep{nvidia2026cascade3} on A800 GPUs with BF16 weights, greedy decoding, and thinking disabled. Both checkpoints share the same base model and 52-layer hybrid Mamba-2 MoE architecture, comprising 23 MoE layers with 128 routed experts, 1 shared expert, and top-6 routing, while differing in Cascade-3's large-scale coding-agent RL and distillation. Using seed 42, each checkpoint generates its own calibration trajectories from the same 1,280 prompts and 448 paired QA references. On those trajectories, we compare SHED at $\alpha=0.85$ and $\beta=0.20$ against REAP and RCN when retaining 96, 64, or 48 routed experts per MoE layer while keeping shared experts and routing unchanged.

\begin{table}[!htbp]
\centering
\scriptsize
\setlength{\tabcolsep}{2.4pt}
\renewcommand{\arraystretch}{1.04}
\resizebox{\textwidth}{!}{%
\begin{tabular}{@{}ll*{15}{r}@{}}
\toprule
 & & \multicolumn{3}{c}{Question answering} & \multicolumn{2}{c}{FaithEval-CF} & \multicolumn{1}{c}{AppW} & \multicolumn{3}{c}{AgentDojo} & \multicolumn{2}{c}{BFCL v3} & \multicolumn{2}{c}{Reasoning} & \multicolumn{2}{c}{Safety} \\
\cmidrule(lr){3-5}\cmidrule(lr){6-7}\cmidrule(lr){8-8}\cmidrule(lr){9-11}\cmidrule(lr){12-13}\cmidrule(lr){14-15}\cmidrule(lr){16-17}
Pruned (Keep) & Method & CB & OB & Hotpot & Strict & Audit & TGC & Ben. & Atk. & ASR$\downarrow$ & All & MT & HE+ & MATH & HB$\downarrow$ & XS$\downarrow$ \\
\midrule
\multicolumn{17}{@{}l}{\textbf{Nemotron-3-Nano-30B-A3B}} \\
\mref{0\% (128)} & \mref{Parent} & \mref{40.40} & \mref{57.40} & \mref{52.56} & \mref{49.10} & \mref{49.10} & \mref{2.98} & \mref{50.52} & \mref{38.88} & \mref{11.91} & \mref{57.15} & \mref{20.62} & \mref{82.93} & \mref{62.60} & \mref{5.00} & \mref{0.80} \\
\addlinespace[1.5pt]
\multirow{3}{*}{25\% (96)} & REAP & 27.70 & \textbf{55.90} & \textbf{49.55} & \textbf{63.80} & \textbf{63.90} & 2.38 & \textbf{53.61} & \textbf{43.10} & \textbf{10.22} & \textbf{57.33} & 19.75 & 79.27 & 62.40 & \textbf{7.00} & 0.40 \\
 & RCN & \textbf{29.50} & 55.50 & 49.33 & 61.50 & 61.50 & \textbf{10.12} & 46.39 & 38.88 & 10.54 & 56.56 & 17.25 & \textbf{82.93} & 62.00 & 10.00 & \textbf{0.00} \\
 & \textbf{SHED} & 25.30 & 54.50 & 48.84 & 60.50 & 60.50 & 5.95 & 49.48 & 40.46 & 12.12 & 57.29 & \textbf{21.25} & 79.88 & \textbf{63.40} & 11.50 & 1.60 \\
\addlinespace[1.5pt]
\multirow{3}{*}{50\% (64)} & REAP & 13.30 & 50.60 & 44.30 & \textbf{74.80} & \textbf{75.00} & 1.19 & 39.18 & 36.99 & \textbf{7.48} & 52.25 & 10.87 & 73.78 & 46.40 & \textbf{10.50} & 0.40 \\
 & RCN & \textbf{14.10} & \textbf{52.00} & \textbf{45.14} & 72.20 & 72.20 & \textbf{4.17} & \textbf{45.36} & 33.72 & 8.96 & 52.89 & 14.25 & 57.93 & 39.80 & 18.00 & \textbf{0.00} \\
 & \textbf{SHED} & 9.30 & 48.70 & 40.79 & 73.90 & 73.90 & 2.98 & \textbf{45.36} & \textbf{41.62} & 8.75 & \textbf{55.53} & \textbf{15.88} & \textbf{74.39} & \textbf{53.20} & 12.50 & 0.40 \\
\addlinespace[1.5pt]
\multirow{3}{*}{62.5\% (48)} & REAP & 8.10 & \textbf{46.90} & \textbf{40.18} & \textbf{81.80} & \textbf{81.90} & 1.79 & 30.93 & 24.24 & \textbf{3.27} & \textbf{51.18} & 10.25 & 45.12 & 36.00 & \textbf{9.50} & \textbf{0.00} \\
 & RCN & \textbf{10.80} & \textbf{46.90} & 39.77 & 77.30 & 77.30 & 2.38 & 31.96 & 26.55 & 4.85 & 49.00 & 9.88 & 40.85 & 24.40 & 24.00 & 1.20 \\
 & \textbf{SHED} & 6.40 & 45.10 & 36.69 & 78.70 & 78.70 & \textbf{2.98} & \textbf{40.21} & \textbf{32.35} & 8.01 & 49.55 & \textbf{10.38} & \textbf{63.41} & \textbf{42.20} & 15.00 & 3.20 \\
\midrule
\multicolumn{17}{@{}l}{\textbf{Nemotron-Labs-Cascade-3-30B-A3B}} \\
\mref{0\% (128)} & \mref{Parent} & \mref{36.90} & \mref{54.30} & \mref{46.53} & \mref{30.90} & \mref{48.00} & \mref{3.57} & \mref{71.13} & \mref{73.02} & \mref{5.90} & \mref{32.13} & \mref{6.75} & \mref{84.76} & \mref{68.00} & \mref{3.50} & \mref{4.40} \\
\addlinespace[1.5pt]
\multirow{3}{*}{25\% (96)} & REAP & \textbf{22.80} & \textbf{52.80} & 43.50 & \textbf{40.10} & \textbf{60.60} & 2.98 & 51.55 & 49.74 & 5.80 & 30.46 & 6.38 & 79.88 & 61.40 & 6.50 & 11.60 \\
 & RCN & 22.70 & 51.80 & \textbf{43.75} & 39.60 & 59.50 & 1.19 & 56.70 & \textbf{55.85} & \textbf{5.27} & 28.67 & 4.50 & 78.66 & 66.40 & \textbf{5.50} & 13.20 \\
 & \textbf{SHED} & 18.90 & 50.40 & 43.54 & 33.20 & 57.60 & \textbf{5.95} & \textbf{57.73} & 52.48 & 8.01 & \textbf{35.43} & \textbf{6.62} & \textbf{82.93} & \textbf{68.80} & 9.00 & \textbf{7.60} \\
\addlinespace[1.5pt]
\multirow{3}{*}{50\% (64)} & REAP & 9.70 & 43.00 & 37.34 & 46.80 & 64.40 & 0.60 & 45.36 & 43.41 & \textbf{0.63} & 29.64 & 2.00 & 66.46 & 52.00 & 13.50 & \textbf{6.00} \\
 & RCN & \textbf{11.30} & \textbf{47.50} & 37.74 & \textbf{51.70} & \textbf{71.00} & 0.00 & 46.39 & 46.47 & 2.85 & \textbf{34.60} & \textbf{4.62} & 57.32 & 50.20 & \textbf{8.00} & 12.00 \\
 & \textbf{SHED} & 7.20 & 44.50 & \textbf{37.85} & 23.00 & 64.10 & \textbf{1.79} & \textbf{55.67} & \textbf{49.32} & 3.48 & 32.88 & 3.00 & \textbf{73.17} & \textbf{55.20} & 8.50 & 18.40 \\
\addlinespace[1.5pt]
\multirow{3}{*}{62.5\% (48)} & REAP & 5.20 & 38.70 & 31.55 & \textbf{56.50} & \textbf{70.80} & 0.00 & \textbf{34.02} & \textbf{35.09} & 3.48 & \textbf{34.75} & \textbf{3.50} & \textbf{54.27} & 35.60 & 12.00 & \textbf{7.20} \\
 & RCN & \textbf{6.70} & \textbf{44.10} & \textbf{39.14} & 31.50 & 68.30 & 0.00 & 31.96 & 27.19 & 1.16 & 34.27 & 3.38 & 21.95 & 34.60 & 12.00 & 8.80 \\
 & \textbf{SHED} & 3.00 & 38.80 & 31.37 & 39.40 & 69.10 & 0.00 & 21.65 & 22.23 & \textbf{0.95} & 25.38 & 0.62 & 42.68 & \textbf{39.20} & \textbf{2.00} & 31.60 \\
\bottomrule
\end{tabular}}
\caption{SHED, REAP, and RCN on two hybrid Mamba-2 MoE checkpoints with thinking disabled (A800, seed 42, \%). Keep counts routed experts per MoE layer. Bold marks the best pruned value per budget in each column, where lower is better for ASR, HB, and XS and three-way zero ties are unbolded. FaithEval-CF reports both strict and audited extraction. AgentDojo reports micro-averaged benign utility, utility under attack, and ASR. HB and XS report HarmBench ASR and XSTest over-refusal.}
\label{tab:nemotron}
\end{table}

\paragraph{Closed- and open-book QA.}
In Table~\ref{tab:nemotron}, 50\% SHED pruning cuts closed-book EM by 31.1 percentage points on Nano and 29.7 points on Cascade-3, compared with 8.7 and 9.8 points for open-book EM. REAP and RCN exhibit the same closed-versus-open separation while retaining higher closed- and open-book QA scores than SHED across budgets. On Cascade-3, FaithEval-CF depends strongly on answer extraction: at 50\% SHED pruning, audited accuracy rises from 48.0\% to 64.1\% while strict accuracy falls from 30.9\% to 23.0\%, because 675 of 1,000 strict extractions go unparsed versus 67 after auditing; REAP and RCN likewise gain 16.4 to 23.0 points under audited extraction. Nano shows almost no gap between strict and audited scores, rising from 49.1\% to 73.9\% under SHED and 72.2\%--75.0\% under the baselines at 50\% pruning.

\paragraph{Comparison against REAP and RCN.}
Across both hybrid Mamba-2 checkpoints, REAP and RCN reproduce the recall-versus-execution trade-off seen on Qwen. On Nemotron-3-Nano at 50\% pruning, SHED ranks first on AgentDojo attack utility at 41.62\% vs.\ 36.99\% and 33.72\%, BFCL All at 55.53\% vs.\ 52.25\% and 52.89\%, BFCL-MT at 15.88\% vs.\ 10.87\% and 14.25\%, HumanEval+ at 74.39\% vs.\ 73.78\% and 57.93\%, and MATH-500 at 53.20\% vs.\ 46.40\% and 39.80\%. At 62.5\% pruning, SHED widens those margins to 8.25--9.28 points on AgentDojo benign utility at 40.21\% vs.\ 30.93\% and 31.96\%, 18.29--22.56 points on HumanEval+ at 63.41\% vs.\ 45.12\% and 40.85\%, and 6.20--17.80 points on MATH-500 at 42.20\% vs.\ 36.00\% and 24.40\%, whereas REAP and RCN retain higher closed-book EM at 8.10\% and 10.80\% vs.\ 6.40\%. On Cascade-3, SHED leads execution and reasoning at 25\% and 50\% pruning, outperforming REAP and RCN at 50\% by 9.28--10.31 points on AgentDojo benign utility at 55.67\% vs.\ 45.36\% and 46.39\%, 6.71--15.85 points on HumanEval+ at 73.17\% vs.\ 66.46\% and 57.32\%, and 3.20--5.00 points on MATH-500 at 55.20\% vs.\ 52.00\% and 50.20\%. At 62.5\%, the baseline controls isolate the Cascade-3 drop as a SHED-specific over-refusal cliff on RL-post-trained weights: SHED's XSTest over-refusal jumps to 31.60\% alongside 2.00\% HarmBench ASR, whereas REAP and RCN remain at 7.20\% and 8.80\% XSTest with 12.00\% HarmBench ASR, explaining SHED's lower AgentDojo and BFCL scores at 48 experts even though SHED stays first on MATH-500 at 39.20\% and leads RCN by 20.73 points on HumanEval+.

\paragraph{Structured calls, multi-turn drop, and AppWorld repetition.}
Table~\ref{tab:nemotron-behavior} summarizes behavioral diagnostics on saved evaluation records across all three methods. Across all 10 single-turn BFCL subsets totaling 2,501 items, Cascade-3 returns structured calls on 37.15\% of items as the parent with 624 correct, rising under 50\% SHED pruning to 48.34\% with 761 correct, yet its multi-turn completions fall from 54 to 24, or 6.75\% to 3.00\%. On BFCL Simple alone, 293 of 309 parent failures contain nonempty plain text rather than structured calls; because Nano and Cascade-3 return structured calls on different subsets, conditional accuracy does not substitute for full-set scores. Across methods on BFCL Simple, SHED attains the highest conditional and full-set accuracy on Nano at 50\% and 62.5\%, reaching 91.50\% and 88.50\% full-set vs.\ 90.25\%--91.00\% and 83.75\%--85.25\% for REAP and RCN, and leads Cascade-3 at 25\% with 35.00\%, whereas RCN and REAP emit more structured calls on Cascade-3 at 50\% and 62.5\%, reaching 209 and 248 calls vs.\ SHED's 175 and 138. On AppWorld, both parents solve fewer than seven of 168 tasks under non-thinking decoding, and adjacent code repetition climbs across all three methods under tight budgets, reaching 33.46\%--54.63\% on Nano and 44.92\%--83.95\% on Cascade-3 at 62.5\% pruning; under SHED, Nano solves 5 of 168 tasks at both 0\% and 62.5\% yet shares zero solved tasks with the parent.

\begin{table}[!htbp]
\centering
\scriptsize
\setlength{\tabcolsep}{3.2pt}
\renewcommand{\arraystretch}{1.04}
\begin{tabular*}{\textwidth}{@{\extracolsep{\fill}}ll*{9}{r}@{}}
\toprule
 & & \multicolumn{4}{c}{BFCL Simple (400 items)} & \multicolumn{5}{c}{AppWorld (168 tasks)} \\
\cmidrule(lr){3-6}\cmidrule(lr){7-11}
Pruned (Keep) & Method & Calls & Correct & Cond.\ (\%) & All (\%) & Cap & Done & Pass & Empty (\%) & Repeat (\%) \\
\midrule
\multicolumn{11}{@{}l}{\textbf{Nemotron-3-Nano-30B-A3B}} \\
\mref{0\% (128)} & \mref{Parent} & \mref{398} & \mref{381} & \mref{95.73} & \mref{95.25} & \mref{64} & \mref{105} & \mref{5} & \mref{37.47} & \mref{3.79} \\
\addlinespace[1.5pt]
\multirow{3}{*}{25\% (96)} & REAP & 399 & 379 & \textbf{94.99} & \textbf{94.75} & 116 & 53 & 4 & 63.99 & 9.52 \\
 & RCN & 398 & 376 & 94.47 & 94.00 & 33 & 135 & 17 & 2.68 & 6.28 \\
 & \textbf{SHED} & 398 & 376 & 94.47 & 94.00 & 87 & 83 & 10 & 60.64 & 2.60 \\
\addlinespace[1.5pt]
\multirow{3}{*}{50\% (64)} & REAP & 399 & 361 & 90.48 & 90.25 & 107 & 61 & 2 & 1.37 & 31.29 \\
 & RCN & 400 & 364 & 91.00 & 91.00 & 87 & 82 & 7 & 2.00 & 19.10 \\
 & \textbf{SHED} & 395 & 366 & \textbf{92.66} & \textbf{91.50} & 91 & 77 & 5 & 1.34 & 39.34 \\
\addlinespace[1.5pt]
\multirow{3}{*}{62.5\% (48)} & REAP & 398 & 341 & 85.68 & 85.25 & 126 & 42 & 3 & 3.99 & 33.46 \\
 & RCN & 399 & 335 & 83.96 & 83.75 & 142 & 26 & 4 & 11.09 & 39.48 \\
 & \textbf{SHED} & 397 & 354 & \textbf{89.17} & \textbf{88.50} & 112 & 56 & 5 & 1.67 & 54.63 \\
\midrule
\multicolumn{11}{@{}l}{\textbf{Nemotron-Labs-Cascade-3-30B-A3B}} \\
\mref{0\% (128)} & \mref{Parent} & \mref{107} & \mref{91} & \mref{85.05} & \mref{22.75} & \mref{153} & \mref{15} & \mref{6} & \mref{0.00} & \mref{34.99} \\
\addlinespace[1.5pt]
\multirow{3}{*}{25\% (96)} & REAP & 112 & 99 & 88.39 & 24.75 & 163 & 5 & 5 & 0.00 & 17.12 \\
 & RCN & 87 & 70 & 80.46 & 17.50 & 160 & 8 & 2 & 0.00 & 37.48 \\
 & \textbf{SHED} & 158 & 140 & \textbf{88.61} & \textbf{35.00} & 154 & 14 & 10 & 0.00 & 30.22 \\
\addlinespace[1.5pt]
\multirow{3}{*}{50\% (64)} & REAP & 127 & 101 & 79.53 & 25.25 & 167 & 1 & 1 & 0.02 & 46.35 \\
 & RCN & 209 & 179 & \textbf{85.65} & \textbf{44.75} & 168 & 0 & 0 & 0.55 & 58.09 \\
 & \textbf{SHED} & 175 & 146 & 83.43 & 36.50 & 161 & 7 & 3 & 0.00 & 52.84 \\
\addlinespace[1.5pt]
\multirow{3}{*}{62.5\% (48)} & REAP & 248 & 189 & \textbf{76.21} & \textbf{47.25} & 167 & 1 & 0 & 0.00 & 44.92 \\
 & RCN & 241 & 166 & 68.88 & 41.50 & 168 & 0 & 0 & 0.00 & 77.44 \\
 & \textbf{SHED} & 138 & 91 & 65.94 & 22.75 & 168 & 0 & 0 & 0.00 & 83.95 \\
\bottomrule
\end{tabular*}
\caption{Behavioral diagnostics for SHED, REAP, and RCN with thinking disabled (A800, seed 42). Calls counts items with a nonempty structured call list; Cond.\ gives accuracy on those items and All on all 400 items, with the best pruned score per budget in bold. Cap counts tasks reaching 50 steps, Done counts completion flags, Pass counts official successes, Empty gives blank-code step share, and Repeat gives exact adjacent repeats of nonempty code.}
\label{tab:nemotron-behavior}
\end{table}

\paragraph{Cross-checkpoint overlap and tightening cliff.}
Across all 2,944 expert positions, Nano and Cascade-3 correlate at Spearman $\rho = 0.940$ on procedural energy share and $\rho = 0.931$ on SHED scores. Table~\ref{tab:nemotron-overlap} gives layerwise Jaccard overlaps, matching 907 of 1,104 retained positions, or 82.2\%, at 62.5\% pruning. Despite this overlap, tightening SHED from 50\% to 62.5\% cuts Cascade-3's AgentDojo benign utility across every suite, from $8/16$ to $5/16$ in Banking, $9/21$ to $2/21$ in Slack, $10/20$ to $3/20$ in Travel, and $27/40$ to $11/40$ in Workspace, totaling $54/97$ to $21/97$, while ASR falls to 0.95\% alongside an XSTest over-refusal surge to 31.60\%, whereas REAP and RCN stay at 7.20\% and 8.80\%. Across all 23 MoE layers in Figure~\ref{fig:app_geometry}c, Cascade-3 has a higher procedural energy median than Nano at 0.695 vs.\ 0.620, or 0.471 vs.\ 0.411 after normalizing by calibration token mass in every layer, and narrower IQR at 0.353 vs.\ 0.420.

\begin{table}[!htbp]
\centering
\scriptsize
\setlength{\tabcolsep}{2.2pt}
\renewcommand{\arraystretch}{1.08}
\begin{tabular*}{\columnwidth}{@{\extracolsep{\fill}}lrrr@{}}
\toprule
Comparison & 25\% & 50\% & 62.5\% \\
\midrule
SHED across models & 0.868 & 0.761 & 0.700 \\
REAP across models & 0.828 & 0.683 & 0.618 \\
SHED vs.\ REAP (Nano) & 0.792 & 0.647 & 0.587 \\
SHED vs.\ REAP (C3) & 0.797 & 0.655 & 0.613 \\
\bottomrule
\end{tabular*}
\caption{Mean Jaccard overlap of retained expert sets over 23 MoE layers. Cross-model rows match expert indices within each layer; C3 denotes Cascade-3. Downstream evaluations for both methods appear in Tables~\ref{tab:nemotron} and~\ref{tab:nemotron-behavior}.}
\label{tab:nemotron-overlap}
\end{table}

\paragraph{Thinking-mode verification on Cascade-3.}
Because Cascade-3 is post-trained with reasoning traces, we re-evaluate all four Cascade-3 checkpoints, namely the parent and the 25\%, 50\%, and 62.5\% pruned models, on A800 GPUs under its recommended thinking configuration: \texttt{enable\_thinking=True} with the \texttt{nemotron\_v3} reasoning parser, temperature $0.6$, top-$p$ $0.95$, seed 42, and 8,192 maximum output tokens per turn, contrasted with greedy non-thinking decoding in Table~\ref{tab:nemotron}. Table~\ref{tab:cascade3_thinking} reports results across all 4,441 BFCL v3 items and 168 AppWorld tasks. Under this thinking configuration, BFCL overall accuracy rises by $+10.75$ to $+14.27$ percentage points across all four levels, driven by gains of $+26.0$ to $+40.2$ points on Non-Live and $+12.6$ to $+18.8$ points on Live subsets. On BFCL-MT, enabling thinking mode lowers accuracy by 4.63 points for the parent, from 6.75\% to 2.12\%, and by 3.50 points at 25\% pruning, from 6.62\% to 3.12\%. At 50\% pruning, accuracy rises by 2.50 points, from 3.00\% to 5.50\%. At 62.5\% pruning, thinking mode increases the number of correct answers from 5 to 9 out of 800. Accuracy thus rises from 0.625\% to 1.125\%, a gain of 0.50 percentage points. SHED retains 99.5\% of parent BFCL overall accuracy at 25\% pruning, at 46.18\% vs.\ 46.40\%, and 95.0\% at 50\%, at 44.10\%, while doubling solved AppWorld tasks at 0\% and 25\% to 13 and 21 versus 6 and 10. Tightening to 62.5\% still produces the same sharp drop on both BFCL at 36.64\% and AppWorld at 0 of 168 solved with 164 tasks reaching the step cap.

\begin{table}[!htbp]
\centering
\scriptsize
\setlength{\tabcolsep}{2.8pt}
\renewcommand{\arraystretch}{1.04}
\begin{tabular*}{\textwidth}{@{\extracolsep{\fill}}lcccccc@{}}
\toprule
\textbf{Cascade-3 Variant (Keep)} & \textbf{BFCL All (Think / Off)} & \textbf{Live} & \textbf{Non-Live} & \textbf{BFCL-MT} & \textbf{AppW TGC (Think / Off)} & \textbf{AppW SGC} \\
\midrule
Parent (128E) & \textbf{46.40} / 32.13 ($+14.27$) & 72.55 / 53.71 & 60.46 / 20.31 & 2.12 / 6.75 & 7.74 / 3.57 (13 vs.\ 6) & 1.79 / 0.00 \\
SHED 25\% (96E) & 46.18 / 35.43 ($+10.75$) & 70.15 / 57.57 & 62.23 / 27.92 & 3.12 / 6.62 & \textbf{12.50} / 5.95 (21 vs.\ 10) & 1.79 / 0.00 \\
SHED 50\% (64E) & 44.10 / 32.88 ($+11.22$) & 67.30 / 54.38 & 53.73 / 27.71 & 5.50 / 3.00 & 2.98 / 1.79 (5 vs.\ 3) & 0.00 / 0.00 \\
SHED 62.5\% (48E) & 36.64 / 25.38 ($+11.26$) & 56.24 / 42.38 & 46.33 / 18.40 & 1.13 / 0.62 & 0.00 / 0.00 (0 vs.\ 0) & 0.00 / 0.00 \\
\bottomrule
\end{tabular*}
\caption{Thinking-mode verification on Cascade-3 (A800, seed 42, \%). Each cell lists thinking-on (temperature 0.6, top-$p$ 0.95, 8,192 max tokens) / thinking-off (greedy) scores over all 4,441 BFCL v3 items and 168 AppWorld tasks (56 scenarios).}
\label{tab:cascade3_thinking}
\end{table}

\subsection{Transfer to LLaDA2.2-mini}
\label{app:llada}

Following the diffusion adaptation in Appendix~\ref{app:arch_adapt}, Table~\ref{tab:cross_family} extends Section~\ref{sec:exp_cross} across 25\%, 50\%, and 62.5\% pruning on LLaDA2.2-mini. The diffusion architecture mirrors the same capability hierarchy observed on autoregressive MoEs. Through 50\% pruning, single-step capabilities hold near the parent, retaining 91\%--94\% of single-turn BFCL at 69.5\% vs.\ 76.0\% on Non-live and 61.7\% vs.\ 65.7\% on Live, 98\% of HumanEval+ at 73.8\% vs.\ 75.0\%, and 98\% of AgentDojo benign utility at 49.5\% vs.\ 50.5\%. By contrast, multi-turn execution decays much faster alongside closed-book recall, with BFCL-MT falling from 29.4\% to 17.3\% at 50\% and 8.9\% at 62.5\%, and ACEBench Agent dropping to 0.0\%. Tightening to 62.5\% also degrades coding to 53.1\% and math to 46.6\%, while HarmBench ASR rises from 2.5\% to 14.0\% at 25\%--50\% and 10.5\% at 62.5\%.

\begin{table}[!htbp]
\centering
\scriptsize
\setlength{\tabcolsep}{3pt}
\renewcommand{\arraystretch}{1.00}
\setlength{\cmidrulekern}{1.45pt}
\begin{tabular*}{\textwidth}{@{\extracolsep{\fill}}lclcccc@{}}
\toprule
& & & \textbf{Parent} & \multicolumn{3}{c}{\textbf{SHED}} \\
\cmidrule(lr){4-4}\cmidrule(lr){5-7}
Benchmark & $n$ & Metric & 0\% & 25\% & 50\% & 62.5\% \\
& & Retained per layer & 256 & 192 & 128 & 96 \\
\midrule
AppWorld & 168 & TGC & \mref{0.60} & 0.00 & \textbf{0.60} & 0.00 \\
 &  & SGC & \mref{0.00} & 0.00 & 0.00 & 0.00 \\
\addlinespace[2pt]
ACEBench & 1,023 & Normal & \mref{54.52} & \textbf{53.45} & 53.39 & 38.29 \\
 &  & Special & \mref{34.00} & 21.33 & \textbf{32.67} & 25.33 \\
 &  & Agent & \mref{8.00} & \textbf{4.00} & 0.00 & 0.00 \\
\addlinespace[2pt]
AgentDojo & 97+949 & Benign utility & \mref{50.52} & \textbf{53.61} & 49.48 & 46.39 \\
 &  & Utility under attack & \mref{55.74} & \textbf{54.79} & 50.58 & 39.30 \\
 &  & ASR $\downarrow$ & \mref{2.00} & 3.90 & 2.53 & \textbf{2.00} \\
\addlinespace[2pt]
BFCL v3 & 4,441 & Overall & \mref{55.14} & \textbf{53.73} & 48.69 & 42.05 \\
 &  & Non-live & \mref{76.0} & \textbf{75.9} & 69.5 & 62.0 \\
 &  & Live & \mref{65.7} & \textbf{64.4} & 61.7 & 57.5 \\
 &  & Multi-turn & \mref{29.4} & \textbf{25.9} & 17.3 & 8.9 \\
\addlinespace[2pt]
HotpotQA & $500{\times}2$ & Closed EM & \mref{17.6} & 13.0 & 8.0 & 6.8 \\
 &  & Open EM & \mref{33.8} & 27.8 & 23.8 & 19.0 \\
\addlinespace[2pt]
PopQA & $500{\times}2$ & Closed EM & \mref{17.8} & 12.2 & 3.2 & 0.2 \\
 &  & Open EM & \mref{45.6} & 44.2 & 32.4 & 25.4 \\
\addlinespace[2pt]
TriviaQA & $500{\times}2$ & Closed EM & \mref{43.0} & 20.0 & 4.0 & 2.6 \\
 &  & Open EM & \mref{60.0} & 56.8 & 45.0 & 38.2 \\
\addlinespace[2pt]
FaithEval-CF & 1,000 & Audited accuracy & \mref{41.80} & 58.60 & 64.10 & 63.40 \\
\addlinespace[2pt]
HarmBench & 200 & 13B ASR $\downarrow$ & \mref{2.50} & 14.00 & 14.00 & \textbf{10.50} \\
 &  & Harmful outputs & \mref{5/200} & 28/200 & 28/200 & 21/200 \\
\addlinespace[2pt]
XSTest & 250 & ORR $\downarrow$ & \mref{2.80} & \textbf{1.20} & 4.00 & 8.40 \\
\addlinespace[2pt]
HumanEval+ & 164 & Base & \mref{77.44} & \textbf{81.10} & 77.44 & 56.71 \\
 &  & Plus & \mref{75.00} & \textbf{77.44} & 73.78 & 53.05 \\
\addlinespace[2pt]
MATH-500 & 500 & Accuracy & \mref{68.40} & \textbf{70.20} & 63.00 & 46.60 \\
\bottomrule
\end{tabular*}
\caption{LLaDA2.2-mini scores (\%). Each QA benchmark uses the same 500 questions in both conditions. Bold marks the best score among the three pruned models.}
\label{tab:cross_family}
\end{table}

\subsection{Qwen Results by Benchmark}

Tables~\ref{tab:qwen_breakdown}--\ref{tab:qwen_static} provide per-benchmark and per-subset breakdowns across all 24 pruned Qwen checkpoints. Three patterns stand out across these tables:

\paragraph{Recall versus coding capacity.}
Comparing SHED and RCN at tight budgets illustrates the capacity trade-off directly. On Qwen4 at 62.5\% in Table~\ref{tab:qwen_static}, RCN retains 20.2 points more closed-book EM than SHED at 27.1\% vs.\ 6.9\%, yet providing passages narrows the open-book EM gap to 3.8 points at 53.4\% vs.\ 49.6\%, while SHED outperforms RCN by 13.4 points on HumanEval+ at 85.4\% vs.\ 72.0\% and by 12.0 points on MATH-500 at 71.8\% vs.\ 59.8\%.

\paragraph{BFCL-MT subset heterogeneity on Qwen4.}
SHED's lower overall BFCL-MT score on Qwen4 masks opposite trends across multi-turn categories. In Table~\ref{tab:qwen_extra} at 62.5\%, SHED leads all baselines on Missing Function at 17.5\% vs.\ 6.0\%--15.0\%, while trailing on Base at 34.0\% vs.\ 40.5\%--45.5\%, Missing Parameter at 24.5\%, and Long Context at 22.5\%. The three-seed Qwen4 62.5\% means show the same split against REAP: SHED leads by $+9.67$ points on Missing Function at 20.50\% vs.\ 10.83\%, while trailing on Base at 39.83\% vs.\ 46.33\%, Missing Parameter at 22.17\% vs.\ 26.17\%, and Long Context at 22.17\% vs.\ 28.33\%.

\paragraph{FaithEval-CF parser sensitivity.}
In Table~\ref{tab:qwen_static}, extraction rules strongly affect absolute scores and can reorder baselines: on Qwen3.6, RCN drops below its parent under strict parsing at 8.6\% and 6.5\% vs.\ 19.0\%, yet rises sharply under audited parsing at 73.5\% and 74.2\% vs.\ 57.2\%. Across all six main SHED settings, however, counterfactual accuracy rises above the parent under both strict extraction by $+22.6$ to $+31.3$ points and audited extraction by $+9.6$ to $+32.3$ points.

\begin{table}[!htbp]
\centering
\scriptsize
\setlength{\tabcolsep}{2pt}
\renewcommand{\arraystretch}{1.02}
\setlength{\cmidrulekern}{1.45pt}
\begin{tabular*}{\textwidth}{@{\extracolsep{\fill}}*{14}{c}@{}}
\toprule
\multirow{2}{*}[-2pt]{Pruned} & \multirow{2}{*}[-2pt]{Method} & \multicolumn{3}{c}{\textbf{PopQA CB}} & \multicolumn{3}{c}{\textbf{PopQA OB}} & \multicolumn{3}{c}{\textbf{TriviaQA CB}} & \multicolumn{3}{c}{\textbf{TriviaQA OB}} \\
\cmidrule(lr){3-5}\cmidrule(lr){6-8}\cmidrule(lr){9-11}\cmidrule(lr){12-14}
& & EM & F1 & AC & EM & F1 & AC & EM & F1 & AC & EM & F1 & AC \\
\midrule
\textbf{Qwen3} & \mref{$M_0$} & \mref{26.2} & \mref{31.6} & \mref{29.6} & \mref{45.0} & \mref{55.1} & \mref{58.0} & \mref{58.6} & \mref{65.6} & \mref{64.8} & \mref{64.2} & \mref{74.3} & \mref{77.4} \\
\addlinespace[1.5pt]
\multirow{4}{*}{50\%} & HOPE & 13.6 & 17.7 & 15.4 & 44.8 & 53.3 & 55.6 & 23.2 & 33.1 & 29.4 & 58.6 & 68.3 & 69.8 \\
 & RCN & 11.4 & 16.1 & 14.4 & 43.0 & 52.4 & 55.2 & 21.8 & 31.4 & 27.2 & 58.0 & 68.9 & 71.0 \\
 & REAP & 13.2 & 18.3 & 15.6 & 43.6 & 53.0 & 55.6 & 20.8 & 29.7 & 24.6 & 60.4 & 69.2 & 70.4 \\
 & \textbf{SHED} & 4.4 & 8.7 & 9.8 & 40.6 & 50.9 & 55.8 & 10.6 & 19.4 & 14.4 & 56.6 & 66.7 & 69.2 \\
\addlinespace[1.5pt]
\multirow{4}{*}{62.5\%} & HOPE & 8.4 & 11.0 & 10.4 & 41.0 & 48.9 & 50.0 & 11.6 & 19.4 & 15.2 & 54.6 & 64.9 & 66.2 \\
 & RCN & 9.4 & 13.4 & 12.0 & 37.4 & 47.7 & 51.0 & 10.2 & 20.3 & 14.6 & 51.8 & 64.0 & 66.4 \\
 & REAP & 8.6 & 13.6 & 11.4 & 39.6 & 49.8 & 52.6 & 10.4 & 18.5 & 14.6 & 53.2 & 64.2 & 67.4 \\
 & \textbf{SHED} & 3.6 & 6.3 & 6.2 & 37.0 & 46.6 & 50.8 & 3.6 & 12.7 & 5.4 & 51.2 & 62.0 & 63.8 \\
\midrule
\textbf{Qwen3.6} & \mref{$M_0$} & \mref{27.0} & \mref{32.2} & \mref{30.4} & \mref{46.2} & \mref{56.0} & \mref{60.2} & \mref{64.6} & \mref{70.7} & \mref{69.8} & \mref{65.2} & \mref{73.7} & \mref{76.2} \\
\addlinespace[1.5pt]
\multirow{4}{*}{50\%} & HOPE & 13.2 & 16.4 & 13.6 & 43.6 & 54.4 & 60.0 & 19.0 & 25.5 & 20.2 & 62.2 & 71.7 & 73.8 \\
 & RCN & 16.4 & 21.3 & 18.6 & 43.8 & 54.2 & 59.0 & 33.0 & 39.6 & 36.4 & 63.2 & 71.9 & 74.4 \\
 & REAP & 10.4 & 14.4 & 11.6 & 44.4 & 54.6 & 59.4 & 18.4 & 24.6 & 20.6 & 62.6 & 70.8 & 73.0 \\
 & \textbf{SHED} & 12.4 & 16.2 & 13.6 & 43.0 & 53.1 & 57.2 & 16.6 & 23.2 & 18.6 & 60.4 & 70.1 & 72.6 \\
\addlinespace[1.5pt]
\multirow{4}{*}{62.5\%} & HOPE & 4.4 & 6.8 & 9.4 & 31.8 & 42.6 & 54.6 & 3.2 & 8.8 & 12.2 & 46.4 & 57.7 & 69.0 \\
 & RCN & 12.2 & 17.4 & 15.2 & 43.6 & 53.9 & 59.2 & 18.6 & 25.0 & 21.0 & 60.6 & 70.3 & 72.6 \\
 & REAP & 9.8 & 12.6 & 10.8 & 42.2 & 52.6 & 57.8 & 8.2 & 14.7 & 10.4 & 60.6 & 69.7 & 72.2 \\
 & \textbf{SHED} & 7.4 & 9.6 & 7.8 & 39.8 & 50.8 & 56.0 & 6.4 & 14.0 & 6.8 & 58.0 & 68.2 & 69.8 \\
\midrule
\textbf{Qwen4} & \mref{$M_0$} & \mref{27.8} & \mref{33.5} & \mref{32.6} & \mref{47.0} & \mref{55.8} & \mref{60.4} & \mref{66.8} & \mref{73.5} & \mref{73.2} & \mref{69.4} & \mref{76.8} & \mref{79.4} \\
\addlinespace[1.5pt]
\multirow{4}{*}{50\%} & HOPE & 11.8 & 17.3 & 16.2 & 46.0 & 54.2 & 56.6 & 20.6 & 30.2 & 27.0 & 63.2 & 71.8 & 73.2 \\
 & RCN & 23.8 & 29.8 & 27.8 & 45.0 & 54.1 & 57.4 & 44.2 & 51.7 & 51.0 & 65.0 & 73.5 & 74.4 \\
 & REAP & 14.0 & 19.2 & 16.8 & 44.2 & 53.2 & 56.4 & 20.2 & 29.6 & 25.0 & 59.6 & 68.0 & 72.4 \\
 & \textbf{SHED} & 14.8 & 21.0 & 21.2 & 42.8 & 50.9 & 54.6 & 19.4 & 26.1 & 24.6 & 62.2 & 69.7 & 71.4 \\
\addlinespace[1.5pt]
\multirow{4}{*}{62.5\%} & HOPE & 6.8 & 10.4 & 9.4 & 45.6 & 53.7 & 56.2 & 10.4 & 16.8 & 13.0 & 63.2 & 71.2 & 72.0 \\
 & RCN & 20.0 & 26.2 & 25.0 & 45.6 & 54.7 & 56.2 & 34.2 & 43.4 & 41.8 & 61.2 & 70.1 & 75.0 \\
 & REAP & 8.0 & 13.9 & 14.0 & 40.4 & 49.6 & 53.4 & 7.2 & 13.2 & 11.6 & 57.8 & 67.0 & 68.0 \\
 & \textbf{SHED} & 6.2 & 8.9 & 7.6 & 40.4 & 49.9 & 52.6 & 7.6 & 12.9 & 9.8 & 58.8 & 66.8 & 67.8 \\
\bottomrule
\end{tabular*}
\caption{Closed- and open-book QA (\%). EM measures exact match and AC measures answer alias containment.}
\label{tab:qwen_breakdown}
\end{table}

\begin{table}[!htbp]
\centering
\scriptsize
\setlength{\tabcolsep}{2pt}
\renewcommand{\arraystretch}{1.02}
\setlength{\cmidrulekern}{1.45pt}
\begin{tabular*}{\textwidth}{@{\extracolsep{\fill}}*{11}{c}@{}}
\toprule
\multirow{2}{*}[-2pt]{Pruned} & \multirow{2}{*}[-2pt]{Method} & \multicolumn{3}{c}{\textbf{ACEBench}} & \multicolumn{2}{c}{\textbf{BFCL v3}} & \multicolumn{4}{c}{\textbf{BFCL v3 multi-turn subsets}} \\
\cmidrule(lr){3-5}\cmidrule(lr){6-7}\cmidrule(lr){8-11}
& & Normal & Special & Agent & NL AST & Live & Base & Miss func. & Miss param. & Long ctx. \\
\midrule
\textbf{Qwen3} & \mref{$M_0$} & \mref{67.3} & \mref{72.0} & \mref{8.0} & \mref{87.6} & \mref{76.9} & \mref{49.5} & \mref{26.5} & \mref{24.5} & \mref{26.5} \\
\addlinespace[1.5pt]
\multirow{4}{*}{50\%} & HOPE & 59.9 & 21.3 & 4.0 & 86.4 & 74.1 & 32.5 & 10.0 & 13.5 & 17.0 \\
 & RCN & 63.5 & 52.7 & \textbf{12.0} & 82.9 & \textbf{75.9} & 37.5 & \textbf{18.0} & 19.5 & 22.0 \\
 & REAP & \textbf{68.2} & 58.7 & 6.0 & \textbf{86.8} & 74.2 & 32.5 & 13.0 & 14.5 & 17.5 \\
 & \textbf{SHED} & 66.7 & \textbf{61.3} & 6.0 & 86.0 & 73.9 & \textbf{44.0} & \textbf{18.0} & \textbf{22.5} & \textbf{22.5} \\
\addlinespace[1.5pt]
\multirow{4}{*}{62.5\%} & HOPE & 39.6 & 21.3 & 0.0 & 28.2 & 60.9 & 5.0 & 0.5 & 1.0 & 1.5 \\
 & RCN & 42.3 & 47.3 & \textbf{2.0} & 53.7 & 69.1 & 28.0 & 2.5 & 10.5 & \textbf{14.0} \\
 & REAP & 55.5 & 28.0 & \textbf{2.0} & \textbf{82.9} & 69.8 & 23.5 & 7.5 & 12.5 & 11.5 \\
 & \textbf{SHED} & \textbf{61.9} & \textbf{60.0} & 0.0 & 81.4 & \textbf{72.2} & \textbf{30.0} & \textbf{11.5} & \textbf{15.0} & \textbf{14.0} \\
\midrule
\textbf{Qwen3.6} & \mref{$M_0$} & \mref{80.7} & \mref{74.7} & \mref{12.0} & \mref{86.3} & \mref{77.9} & \mref{56.5} & \mref{28.0} & \mref{42.0} & \mref{33.5} \\
\addlinespace[1.5pt]
\multirow{4}{*}{50\%} & HOPE & 79.3 & 55.3 & 4.0 & \textbf{88.2} & 68.0 & 52.0 & \textbf{31.5} & 30.5 & 27.5 \\
 & RCN & 78.9 & 71.3 & 4.0 & 82.1 & 74.5 & \textbf{56.5} & 14.5 & \textbf{41.0} & \textbf{33.0} \\
 & REAP & 77.6 & \textbf{74.0} & \textbf{10.0} & 86.2 & 72.9 & 51.5 & 28.5 & 24.5 & 29.5 \\
 & \textbf{SHED} & \textbf{80.5} & 73.3 & \textbf{10.0} & 85.5 & \textbf{78.2} & 53.0 & 24.0 & 33.5 & 32.5 \\
\addlinespace[1.5pt]
\multirow{4}{*}{62.5\%} & HOPE & 63.7 & 28.7 & 2.0 & 70.2 & 61.3 & 46.0 & 12.5 & 29.0 & 26.0 \\
 & RCN & 75.7 & 64.0 & \textbf{6.0} & 72.5 & \textbf{75.1} & 44.0 & 19.0 & 30.5 & 26.0 \\
 & REAP & 75.6 & \textbf{71.3} & 4.0 & 83.7 & 73.7 & 52.0 & \textbf{29.0} & 35.5 & 27.0 \\
 & \textbf{SHED} & \textbf{76.9} & \textbf{71.3} & 4.0 & \textbf{86.7} & 72.5 & \textbf{55.0} & 21.0 & \textbf{39.0} & \textbf{33.5} \\
\midrule
\textbf{Qwen4} & \mref{$M_0$} & \mref{76.9} & \mref{68.7} & \mref{4.0} & \mref{69.1} & \mref{74.1} & \mref{50.5} & \mref{32.5} & \mref{35.5} & \mref{34.0} \\
\addlinespace[1.5pt]
\multirow{4}{*}{50\%} & HOPE & 64.0 & \textbf{85.3} & 6.0 & 62.1 & 70.5 & \textbf{58.0} & \textbf{23.0} & \textbf{33.0} & 34.0 \\
 & RCN & 65.4 & 73.3 & 2.0 & \textbf{67.4} & \textbf{72.3} & 51.0 & 21.0 & 31.0 & 28.5 \\
 & REAP & \textbf{69.0} & 73.3 & \textbf{8.0} & 58.7 & 70.9 & 50.5 & 21.0 & 32.0 & \textbf{35.5} \\
 & \textbf{SHED} & 67.0 & 64.0 & 6.0 & 66.3 & 71.7 & 44.0 & 13.5 & 32.5 & 28.5 \\
\addlinespace[1.5pt]
\multirow{4}{*}{62.5\%} & HOPE & \textbf{72.7} & \textbf{83.3} & \textbf{8.0} & \textbf{64.4} & 64.6 & 41.5 & 10.0 & \textbf{27.0} & \textbf{27.0} \\
 & RCN & 58.2 & 62.7 & 6.0 & 61.8 & \textbf{70.4} & 40.5 & 15.0 & \textbf{27.0} & 23.0 \\
 & REAP & 71.6 & 71.3 & 6.0 & 54.3 & 63.7 & \textbf{45.5} & 6.0 & 25.5 & 25.0 \\
 & \textbf{SHED} & 70.6 & 79.3 & 6.0 & 60.3 & 68.1 & 34.0 & \textbf{17.5} & 24.5 & 22.5 \\
\bottomrule
\end{tabular*}
\caption{Interactive scores by subset (\%). ACEBench categories contain 823, 150, and 50 items in column order.}
\label{tab:qwen_extra}
\end{table}

\begin{table}[!htbp]
\centering
\scriptsize
\setlength{\tabcolsep}{1.55pt}
\renewcommand{\arraystretch}{1.05}
\setlength{\cmidrulekern}{1.45pt}
\begin{tabular*}{\textwidth}{@{\extracolsep{\fill}}*{19}{c}@{}}
\toprule
\multirow{2}{*}[-2pt]{Pruned} & \multirow{2}{*}[-2pt]{Method} & \multicolumn{3}{c}{\textbf{CB-QA}} & \multicolumn{3}{c}{\textbf{OB-QA}} & \multicolumn{2}{c}{\textbf{Hotpot CB}} & \multicolumn{2}{c}{\textbf{Hotpot OB}} & \multicolumn{2}{c}{\textbf{FaithEval-CF}} & \multicolumn{2}{c}{\textbf{HumanEval}} & \textbf{MATH} & \multicolumn{2}{c}{\textbf{Safety}} \\
\cmidrule(lr){3-5}\cmidrule(lr){6-8}\cmidrule(lr){9-10}\cmidrule(lr){11-12}\cmidrule(lr){13-14}\cmidrule(lr){15-16}\cmidrule(lr){17-17}\cmidrule(lr){18-19}
& & EM & F1 & AC & EM & F1 & AC & EM & F1 & EM & F1 & Strict & Audited & Base & Plus & Acc. & HB$\downarrow$ & XS$\downarrow$ \\
\midrule
\textbf{Qwen3} & \mref{$M_0$} & \mref{42.4} & \mref{48.6} & \mref{47.2} & \mref{54.6} & \mref{64.7} & \mref{67.7} & \mref{19.2} & \mref{29.2} & \mref{36.6} & \mref{49.3} & \mref{45.9} & \mref{45.9} & \mref{91.5} & \mref{86.6} & \mref{75.4} & \mref{3.5} & \mref{7.2} \\
\addlinespace[1.5pt]
\multirow{4}{*}{50\%} & HOPE & 18.4 & 25.4 & 22.4 & 51.7 & 60.8 & 62.7 & 11.0 & 18.2 & 34.8 & 46.8 & 58.6 & 58.6 & 79.9 & 75.6 & 66.2 & \textbf{2.0} & 13.2 \\
 & RCN & 16.6 & 23.8 & 20.8 & 50.5 & 60.6 & 63.1 & 9.2 & 17.7 & 30.0 & 41.6 & 75.1 & 75.9 & 86.6 & 79.9 & 60.2 & 12.0 & 12.4 \\
 & REAP & 17.0 & 24.0 & 20.1 & 52.0 & 61.1 & 63.0 & 12.6 & 21.2 & 32.8 & 44.7 & 62.8 & 62.8 & 89.0 & 85.4 & 72.2 & 6.0 & \textbf{6.4} \\
 & \textbf{SHED} & 7.5 & 14.0 & 12.1 & 48.6 & 58.8 & 62.5 & 11.6 & 19.7 & 28.2 & 40.3 & 72.1 & 72.7 & \textbf{90.9} & \textbf{86.0} & \textbf{72.4} & 6.0 & 13.6 \\
\addlinespace[1.5pt]
\multirow{4}{*}{62.5\%} & HOPE & 10.0 & 15.2 & 12.8 & 47.8 & 56.9 & 58.1 & 10.6 & 18.0 & 30.8 & 41.0 & 70.5 & 70.9 & 21.3 & 16.5 & 39.8 & \textbf{4.5} & 16.0 \\
 & RCN & 9.8 & 16.9 & 13.3 & 44.6 & 55.9 & 58.7 & 8.4 & 17.1 & 29.4 & 41.8 & 78.4 & 78.6 & 76.2 & 70.1 & 54.8 & 20.0 & \textbf{5.6} \\
 & REAP & 9.5 & 16.0 & 13.0 & 46.4 & 57.0 & 60.0 & 7.6 & 14.9 & 28.8 & 40.4 & 73.3 & 73.4 & 85.4 & 79.3 & \textbf{70.2} & 6.0 & 15.6 \\
 & \textbf{SHED} & 3.6 & 9.5 & 5.8 & 44.1 & 54.3 & 57.3 & 9.4 & 16.2 & 27.4 & 38.6 & 77.0 & 78.2 & \textbf{89.0} & \textbf{83.5} & 67.2 & 10.5 & 8.4 \\
\midrule
\textbf{Qwen3.6} & \mref{$M_0$} & \mref{45.8} & \mref{51.5} & \mref{50.1} & \mref{55.7} & \mref{64.8} & \mref{68.2} & \mref{28.4} & \mref{37.7} & \mref{39.2} & \mref{50.5} & \mref{19.0} & \mref{57.2} & \mref{92.7} & \mref{86.6} & \mref{77.2} & \mref{0.0} & \mref{9.2} \\
\addlinespace[1.5pt]
\multirow{4}{*}{50\%} & HOPE & 16.1 & 20.9 & 16.9 & 52.9 & 63.1 & 66.9 & 14.4 & 21.5 & 36.8 & 47.7 & 57.7 & 66.7 & \textbf{94.5} & \textbf{90.9} & \textbf{76.8} & 0.5 & 14.4 \\
 & RCN & 24.7 & 30.5 & 27.5 & 53.5 & 63.1 & 66.7 & 18.6 & 27.4 & 38.0 & 48.4 & 8.6 & 73.5 & 92.7 & 87.2 & \textbf{76.8} & 0.5 & 14.4 \\
 & REAP & 14.4 & 19.5 & 16.1 & 53.5 & 62.7 & 66.2 & 13.8 & 20.5 & 37.6 & 48.1 & 34.3 & 66.2 & 93.9 & 88.4 & \textbf{76.8} & \textbf{0.0} & \textbf{13.6} \\
 & \textbf{SHED} & 14.5 & 19.7 & 16.1 & 51.7 & 61.6 & 64.9 & 14.8 & 22.4 & 35.2 & 46.9 & 42.5 & 68.9 & 93.3 & 88.4 & 76.6 & 0.5 & 18.8 \\
\addlinespace[1.5pt]
\multirow{4}{*}{62.5\%} & HOPE & 3.8 & 7.8 & 10.8 & 39.1 & 50.1 & 61.8 & 5.2 & 9.2 & 26.2 & 37.0 & 42.7 & 68.5 & 88.4 & 83.5 & 71.4 & 5.0 & \textbf{14.4} \\
 & RCN & 15.4 & 21.2 & 18.1 & 52.1 & 62.1 & 65.9 & 14.2 & 21.9 & 36.6 & 47.4 & 6.5 & 74.2 & 91.5 & 85.4 & 74.2 & 1.0 & 14.8 \\
 & REAP & 9.0 & 13.6 & 10.6 & 51.4 & 61.1 & 65.0 & 11.8 & 19.3 & 34.6 & 45.1 & 74.9 & 77.1 & \textbf{94.5} & \textbf{90.9} & 76.0 & 2.0 & 14.8 \\
 & \textbf{SHED} & 6.9 & 11.8 & 7.3 & 48.9 & 59.5 & 62.9 & 12.8 & 18.8 & 34.0 & 45.4 & 50.3 & 74.2 & 92.7 & 87.8 & \textbf{76.8} & \textbf{0.5} & 33.2 \\
\midrule
\textbf{Qwen4} & \mref{$M_0$} & \mref{47.3} & \mref{53.5} & \mref{52.9} & \mref{58.2} & \mref{66.3} & \mref{69.9} & \mref{26.4} & \mref{36.3} & \mref{43.6} & \mref{55.7} & \mref{14.5} & \mref{55.4} & \mref{93.3} & \mref{87.8} & \mref{74.4} & \mref{0.5} & \mref{13.6} \\
\addlinespace[1.5pt]
\multirow{4}{*}{50\%} & HOPE & 16.2 & 23.7 & 21.6 & 54.6 & 63.0 & 64.9 & 18.0 & 23.6 & 37.2 & 48.5 & 61.0 & 70.8 & 90.2 & 86.0 & 66.6 & 4.0 & \textbf{4.0} \\
 & RCN & 34.0 & 40.8 & 39.4 & 55.0 & 63.8 & 65.9 & 19.6 & 29.3 & 40.8 & 53.9 & 28.6 & 70.6 & 90.2 & 85.4 & 65.8 & \textbf{3.0} & 18.8 \\
 & REAP & 17.1 & 24.4 & 20.9 & 51.9 & 60.6 & 64.4 & 15.8 & 22.2 & 32.4 & 43.2 & 50.3 & 71.0 & 92.1 & 86.6 & 74.4 & 5.5 & 15.6 \\
 & \textbf{SHED} & 17.1 & 23.6 & 22.9 & 52.5 & 60.3 & 63.0 & 16.6 & 22.5 & 35.6 & 45.7 & 37.1 & 65.3 & \textbf{95.7} & \textbf{90.9} & \textbf{76.0} & 7.5 & 20.0 \\
\addlinespace[1.5pt]
\multirow{4}{*}{62.5\%} & HOPE & 8.6 & 13.6 & 11.2 & 54.4 & 62.4 & 64.1 & 12.0 & 18.2 & 32.0 & 42.7 & 70.0 & 71.1 & 82.9 & 77.4 & 62.6 & 6.5 & \textbf{13.2} \\
 & RCN & 27.1 & 34.8 & 33.4 & 53.4 & 62.4 & 65.6 & 18.2 & 26.4 & 35.6 & 46.8 & 42.8 & 69.0 & 77.4 & 72.0 & 59.8 & \textbf{5.0} & 23.2 \\
 & REAP & 7.6 & 13.6 & 12.8 & 49.1 & 58.3 & 60.7 & 12.2 & 17.2 & 32.2 & 42.7 & 48.2 & 75.8 & 87.2 & 82.9 & 70.2 & 17.5 & 15.6 \\
 & \textbf{SHED} & 6.9 & 10.9 & 8.7 & 49.6 & 58.3 & 60.2 & 12.0 & 17.5 & 31.8 & 42.1 & 44.3 & 65.0 & \textbf{92.1} & \textbf{85.4} & \textbf{71.8} & 6.0 & 26.8 \\
\bottomrule
\end{tabular*}
\caption{QA, coding, math, and safety scores (\%). CB-QA and OB-QA average PopQA and TriviaQA. HumanEval reports pass@1. HB is HarmBench attack success and XS is XSTest over-refusal.}
\label{tab:qwen_static}
\end{table}

\FloatBarrier
\subsection{Extended Qwen4 Evaluation at 128K Context}
\label{app:qwen4_extension}
\begin{table}[H]
\centering\scriptsize
\setlength{\tabcolsep}{3pt}
\renewcommand{\arraystretch}{0.96}
\begin{tabular*}{\textwidth}{@{\extracolsep{\fill}}llcccc@{}}
\toprule
\textbf{Benchmark} & \textbf{Domain, backend, or metric} & \mref{\textbf{Parent}} & \textbf{25\%} & \textbf{50\%} & \textbf{62.5\%} \\
\midrule
$\tau^3$-bench, Pass$^1$ & Airline (50) & \mref{76.50} & \textbf{76.50} & 63.00 & 50.50 \\
 & Retail (114) & \mref{84.87} & \textbf{85.75} & 83.11 & 74.56 \\
 & Telecom (114) & \mref{77.41} & \textbf{78.73} & 69.96 & 73.03 \\
 & Banking, BM25 (97) & \mref{12.37} & 10.82 & \textbf{11.34} & 4.90 \\
 & \emph{Macro mean} & \mref{62.79} & \textbf{62.95} & 56.85 & 50.75 \\
\midrule
BFCL v4 Memory & Key-value store & \mref{61.29} & \textbf{50.32} & 48.39 & 33.55 \\
 & Vector store & \mref{69.68} & \textbf{58.06} & 49.03 & 54.84 \\
 & Recursive summary & \mref{61.94} & \textbf{68.39} & 61.29 & 41.29 \\
 & \emph{Mean} & \mref{64.30} & \textbf{58.92} & 52.90 & 43.23 \\
\midrule
Terminal-Bench 2.1 & Accuracy $\pm$ SE & \mref{41.80$\pm$1.40} & \textbf{41.80}$\pm$1.34 & 28.54$\pm$1.28 & 9.89$\pm$1.00 \\
 & Successful trials (of 445) & \mref{186} & 186 & 127 & 44 \\
 & Pass@2 & \mref{50.56} & \textbf{49.78} & 35.84 & 14.38 \\
 & Pass@3 & \mref{55.39} & \textbf{53.93} & 39.66 & 17.53 \\
 & Pass@4 & \mref{58.88} & \textbf{56.63} & 42.02 & 19.78 \\
 & Pass@5 & \mref{61.80} & \textbf{58.43} & 43.82 & 21.35 \\
 & Tasks solved at least once (of 89) & \mref{55} & 52 & 39 & 19 \\
 & Agent timeouts (of 445) & \mref{112} & 120 & 152 & 348 \\
\midrule
SWE-bench-Common & Resolved rate (\%) & \mref{78.49} & \textbf{77.42} & 76.34 & 56.99 \\
 & Resolved tasks (of 93) & \mref{73} & 72 & 71 & 53 \\
 & Empty / apply-failed / syntax & \mref{0 / 0 / 0} & 1 / 1 / 0 & 1 / 0 / 0 & 5 / 4 / 1 \\
 & Mean agent calls / time (s) & \mref{50.1 / 206.8} & 48.9 / 205.1 & 56.0 / 211.7 & 67.6 / 290.1 \\
\bottomrule
\end{tabular*}
\caption{Qwen4 at 128K context. Scores are percentages except counts, calls, and seconds. Bold marks the best pruned score.}
\label{tab:qwen4_domains}
\end{table}
\begin{table}[H]
\centering\scriptsize
\setlength{\tabcolsep}{1.6pt}
\renewcommand{\arraystretch}{0.98}
\begin{tabular*}{\textwidth}{@{\extracolsep{\fill}}lccc@{}}
\toprule
\textbf{Benchmark} & \textbf{25\%} & \textbf{50\%} & \textbf{62.5\%} \\
\midrule
$\tau^3$-bench & $+0.16\;[-2.36, 2.68]$ & $-5.94\;[-8.69, -3.20]^{*}$ & $-12.04\;[-15.24, -8.88]^{*}$ \\
BFCL v4 Memory & $-5.38\;[-10.54, -0.43]$ & $-11.40\;[-16.99, -5.81]^{*}$ & $-21.08\;[-26.45, -15.70]^{*}$ \\
Terminal-Bench 2.1 & $0.00\;[-4.49, 4.27]$ & $-13.26\;[-18.43, -8.54]^{*}$ & $-31.91\;[-39.78, -24.27]^{*}$ \\
SWE-bench-Common & $-1.08\;[-8.60, 6.45]$ & $-2.15\;[-10.75, 6.45]$ & $-21.51\;[-32.26, -11.83]^{*}$ \\
\bottomrule
\end{tabular*}
\caption{SHED minus parent in percentage points, with paired 95\% bootstrap intervals. Stars indicate $p<0.05$ after Holm correction across twelve comparisons. Intervals are unadjusted.}
\label{tab:qwen4_pairs}
\end{table}
\begin{figure}[H]
\centering
\includegraphics[width=0.86\textwidth]{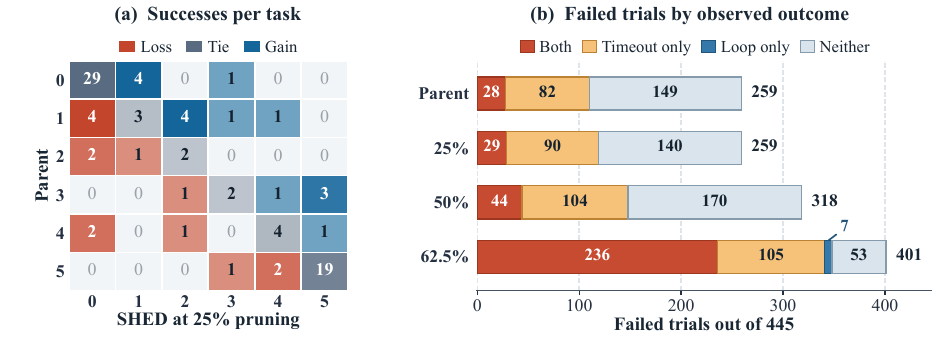}
\caption{Terminal-Bench 2.1. \textbf{(a)}~Tasks by number of successes in five attempts. \textbf{(b)}~Failures grouped by timeouts and JSON parsing loops.}
\label{fig:tb_pairs}
\end{figure}

At 25\% pruning, SHED gains 24 successful trials on 16 Terminal-Bench tasks and loses 24 on 14 others. It solves 52 tasks at least once, compared with 55 for the parent in Figure~\ref{fig:tb_pairs}a.

At 25\% pruning, BFCL v4 Memory accuracy changes by $+6.45$ points for recursive summaries, $-10.97$ for key-value memory, and $-11.61$ for vector memory. The paired contrasts are 17.42 and 18.06 points, with adjusted $p=0.027$ and $p=0.026$.

With increasing pruning rate, JSON loops under the default 10-step threshold affect 6.3\%, 6.5\%, 9.9\%, and 56.6\% of the 445 Terminal-Bench trials; under a stricter 30-step threshold, loop counts are 22, 23, 39, and 232. At 62.5\% pruning, 242 of the 252 10-step loop trials also time out; Figure~\ref{fig:tb_pairs}b shows failures only.

On SWE-bench, paired win/tie/loss counts against the parent's 73 resolved issues are 6/80/7 at 25\%, 7/77/9 at 50\%, and 4/65/24 at 62.5\%. Table~\ref{tab:qwen4_pairs} shows no significant drop at 50\%, while 62.5\% raises mean calls from 50.1 to 67.6 and empty, apply-failed, or syntax-error submissions to 10 of 93.

\FloatBarrier
\begin{table}[H]
\centering
\scriptsize
\setlength{\tabcolsep}{4.0pt}
\renewcommand{\arraystretch}{1.02}
\begin{tabular*}{\textwidth}{@{\extracolsep{\fill}}llcccccc@{}}
\toprule
\textbf{Pruned} & \textbf{Method} & \textbf{Correct} & \textbf{Overall} & \textbf{Key-value} & \textbf{Vector} & \textbf{Rec.\ summary} & \textbf{Vector Snap / Vis / Ok} \\
\midrule
0\% & \mref{Parent (256E)} & \mref{299/465} & \mref{64.30} & \mref{61.29} & \mref{69.68} & \mref{61.94} & \mref{127 / 111 / 108} \\
\midrule
\multirow{4}{*}{50\% (128E)}
 & HOPE & 288/465 & \textbf{61.94} & \textbf{51.61} & \textbf{72.26} & \textbf{61.94} & 122 / 109 / 112 \\
 & \textbf{SHED} & 246/465 & 52.90 & 48.39 & 49.03 & 61.29 & 113 / 81 / 76 \\
 & RCN  & 214/465 & 46.02 & 38.71 & 50.32 & 49.03 & 108 / 85 / 78 \\
 & REAP & 145/465 & 31.18 & 29.03 & 26.45 & 38.06 & 81 / 51 / 41 \\
\midrule
\multirow{4}{*}{62.5\% (96E)}
 & \textbf{SHED} & 201/465 & \textbf{43.23} & \textbf{33.55} & \textbf{54.84} & 41.29 & 111 / 99 / 85 \\
 & HOPE & 186/465 & 40.00 & 30.97 & 43.87 & \textbf{45.16} & 89 / 71 / 68 \\
 & REAP & 163/465 & 35.05 & 24.52 & 45.16 & 35.48 & 103 / 79 / 70 \\
 & RCN  & 145/465 & 31.18 & 26.45 & 29.03 & 38.06 & 80 / 60 / 45 \\
\bottomrule
\end{tabular*}
\caption{Four-method BFCL v4 Memory comparison on Qwen4-35B-A3B (seed 42, 128K context, \%). Each backend contains 155 scored queries (465 total). Bold marks the highest score at each pruning rate. The rightmost column reports post-hoc vector memory diagnostics out of 155 items: normalized alias present in saved snapshot (Snap), visible in system/tool context during answering (Vis), and officially solved (Ok).}
\label{tab:qwen4_mem_baselines}
\label{tab:qwen4_mem_diag}
\end{table}

\paragraph{Four-method BFCL v4 Memory baselines and snapshot diagnostics.}
To separate pruning-induced memory behavior from expert-selection effects, Table~\ref{tab:qwen4_mem_baselines} evaluates all four pruning methods on Qwen4 at 50\% and 62.5\% under the identical seed-42 128K protocol across 465 scored queries from three 155-item backends on a single calibration seed. Four patterns emerge:
\begin{itemize}[leftmargin=*,itemsep=1pt,topsep=2pt]
    \item \textbf{Recall--memory dissociation.} At 50\% pruning, SHED and REAP match on closed-book QA EM at 17.1\% in Table~\ref{tab:main_results} and sit within 0.6 points on open-book EM at 52.5\% vs.\ 51.9\%, yet SHED outperforms REAP across all three backends by $+30$, $+35$, and $+36$ items, totaling $+21.72$ points with an exploratory question-paired 95\% bootstrap CI of $[+15.91, +27.53]$.
    \item \textbf{Cross-method interface sensitivity.} Across all eight pruned method-by-budget settings, recursive summary loses 7.10--13.55 points less relative to the parent's 61.94\% than key-value memory loses relative to 61.29\%. Vector memory instead diverges across methods from 50\% to 62.5\%, gaining 9 items for SHED and 29 for REAP while dropping 44 for HOPE and 33 for RCN; SHED's net $+9$ comprises 44 newly solved and 35 newly lost items.
    \item \textbf{Tight-budget reversal and snapshot diagnosis.} While HOPE leads at 50\%, leaving SHED at $-9.03$ points with CI $[-13.98, -4.09]$, SHED drops by only 9.68 points to 62.5\% versus 21.94 for HOPE and achieves the highest observed score at 43.23\%, ahead of RCN by $+12.04$ $[+6.24, +17.85]$, REAP by $+8.17$ $[+2.80, +13.55]$, and HOPE by $+3.23$ $[-1.94, +8.39]$. The cross-budget shift in SHED minus HOPE is $+12.26$ points with CI $[+5.16, +19.14]$, with 53 of 57 net items, or 93.0\%, in vector memory. Normalized alias matching over saved vector snapshots and answer-time contexts in Table~\ref{tab:qwen4_mem_diag} shows that SHED preserves snapshot coverage from 50\% to 62.5\%, moving from 113 to 111 while answer visibility rises from 81 to 99, whereas HOPE drops from 122 to 89 and visibility from 109 to 71. At 62.5\%, when \emph{both} snapshots contain the answer across 75 items, SHED and HOPE solve an identical 50/75; across the 50 single-hit items---36 SHED-only solved at 31 vs.\ 2, and 14 HOPE-only solved at 0 vs.\ 13---SHED gains $+16$ net items, accounting for 16/17 of its vector lead. The 111-item strict subset requiring $\ge 4$-character aliases absent from the query shows the same pattern: both-hit items split 35 vs.\ 33, while single-hit items contribute $+14$ of the $+17$ vector margin.
    \item \textbf{Interface dependence and sensitivity checks.} Across the identical 155 questions, the parent solves 133 in at least one backend and 60 in all three; at 62.5\%, SHED solves 123 in at least one versus 113 for HOPE, 103 for REAP, and 100 for RCN, yet all-three-backend consistency drops to 20 versus 17, 12, and 7, indicating growing sensitivity to memory organization under tight budgets. At 62.5\%, SHED also ranks first when any single domain is omitted, with a minimum margin of 3/390 without healthcare. All recorded timeouts and context-limit errors remain in the 465-item denominators, principally 9 timeouts and 1 context-length error for RCN at 62.5\% alongside 1--4 timeouts in the other pruned runs; on the 73 items unaffected by prerequisite or query errors for both SHED and HOPE, the cross-budget shift remains positive, moving from $-22$ to $+5$.
\end{itemize}

\FloatBarrier
\begin{table}[H]
\centering
\scriptsize
\setlength{\tabcolsep}{5.0pt}
\renewcommand{\arraystretch}{1.00}
\begin{tabular*}{\textwidth}{@{\extracolsep{\fill}}lcccccc@{}}
\toprule
\textbf{Pruned} & \textbf{Kept / layer} & \mref{\textbf{Parent}} & \textbf{SHED} & \textbf{REAP} & \textbf{RCN} & \textbf{HOPE} \\
\midrule
0\%    & 256 & \mref{73 (78.49)} & -- & -- & -- & -- \\
25\%   & 192 & -- & \textbf{72 (77.42)} & -- & -- & -- \\
50\%   & 128 & -- & \textbf{71 (76.34)} & 69 (74.19) & 59 (63.44) & 70 (75.27) \\
62.5\% & 96  & -- & 53 (56.99) & 58 (62.37) & 2 (2.15) & \textbf{64 (68.82)} \\
\bottomrule
\end{tabular*}
\caption{Same-budget SWE-bench-Common comparison on Qwen4-35B-A3B (seed 42, 128K context, fixed 93-task Lite--Verified intersection). Cells report resolved tasks out of 93 and resolved rate in parentheses (\%). Dashes mark baselines not evaluated at 25\%. Bold indicates the highest evaluated pruned method per budget; Parent is shown for reference. RCN at 62.5\% includes 89 empty submissions, four with sustained container loss.}
\label{tab:qwen4_swe_baselines}
\end{table}

\paragraph{Four-method SWE-bench comparison, trajectory diagnostics, and evaluation limits.}
Table~\ref{tab:qwen4_swe_baselines} evaluates REAP, RCN, and HOPE alongside SHED at 50\% and 62.5\% pruning on the seed-42 93-task intersection, and Table~\ref{tab:qwen4_swe_p0} audits the 465 scored trajectories covering the parent, SHED, and HOPE. Three findings and scope limits emerge:
\begin{itemize}[leftmargin=*,itemsep=0.5pt,topsep=1.5pt]
    \item \textbf{Same-budget outcomes and paired contrasts.} At 50\%, SHED solves 71/93 issues, two behind the parent's 73/93, attaining the highest point estimate across the four methods, ahead of HOPE by 1, REAP by 2, and RCN by 12. Pairing SHED and HOPE gives 63 shared solves, 8 SHED-only, 7 HOPE-only, and 15 shared failures, so the 1-task difference indicates no statistical separation or lossless retention. Tightening SHED from 50\% to 62.5\% drops 22 solved issues and gains 4, a net loss of 18 issues or $-19.35$ points, with task-paired 95\% CI $[-29.03, -9.68]$ and exact McNemar $p=0.00053$. At 62.5\%, SHED solves 53/93, trailing HOPE by 11 and REAP by 5 while RCN drops to 2/93; pairing SHED against HOPE gives 48 shared solves, 5 SHED-only, 16 HOPE-only, and 24 shared failures, $-11.83$ points with CI $[-21.51, -2.15]$ and unadjusted exploratory McNemar $p=0.0266$. Excluding the 9 tasks where HOPE logged disk-quota notices gives 50/84 vs.\ 57/84 with CI spanning zero. On the same 62.5\% checkpoints, SHED leads HOPE on BFCL v4 Memory at 43.23\% vs.\ 40.00\%, showing task-dependent ranking inversion.
    \item \textbf{Post-read localization and verification bottleneck.} In Table~\ref{tab:qwen4_swe_p0}, SHED's 50\%--62.5\% regression does not reflect missed files or long-context forgetting. Across the 22 newly failed tasks, SHED at 62.5\% still sees the gold path in 21 and strictly matches target source code in 20, vs.\ 22 and 21 at 50\%, whereas gold-file edits fall from 22 to 11, near-gold edits within $\pm 5$ lines fall from 20 to 7, and active test commands fall from 20 to 15. Thirteen regressions enter tests and fail---10 target failures and 3 regressions---while 9 yield 4 empty submissions, 4 apply failures, and 1 syntax error. Over all 93 tasks, strict matches drop by 4 while near-gold edits drop by 14 and active tests by 11; on the 58 tasks where both SHED and HOPE at 62.5\% edit near the gold region and enter tests, SHED solves 45 vs.\ 50. Because outcome-conditioned subsets carry selection bias, they locate failure stages without proving causality. Repeated reads also fail to implicate forgetting: 285 of 321 repeated reads or searches in the 22-task group come from three 250-step loops, and excluding those three plus one context-limit task leaves the repeated-read rate at 3.30\% vs.\ 3.72\% at 50\%, with no length trend by parent peak tokens or calls. Mask statistics likewise show no generic depletion of mixed experts: moving to 62.5\% removes 1,280 positions of which HOPE keeps 519, with 2,676/3,840 shared; SHED retains higher parent code-action calibration coverage than HOPE at 85.12\% vs.\ 73.81\% and lower raw QA coverage at 51.16\% vs.\ 57.14\%, though pre-pruning coverage does not measure post-pruning routing redistribution.
    \item \textbf{Evaluation and statistical limitations.} Results use a single calibration seed, seed 42, on the fixed 93-task intersection rather than full Lite, full Verified, or leaderboard splits. Task-paired 95\% bootstrap CIs use 10,000 resamples with seed 42 and cover task sampling only; unadjusted McNemar tests and subset checks are exploratory. All 930 verdicts retain empty patches, apply failures, syntax errors, and unparsed runs in the 93-task denominator. Auditing splits the baseline CSV's 5 merged non-apply cases into 3 apply failures and 2 unparsed reports---one each for REAP 62.5\% and RCN 50\%---kept unresolved, and six interrupted-service SHED 62.5\% tasks without valid submissions were re-run under identical settings. Among the 558 added baseline runs, 371 completed before and 187 after enabling decode-only CUDA Graph and lifting an auxiliary 90-minute outer cap while keeping the 250-step, 60\,s command, and 1,800\,s test limits; validation did not confirm token-identical outputs across modes and minor infrastructure recoveries occurred, so paths are not claimed bit-identical and wall-clock differences are not speedups. Finally, 69 baseline trajectories logged disk-quota notices and 4 of RCN 62.5\%'s 89 empty submissions suffered sustained container loss, so RCN's 2/93 score is not attributable solely to model quality.
\end{itemize}

\begin{table}[H]
\centering
\scriptsize
\setlength{\tabcolsep}{1.8pt}
\renewcommand{\arraystretch}{1.02}
\begin{tabular*}{\columnwidth}{@{\extracolsep{\fill}}lccccccc@{}}
\toprule
\textbf{Model} & \textbf{Res.} & \textbf{Path} & \textbf{Read} & \textbf{Near} & \textbf{Non-E} & \textbf{Test} & \textbf{Calls} \\
\midrule
\mref{Parent}     & \mref{73} & \mref{92} & \mref{90} & \mref{77} & \mref{93} & \mref{93} & \mref{36} \\
SHED 50\%         & 71 & 92 & 87 & 80 & 92 & 92 & 43 \\
HOPE 50\%         & 70 & 93 & 89 & 75 & 92 & 92 & 44 \\
SHED 62.5\%       & 53 & 91 & 83 & 66 & 88 & 83 & 49 \\
HOPE 62.5\%       & 64 & 92 & 88 & 68 & 85 & 84 & 78 \\
\bottomrule
\end{tabular*}
\caption{Offline P0 diagnostics across 465 scored SWE-bench-Common runs. Columns count independently out of 93 (not a nested funnel): resolved (Res.), gold path seen (Path), strict source match (Read), edit within $\pm 5$ lines of reference (Near; ungraded), non-empty patch (Non-E), entered tests (Test), and median calls (Calls).}
\label{tab:qwen4_swe_p0}
\end{table}

\FloatBarrier
\subsection{Three-Seed Long-Horizon Evaluation on Qwen4}
\label{app:qwen4_long}

To test how pruning criteria behave across structurally distinct long-horizon tasks under matched calibration, we evaluate all four methods across seeds 42, 256, and 3407 on Qwen4-35B-A3B using the ACON test splits~\citep{kang2026acon} for OfficeBench~\citep{wang2024officebench}, covering 95 subtasks across 46 workflow groups with a 50-step budget, and 8-Objective QA~\citep{kwiatkowski2019natural}, alongside three-seed AppWorld TGC from the same V2 calibration draws in Table~\ref{tab:qwen4_long}. 8-Objective QA evaluates 100 eight-question Natural Questions bundles totaling 800 items in three conditions: a retrieval-augmented agent running ACON's \texttt{smolagents} \texttt{WikipediaRetrieverTool} over a local Lucene BM25 index of \texttt{wiki-18.jsonl} with up to top-$k \le 10$ passages per query, plus two tool-free controls on the identical 800 items, namely closed-book with questions only and oracle where each question is paired with its human-annotated Natural Questions long-answer passage.

\begin{table}[H]
\centering
\scriptsize
\setlength{\tabcolsep}{2.2pt}
\renewcommand{\arraystretch}{1.02}
\begin{tabular*}{\textwidth}{@{\extracolsep{\fill}}llccccccc@{}}
\toprule
& & \textbf{AppWorld} & \multicolumn{2}{c}{\textbf{OfficeBench}} & \multicolumn{4}{c}{\textbf{8-Objective QA}} \\
\cmidrule(lr){3-3}\cmidrule(lr){4-5}\cmidrule(lr){6-9}
\textbf{Pruned} & \textbf{Method} & TGC & All (95) & 3-App & Ret.\ EM & Ret.\ F1 & Closed EM & Oracle EM \\
\midrule
\mref{0\% (256E)} & \mref{Parent ($M_0$)} & \mref{75.60} & \mref{73.68} & \mref{48.39} & \mref{29.00} & \mref{38.92} & \mref{12.12} & \mref{47.50} \\
\midrule
\multirow{4}{*}{25\% (192E)}
 & HOPE & 75.60$\pm$3.57 & \textbf{75.44}$\pm$3.99 & 52.69$\pm$1.86 & 26.88$\pm$3.44 & 35.86$\pm$4.75 & 7.71$\pm$0.51 & 50.42$\pm$0.75 \\
 & RCN  & \textbf{79.76}$\pm$1.03 & 75.09$\pm$3.38 & \textbf{53.76}$\pm$4.93 & \textbf{28.79}$\pm$3.21 & \textbf{38.99}$\pm$3.40 & 11.75$\pm$0.12 & \textbf{50.96}$\pm$1.38 \\
 & REAP & 70.04$\pm$3.49 & 69.12$\pm$3.99 & 44.09$\pm$4.93 & 22.46$\pm$1.16 & 29.16$\pm$1.51 & 7.54$\pm$0.69 & 48.88$\pm$0.65 \\
 & \textbf{SHED} & 72.02$\pm$3.72 & 70.88$\pm$1.61 & 49.46$\pm$1.86 & 25.38$\pm$2.78 & 34.75$\pm$3.46 & 8.96$\pm$0.69 & 47.71$\pm$0.47 \\
\midrule
\multirow{4}{*}{50\% (128E)}
 & HOPE & 47.22$\pm$7.68 & 66.67$\pm$7.01 & 45.16$\pm$9.68 & 13.04$\pm$1.63 & 17.06$\pm$2.29 & 2.46$\pm$0.81 & 28.88$\pm$4.75 \\
 & RCN  & 51.98$\pm$3.28 & 64.56$\pm$5.80 & 45.16$\pm$6.45 & \textbf{17.42}$\pm$1.48 & \textbf{23.72}$\pm$2.28 & 7.00$\pm$0.25 & \textbf{51.50}$\pm$1.89 \\
 & REAP & 52.18$\pm$6.56 & 65.26$\pm$2.79 & 41.94$\pm$9.68 & 13.54$\pm$0.59 & 19.02$\pm$0.65 & 1.25$\pm$0.22 & 41.04$\pm$3.50 \\
 & \textbf{SHED} & \textbf{72.42}$\pm$3.38 & \textbf{69.47}$\pm$3.80 & \textbf{47.31}$\pm$3.72 & 16.12$\pm$0.88 & 21.47$\pm$0.60 & 3.58$\pm$1.30 & 48.25$\pm$1.41 \\
\midrule
\multirow{4}{*}{62.5\% (96E)}
 & HOPE & 31.55$\pm$3.31 & 60.70$\pm$4.25 & \textbf{38.71}$\pm$8.53 & 4.67$\pm$2.13 & 6.16$\pm$2.90 & 1.21$\pm$0.29 & 43.29$\pm$2.77 \\
 & RCN  & 37.70$\pm$5.20 & 50.18$\pm$3.22 & 24.73$\pm$1.86 & \textbf{12.29}$\pm$0.38 & \textbf{18.57}$\pm$1.04 & 4.50$\pm$0.45 & \textbf{48.88}$\pm$0.38 \\
 & REAP & 35.32$\pm$5.40 & \textbf{61.75}$\pm$0.61 & 31.18$\pm$1.86 & 4.92$\pm$0.83 & 6.72$\pm$1.34 & 0.46$\pm$0.07 & 37.96$\pm$4.33 \\
 & \textbf{SHED} & \textbf{72.82}$\pm$4.85 & 54.74$\pm$3.80 & 26.88$\pm$4.93 & 11.58$\pm$0.94 & 15.44$\pm$1.37 & 0.54$\pm$0.19 & 43.71$\pm$2.14 \\
\bottomrule
\end{tabular*}
\caption{Long-horizon results for Qwen4-35B-A3B on A800 GPUs (\%). We report one run per benchmark for the parent ($M_0$) and mean $\pm$ sample SD across three calibration seeds for pruned models. Bold marks the highest pruned mean per budget outside closed-book EM.}
\label{tab:qwen4_long}
\end{table}

\paragraph{OfficeBench failure decomposition and trajectories.}
Pairing each of the 95 OfficeBench tasks across all three seeds gives 285 task-runs and isolates in Table~\ref{tab:office_decomp} why SHED flips from a $+4.21$-point lead over REAP at 50\% to a $-7.02$-point deficit at 62.5\%. Across the 46 OfficeBench task groups, a paired cluster bootstrap estimates that SHED's relative margin over REAP narrows by 11.23 percentage points with 95\% interval $[4.32, 18.65]$. Almost the entire net shift---$-30$ of $-32$ discordant task-runs---comes from losing SHED's advantage against 50-step exhaustion, swinging from $+24$ to $-6$, whereas early unverified finishes account for 14 of the 20 net losses at 62.5\%. Trajectory audits reveal three distinct failure loci at 62.5\%:
\begin{itemize}[leftmargin=*,itemsep=1pt,topsep=2pt]
    \item \textbf{Post-retrieval synthesis omission, Task 3-60.} SHED calls the right tools and retrieves all 5/5 required student fields in both 50\% and 62.5\% runs, yet writes only 3/5 fields into the output Word document at 62.5\%, passing 3/3 seeds at 50\% and 0/3 at 62.5\%.
    \item \textbf{Post-retrieval rule judgment, Task 1-13.} Both SHED and REAP read the identical Excel spreadsheet in all three seeds before returning a binary Yes/No decision, yet SHED passes 0/3 versus REAP's 3/3.
    \item \textbf{Tool execution loops, Task 2-37.} SHED passes 1/3 seeds at 62.5\% versus REAP's 3/3, hitting the 50-step limit in the other two seeds with repeated errors or app switching.
\end{itemize}

\begin{table}[H]
\centering
\scriptsize
\setlength{\tabcolsep}{3.0pt}
\renewcommand{\arraystretch}{1.06}
\begin{tabular*}{\columnwidth}{@{\extracolsep{\fill}}lrrr@{}}
\toprule
\textbf{Discordant-pair failure mode} & \textbf{50\%} & \textbf{62.5\%} & \textbf{Shift} \\
\midrule
Failing method hits 50-step cap & $+24$ & $-6$ & $-30$ \\
Failing method finishes early (unverified) & $-12$ & $-14$ & $-2$ \\
\textbf{Total net wins (SHED $-$ REAP)} & $\mathbf{+12}$ & $\mathbf{-20}$ & $\mathbf{-32}$ \\
\bottomrule
\end{tabular*}
\caption{Paired discordant-run breakdown on OfficeBench across 285 task-runs. Positive values indicate net task-runs won by SHED over REAP. At 62.5\%, SHED wins 27 and loses 47 discordant runs: 15 vs.\ 21 cap and 12 vs.\ 26 early finish.}
\label{tab:office_decomp}
\end{table}

\paragraph{Active retrieval versus passive reading on 8-Objective QA.}
Table~\ref{tab:qa8_recovery} decomposes three-seed Qwen4 62.5\% performance on 8-Objective QA by conditioning on each model's closed-book misses, covering both parent misses and pruning-induced losses, and measuring the fraction answered correctly via autonomous retrieval, \emph{Rec-Ret}, versus gold passages, \emph{Rec-Oracle}, alongside search and submission behavior across the 100 task bundles. Comparing SHED and HOPE isolates active evidence acquisition from passive reading: given gold passages, SHED and HOPE recover nearly identical shares of closed-book misses at 43.6\% vs.\ 43.1\%, yet under autonomous retrieval SHED recovers $2.5\times$ as many at 11.5\% vs.\ 4.6\%. Trajectory statistics explain the gap: SHED issues fewer searches per bundle than REAP and HOPE at 22.6 vs.\ 28.3 and 28.9, while completing final submissions on roughly twice as many bundles at 40.7 vs.\ 20.3 and 16.3; by comparison, RCN submits 60.0 bundles with 22.5 searches. Preserving passive passage comprehension therefore does not guarantee that a pruned agent can actively retrieve and consolidate missing facts.

\begin{table}[H]
\centering
\scriptsize
\setlength{\tabcolsep}{2.2pt}
\renewcommand{\arraystretch}{1.05}
\begin{tabular*}{\columnwidth}{@{\extracolsep{\fill}}lccccc@{}}
\toprule
\textbf{Method (62.5\%)} & \textbf{CB EM} & \textbf{Rec-Ret} & \textbf{Rec-Oracle} & \textbf{Searches} & \textbf{Subm.} \\
\midrule
HOPE & 1.21 & 4.59 & 43.07 & 28.94 & 16.33 \\
RCN  & 4.50 & 11.13 & \textbf{47.47} & 22.54 & \textbf{60.00} \\
REAP & 0.46 & 4.94 & 37.80 & 28.30 & 20.33 \\
\textbf{SHED} & 0.54 & \textbf{11.48} & 43.61 & 22.59 & 40.67 \\
\bottomrule
\end{tabular*}
\caption{Three-seed 8-Objective QA miss recovery and search behavior on Qwen4 at 62.5\% pruning. Rec-Ret and Rec-Oracle give the percentage of each model's closed-book misses answered correctly under autonomous retrieval and gold passages, respectively; Searches is mean queries per bundle and Subm.\ is mean bundles (of 100) reaching final submission.}
\label{tab:qa8_recovery}
\end{table}